\documentclass[10pt,twocolumn,letterpaper]{article}

\usepackage[pagenumbers]{cvpr} 

\input{direv_supp_bibliography}

\usepackage{amsmath}
\usepackage{amssymb}
\usepackage{booktabs}
\usepackage{algorithm}
\usepackage{algpseudocode}
\usepackage{graphicx}
\usepackage{multirow}
\usepackage{pifont}
\usepackage{xcolor}
\usepackage{colortbl}
\usepackage{tabularx}

\definecolor{cvprblue}{rgb}{0.21,0.49,0.74}
\usepackage{titletoc}

\titlecontents{direvsuppsection}[25pt]
  {\addvspace{5pt}\bfseries}
  {\contentslabel{25pt}}
  {}
  {\hfill\contentspage}

\titlecontents{direvsuppsubsection}[52pt]
  {}
  {\contentslabel{27pt}}
  {}
  {\hspace{0.55em}{\color{black!55}\titlerule*[0.55em]{.}}%
   \hspace{0.6em}\contentspage}

\ExplSyntaxOn
\cs_new_protected:Npn \DiRevContentsSetup #1
  {
    \cs_set_eq:NN \direv_saved_contentsline:nnnn \contentsline
    \cs_set_protected:Npn \contentsline ##1##2##3##4
      {
        \tl_set:Nn \l_tmpa_tl {##2}
        \tl_replace_once:Nnn \l_tmpa_tl {#1} {}
        \exp_args:NnV \direv_saved_contentsline:nnnn {##1}
          \l_tmpa_tl {##3} {##4}
      }
  }
\ExplSyntaxOff

\newcommand{\DiRevSupplementContents}{%
  \onecolumn
  \pagenumbering{roman}%
  \thispagestyle{empty}%
  \begingroup
    \ifdefined\nolinenumbers\nolinenumbers\fi
    \begin{center}
      \Large
      \textbf{\thetitle}\par
      \vspace{0.5em}
      Supplementary Material\par
    \end{center}
    \vspace{0.85em}
    \noindent{\large\bfseries Contents}\par
    \vspace{0.3em}
    \hypersetup{linktoc=all,linkcolor=black}%
    \fontsize{10.2}{14}\selectfont
    \contentsmargin{24pt}%
    \startcontents[direvsupp]%
    \printcontents[direvsupp]{direvsupp}{1}[2]{\DiRevContentsSetup{\hskip-1em.~}}%
    \clearpage
  \endgroup
  \twocolumn
  \pagenumbering{arabic}%
}

\usepackage[pagebackref,breaklinks,colorlinks,allcolors=cvprblue]{hyperref}

\def\confName{CVPR}
\def\confYear{2027}

\title{DiRev: Learning Diagnosis for Iterative Prompt Refinement in Video Generation}

\author{
    Hefei Mei\textsuperscript{1,2*} \quad 
    Longrong Yang\textsuperscript{2*} \quad 
    Shanshan Zhao\textsuperscript{2\textdagger} \quad
    Lunhao Duan\textsuperscript{2} \quad 
    Qing-Guo Chen\textsuperscript{2} \\
    Zhao Xu\textsuperscript{2} \quad
    Weihua Luo\textsuperscript{2} \quad
    Shengjie Jin\textsuperscript{1} \quad 
    Minjing Dong\textsuperscript{1\textdaggerdbl} \quad\\[1ex]
    \textsuperscript{1}City University of Hong Kong \qquad 
    \textsuperscript{2}Alibaba Group \\[0.4ex]
}

\input{moviebench_prompt_template_style}

\usepackage{soul}

\begin{document}
\maketitle

\begingroup
\renewcommand{\thefootnote}{}
\footnotetext[0]{%
\raggedright\hspace*{-1.8em}%
    \textsuperscript{*}\,These authors contributed equally.\enspace
    \textsuperscript{\textdagger}\,Project leader.\\
    \textsuperscript{\textdaggerdbl}\,Corresponding author. Email: minjdong@cityu.edu.hk\\
    This work was done while Hefei Mei was an intern at Alibaba Group.
}
\endgroup

\begin{abstract}
Iterative prompt refinement improves instruction adherence and video quality through feedback on generated videos. Some methods obtain detailed reports through costly calls to large models, while others use scalar scores that offer little guidance on what to correct. Even these detailed reports can contain omissions and false positives, leading to ineffective revisions and unnecessary regeneration. We introduce DiRev, which builds supervision from refinement records that link issue reports and prompt revisions to their corresponding videos. For prompt revision, we supervise reasoning traces and revised prompts from selected branches whose final videos pass verification against the original request, and we give greater training weight to revision spans. To broaden diagnostic coverage, we retain reports from all branches and supplement teacher annotations with screened student detections. We apply an adapted Symmetric Cross-Entropy loss to issue content to limit overfitting to false positives. We jointly train a 9B multimodal model for both tasks and then apply diagnostic preference learning with supervised regularization on hard cases. On 100 videos with human-verified reference issues, DiRev achieves a diagnostic F1 of 57.39\%, exceeding the teacher's 54.70\%. DiRev achieves the highest overall scores with the fewest model calls among the compared iterative methods on FilmBench and T2V-CompBench, using 57.4--90.2\% fewer calls on FilmBench.
\end{abstract}
    
\section{Introduction}
\label{sec:intro}

Recent advances in video generation have enabled high-fidelity synthesis from natural-language descriptions, expanding the possibilities for visual storytelling~\cite{seedance2026seedance20advancingvideo, wan2025wanopenadvancedlargescale, minimax2026h3}. Beyond visual fidelity, users increasingly seek control over scene content and how interactions and events unfold~\cite{wang2026filmbenchfilmgradebenchmarkcinematic, MSVBench, T2V-CompBench, UniVBench, mei2026beyond}. Communicating these interdependent requirements calls for prompts that make scene content and relationships between events explicit. However, descriptions that are clear to human readers may not convey user intent in a form the generator can reliably follow~\cite{VPO, VISTA, shao2026unifiedevaluationpromptenhancers}. Translating user intent into effective prompts is thus an important step toward faithful video generation~\cite{zhu2026wanpecinematicpromptenhancement, shao2026unifiedevaluationpromptenhancers, klingteam2026videogenerationobservationsinsights}.

Direct prompt optimization methods reformulate user inputs before generation to improve instruction adherence and video quality~\cite{VPO, RAPO, Prompt-A-Video, POS, VidPrompter}. Even with optimized prompts, generated videos may still deviate from user intent, calling for further revisions guided by the actual outputs. Iterative prompt refinement methods such as VQQA~\cite{song2026vqqaagenticapproachvideo} and VISTA~\cite{VISTA} rely on video diagnosis to guide targeted prompt revision. These iterative refinement methods have demonstrated superior performance in instruction adherence and video quality compared with direct prompt optimization methods.

\begin{figure}
\centerline{\includegraphics[width=1.0\linewidth]{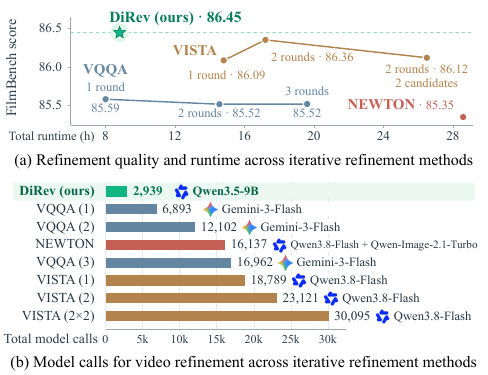}}
    \vspace{-0.5em}
	\caption{ \textbf{Performance and efficiency of iterative refinement methods.} (a) DiRev achieves the highest FilmBench score. (b) Total number of model calls, excluding video generation.}
    \label{f-intro}
    \vspace{-1.5em}
\end{figure}

Despite their effectiveness, iterative refinement via high-capacity models can incur substantial computational costs. For example, VISTA allocates a budget of 150 candidate videos per request in its five-round configuration~\cite{VISTA}, while VQQA reports an average of 7.23 VLM calls per request on T2V-CompBench~\cite{song2026vqqaagenticapproachvideo}. Conversely, attempts to improve efficiency via compact models offer weak guidance. NEWTON~\cite{feng2026newtonagenticplanningphysically}, for instance, relies on a fixed evaluator that returns a mere scalar score. While it helps rank candidate videos, it fails to identify which specific requirements need correction, creating a strict trade-off between efficiency and guidance. Our objective is to provide issue-level guidance for prompt revision at lower inference cost.
A remaining challenge is that omissions can leave genuine failures uncorrected, while false positives can trigger unnecessary prompt revisions and video regeneration.
Model choice alone does not guarantee accurate or complete guidance. As shown in Table~\ref{tab:diagnostic_evidence}, even the model with higher precision misses genuine issues and produces false positives, which misdirects the prompt revision process, leading to ineffective generation attempts.
To address this challenge, we leverage the wealth of information embedded in the iterative process itself, where refinement records naturally capture failures across sequential attempts, providing grounded video evidence for assessing diagnoses and revisions. We propose to obtain reliable supervision directly from these records, preserving the coverage needed to jointly learn accurate diagnosis and effective prompt revision.

In this paper, we introduce DiRev, which broadens coverage for video \textbf{di}agnosis while limiting the influence of false positives, and selects examples for prompt \textbf{rev}ision based on generation outcomes. On tasks constructed from MovieBench~\cite{wu2024moviebenchhierarchicalmovielevel}, we explore multiple refinement branches from each initial failure. To obtain reliable supervision for prompt revision, we select a branch whose final video passes verification, favoring higher visual quality and fewer revision rounds. We retain the revised prompts and reasoning traces from the selected branch. 
These traces draw on previous attempts to explain how to address reported issues while preserving other requirements.
An unsuccessful revision can still follow an accurate diagnosis, so we retain diagnostic records from all branches to preserve coverage. As shown in Table~\ref{tab:diagnostic_evidence}, the base Qwen3.5-9B model can also detect genuine issues missed by the teacher. Student-guided annotation augmentation supplements teacher annotations with these complementary detections after screening.

We use supervised fine-tuning (SFT) to jointly train the model on the diagnostic and revision examples. Because changes addressing reported issues may occupy only a small part of each rewrite, we assign greater training weight to revision spans while retaining supervision on the full reasoning trace and revised prompt. To limit overfitting to potentially incorrect reports in the broader diagnostic data, we apply an adapted Symmetric Cross-Entropy (SCE) loss~\cite{SCE} to issue-content supervision. On hard cases, we pair the SFT model's original diagnostic report with a corrected report for the same video, adding missed issues or removing false positives. We use Regularized Preference Optimization (RPO)~\cite{RPO, DPO} to favor the corrected report and retain supervised regularization on trusted diagnoses and successful prompt revisions. We evaluate DiRev on FilmBench~\cite{wang2026filmbenchfilmgradebenchmarkcinematic} for text-to-video and reference-to-video generation and on T2V-CompBench~\cite{T2V-CompBench} for text-to-video only. As shown in Fig.~\ref{f-intro}, our Qwen3.5-9B model achieves the highest FilmBench score among the compared iterative refinement methods, with $82.7\%$ fewer model calls and $55.1\%$ shorter total runtime than three-round VQQA.

We summarize the main contributions as follows:
\begin{itemize}
    \item We construct a refinement dataset from MovieBench covering 778 initial videos with verified failures. For each failure, multiple refinement branches link issue reports and prompt revisions to subsequent videos.
    \item We combine student-guided annotation augmentation with an adapted SCE loss to broaden diagnostic coverage and limit overfitting to false positives. On 100 videos with human-verified reference issues, DiRev achieves a diagnostic F1 of 57.39\%, compared with 17.59\% for the base student and 54.70\% for the teacher.
    \item We jointly train a 9B multimodal model for video diagnosis and prompt revision. DiRev achieves the highest FilmBench and T2V-CompBench scores with the fewest model calls among the iterative refinement methods.
\end{itemize}

\begin{figure*}
\centerline{\includegraphics[width=1.0\linewidth]{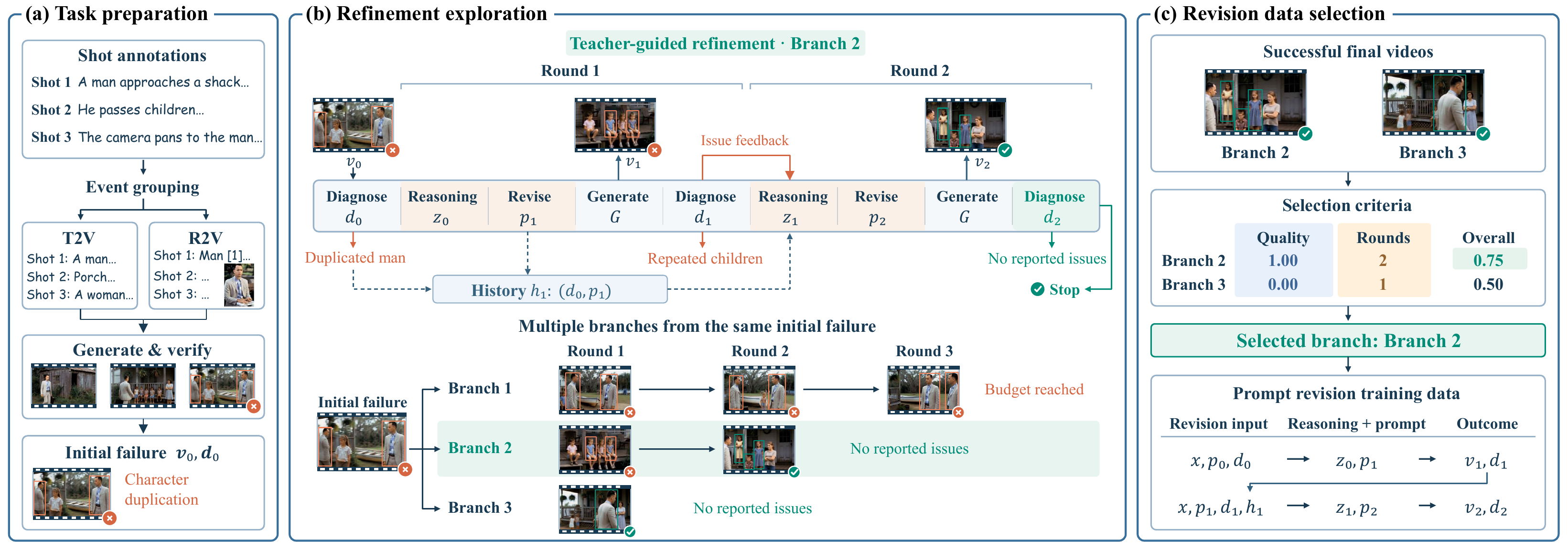}}
    \vspace{-0.5em}
	\caption{\textbf{Construction of video refinement records.}
    (a) We construct generation requests from MovieBench annotations and identify initial failures.
    (b) Teacher-guided refinement explores multiple branches, with diagnostic records retained from all branches.
    (c) We select a verified successful branch based on visual quality and revision efficiency, retaining all its revision steps for prompt revision training.}
    \label{f-data}
    \vspace{-0.5em}
\end{figure*}

\section{Related work}

\noindent\textbf{Video prompt optimization.}
Video prompt optimization reformulates user requests to improve instruction adherence and video quality. POS~\cite{POS} introduces semantics-preserving rewriting, while RAPO~\cite{RAPO} retrieves descriptive modifiers to align prompts with video-generation data. Learning-based methods train prompt rewriters through supervised and preference learning~\cite{VPO, Prompt-A-Video, VidPrompter, jia2026capet2vcaptioneranchoredpromptenhancement}. Other approaches incorporate scenario-aware semantic verification~\cite{SCMAPR}, physics-aware reasoning~\cite{PhyPrompt}, and shot-level cinematic planning~\cite{zhu2026wanpecinematicpromptenhancement}. These methods primarily optimize prompts before video generation at inference time. Feedback from generated videos provides a complementary basis for revising prompts to address discrepancies between the output and user intent.

\noindent\textbf{Iterative visual refinement.}
In image generation, GenAgent~\cite{GenAgent} learns visual judgment and reflection through SFT and reinforcement learning, while GenEvolve~\cite{GenEvolve} distills visual experience from comparisons of generation attempts. Video methods use generated outputs to guide prompt revision~\cite{song2026vqqaagenticapproachvideo, VISTA, PRIS} or localized refinement~\cite{VideoRepair}. VQQA uses question-answer feedback for targeted revisions, while VISTA combines pairwise selection with critiques of visual, audio, and contextual fidelity. RAPO++~\cite{RAPO++} fine-tunes a prompt rewriter on pairs collected through iterative optimization. NEWTON~\cite{feng2026newtonagenticplanningphysically} trains a compact model to refine generation conditions using feedback from a fixed evaluation model. We jointly post-train a compact multimodal model for video diagnosis and prompt revision to improve instruction adherence while reducing the cost of refinement.\looseness=-1\par

\section{Methodology}

\subsection{Problem statement}
\label{sec:problem_statement}

We study iterative prompt refinement with a multimodal model $\pi_\theta$ and a fixed video generator $G$. Let $x=(p_0,\mathcal{R})$ denote the original request, consisting of a prompt $p_0$ and optional reference images $\mathcal{R}$. For text-to-video generation, $\mathcal{R}=\varnothing$. The generator produces an initial video $v_0\sim G(\cdot\mid p_0,\mathcal{R})$. Throughout refinement, $x$ remains unchanged, while the generation prompt $p_t$ is updated.

The model performs video diagnosis and prompt revision through two task modes sharing the same parameters $\theta$. After $t$ revisions, it evaluates the current video against the original request to produce an issue report $d_t\sim\pi_\theta^{\mathrm{diag}}(\cdot\mid x,v_t)$. If issues are reported and $t<T_{\max}$, the model reasons about the required changes before producing a revised prompt $(z_t,p_{t+1})\sim\pi_\theta^{\mathrm{rev}}(\cdot\mid x,p_t,d_t,h_t)$, where $z_t$ is the reasoning trace and $h_t$ records earlier issue reports and their revised prompts, with $h_0$ empty. The revised prompt is passed to $G$ to obtain $v_{t+1}\sim G(\cdot\mid p_{t+1},\mathcal{R})$. Diagnosis of this video provides feedback on the revision, which informs the next attempt together with the accumulated history.

Refinement stops when the model reports no remaining issues or completes $T_{\max}$ revisions, returning the final video $v_T$. We organize the resulting refinement records as
\begin{equation}
\label{eq:refinement_trajectory}
\tau =
\Bigl(
x,v_0,d_0,
\bigl[(z_t,p_{t+1},v_{t+1},d_{t+1})\bigr]_{t=0}^{T-1}
\Bigr),
\end{equation}
where $T$ counts completed revision rounds. At inference, $d_T=\bot$ marks the skipped diagnosis when $T=T_{\max}$. Each round links reasoning and prompt revision to the generated video and its subsequent diagnosis.

Our task-level objective is to improve adherence to the original request within a limited refinement budget:
\begin{equation}
\label{eq:refinement_objective}
\max_{\theta}\;
\mathbb{E}_{\substack{x\sim\mathcal{P}\\
\tau\sim p_\theta(\cdot\mid x,G)}}
\bigl[A(v_T,x)\bigr], \text{subject to } T\leq T_{\max},
\end{equation}
where $\mathcal{P}$ is the task distribution, $p_\theta(\tau\mid x,G)$ is the distribution over refinement records induced by $\pi_\theta$ and $G$, and $A$ measures how faithfully the final video satisfies $x$.

\subsection{Refinement data construction}

\begin{figure*}
\centerline{\includegraphics[width=1.0\linewidth]{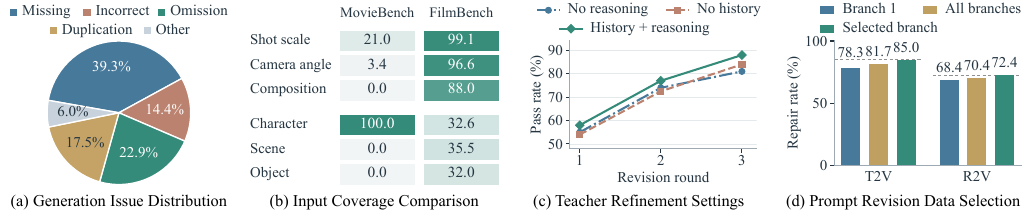}}
    \vspace{-0.5em}
	\caption{\textbf{Data construction analysis.} (a) Issue composition: missing and incorrect actions, scene or event omissions, and character duplication. Other covers position or orientation errors and irrelevant frames. (b) MovieBench and FilmBench input coverage. (c) Teacher refinement with history and reasoning. (d) Repair rates of prompt revision models trained on Branch 1, the selected branch, or all branches.}
    \label{f-dataevidence}
    \vspace{-1em}
\end{figure*}

\subsubsection{Prompt construction}

As shown in Fig.~\ref {f-data}, we summarize the three stages of refinement data construction as task preparation, refinement exploration, and revision data selection.
In the first stage, we construct generation requests $x$ from MovieBench~\cite{wu2024moviebenchhierarchicalmovielevel}, using its shot descriptions, scene and plot annotations, and character references. We prioritize segments containing actions, interactions, state changes, and recurring characters. The selected shot annotations are grouped into events and screened for continuity. Each retained group is converted into a prompt $p_0$ that preserves the annotated content and temporal order. These prompts support text-to-video (T2V) generation and are paired with matching character reference images $\mathcal{R}$ for reference-to-video (R2V) generation.

The resulting pool contains 2,122 requests, including 1,089 T2V and 1,033 R2V requests, averaging 174 words and 3.27 shots per prompt. For each request $x$, the generator $G$ produces an initial video $v_0$. We verify reported issues against the original request \(x\), yielding 778 failure cases with 853 confirmed issues as starting points for refinement. Fig.~\ref{f-dataevidence} (a) summarizes the issue distribution.

We evaluate how well refinement transfers to FilmBench~\cite{wang2026filmbenchfilmgradebenchmarkcinematic}. As shown in Fig.~\ref{f-dataevidence} (b), its prompts use explicit shot-scale, camera-angle, and composition terms more often than our MovieBench training prompts. Our R2V training uses only character references, while FilmBench also includes scene and object references.

\subsubsection{Refinement exploration}

For each verified initial failure, we explore multiple branches using Gemini-3.5-Flash~\cite{gemini35flash} for video diagnosis and Qwen3.8-Max~\cite{qwen38} for prompt revision. The diagnosis model evaluates each video $v_t$ against the original request $x$ to produce an issue report $d_t$. Conditioned on $x$, the current prompt $p_t$, the report $d_t$, and the refinement history $h_t$, the prompt revision model generates a reasoning trace $z_t$ before producing the revised prompt $p_{t+1}$. The trace relates the reported issues to the original requirements and explains how the proposed changes address them.

The generator $G$ produces $v_{t+1}$ from $p_{t+1}$, and the diagnosis model evaluates against the unchanged request $x$. The report $d_{t+1}$ and updated history $h_{t+1}$ guide the next revision. Each branch ends when no remaining issues are reported or the revision budget $T_{\max}$ is reached.

As shown in Fig.~\ref{f-dataevidence} (c), combining refinement history with explicit reasoning achieves a cumulative success rate of 88.0\% after three rounds on MovieBench~\cite{wu2024moviebenchhierarchicalmovielevel}, compared with 84.0\% without history and 81.0\% without reasoning.

\subsubsection{Revision data selection}

Branches from the same initial failure can differ in final-video quality and the number of revision rounds. For prompt revision training, we consider branches whose final videos pass issue verification against the original request $x$. Let $\mathcal{S}$ index these successful branches. For branch $b$, $\tau^{(b)}$ denotes its refinement records, $T_b$ its number of revision rounds, and $v_{T_b}^{(b)}$ its final video. A sole successful branch is selected directly. Tasks with no successful branch contribute no prompt revision examples.

When $|\mathcal{S}|>1$, we compare the final videos pairwise to assess their visual quality under the same request. Let $w_{bc}$ denote the comparison outcome for branch $b$ against $c$, taking values $1$, $1/2$, and $0$ for a win, tie, and loss, respectively. We compute a normalized quality score $Q_b$ and a revision-efficiency score $E_b$ as:
\begin{equation}
Q_b =
\frac{1}{|\mathcal{S}|-1}
\sum_{c\in\mathcal{S}\setminus\{b\}} w_{bc},\
E_b = \frac{T_{\max}-T_b}{T_{\max}-1}.
\label{eq:trajectory_scores}
\end{equation}
Here, $Q_b$ reflects the relative quality of the final video, while $E_b$ favors branches that resolve the reported issues in fewer rounds. We select the branch by
\begin{equation}
b^\star \in
\operatorname*{arg\,max}_{b\in\mathcal{S}}
\left[\alpha Q_b+(1-\alpha)E_b\right],
\label{eq:trajectory_selection}
\end{equation}
where $\alpha\in[0,1]$ controls the balance between generation quality and revision efficiency.

\begin{figure*}
\centerline{\includegraphics[width=1.0\linewidth]{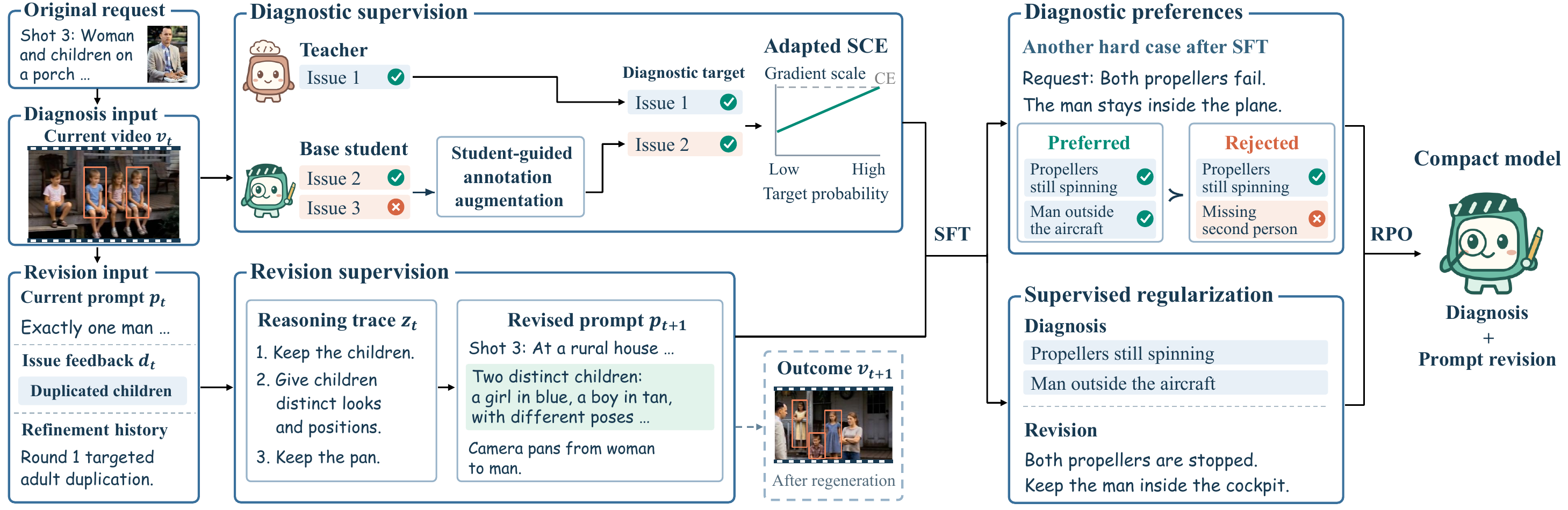}}
    \vspace{-0.5em}
	\caption{\textbf{Overview of our DiRev framework.} Complementary student detections and SCE improve diagnostic supervision, while explicit reasoning and revision-span weighting guide targeted revision. These supervision objectives jointly train a compact multimodal model.}
    \label{f-method}
    \vspace{-0.5em}
\end{figure*}

\begin{table}[t]
    \centering
    \caption{\textbf{Diagnostic performance and issue screening on 100 videos.}
    Unique TP counts correct issues detected only by the corresponding model.
    External correctness scores are assessed against human annotations
    on the development set.}
    \resizebox{\columnwidth}{!}{
        \scriptsize
        \setlength{\tabcolsep}{0.15cm}
        \begin{tabular}{lcccc}
            \toprule
            \multicolumn{5}{l}{\textit{Issue-level diagnosis}} \\
            Model & Reports & Precision (\%) & Recall (\%) & Unique TP \\
            \midrule
            Teacher      & 53  & 60.38 & 50.00 & 22 \\
            Base student & 243 & 11.11 & 42.19 & 17 \\
            \midrule
            \multicolumn{5}{l}{\textit{External correctness scores}} \\
            Report source & Reports
            & $\bar{q}_{\mathrm{correct}}$
            & $\bar{q}_{\mathrm{incorrect}}$
            & AUROC \\
            \midrule
            Base student & 243 & 0.6121 & 0.2620 & 0.7916 \\
            \bottomrule
        \end{tabular}
    }
    \vspace{-1em}
    \label{tab:diagnostic_evidence}
\end{table}

We retain all revision steps in $\tau^{(b^\star)}$ for prompt revision training. Each step connects the current prompt and issue report to the reasoning trace, revised prompt, and subsequent generation outcome. Diagnostic supervision uses records from all branches. As shown in Fig.~\ref{f-dataevidence}(d), the model trained on selected branches achieves the highest T2V and R2V repair rates and outperforms the all-branch model on 350 randomly sampled FilmBench requests.

\subsection{Joint supervised fine-tuning}

Fig.~\ref{f-method} summarizes our framework. We jointly fine-tune a compact multimodal model for video diagnosis and prompt revision using refinement records, with supervision designed to balance reliability and coverage for the two tasks.

\subsubsection{Diagnostic coverage and reliability}

We retain diagnostic records from initial videos and all refinement branches to preserve coverage, since unsuccessful revisions can still follow accurate diagnoses. We further observe that the base student identifies 17 genuine issues missed by the teacher despite an overall precision of only 11.11\%, as shown in Table~\ref{tab:diagnostic_evidence}. Student-guided annotation augmentation supplements teacher annotations with these complementary detections after screening.

For each initial video $v_0$, an external multimodal evaluator scores student-reported issues against the original request $x$ and the video. Let $q(u)$ denote the correctness score of issue $u$, and let $\mathcal{I}^{T}$ and $\mathcal{I}^{S}$ denote the teacher and base-student issue sets. We construct the augmented issue set as:
\begin{equation}
\widetilde{\mathcal{I}}
=
\mathcal{I}^{T}
\cup
\operatorname{Dedup}
\left(
\{u\in\mathcal{I}^{S}\mid q(u)\geq\gamma\},
\mathcal{I}^{T}
\right),
\label{eq:label_augmentation}
\end{equation}
where $\gamma$ is the score threshold. The $\operatorname{Dedup}$ operator removes semantic duplicates within the candidates and against teacher annotations, excluding ambiguous overlaps. The evaluator's correctness scores achieve an AUROC of 0.7916 on the development set.

To learn from this broader supervision while limiting overfitting to potentially incorrect reports, we apply an adapted Symmetric Cross-Entropy (SCE) loss~\cite{SCE} to issue-content supervision. For a training video $v_t$ and its diagnostic target $d_t$, let $\rho_j=\pi_\theta^{\mathrm{diag}} (d_{t,j}\mid x,v_t,d_{t,<j})$ denote the probability of the $j$-th target token. We combine cross-entropy with normalized reverse cross-entropy as:
\begin{equation}
\ell_{\mathrm{diag}}(\rho_j)=
\begin{cases}
-(1-\eta)\log\rho_j+\eta(1-\rho_j),
& \text{issues},\\
-\log\rho_j,
& \text{others},
\end{cases}
\label{eq:diagnostic_sce}
\end{equation}
where $\eta\in[0,1)$ is a fixed mixing coefficient. The term $1-\rho_j$ is reverse cross-entropy for one-hot targets with the log-clipping constant normalized out. Report structure and no-issue responses retain standard cross-entropy supervision.

For issue-content tokens, the gradient satisfies:
\begin{equation}
\nabla_\theta\ell_{\mathrm{diag}}(\rho_j)
=
(1-\eta+\eta\rho_j)
\nabla_\theta\ell_{\mathrm{CE}}(\rho_j),
\label{eq:diagnostic_gradient}
\end{equation}
where $\ell_{\mathrm{CE}}(\rho_j)=-\log\rho_j$. The multiplier lies in $[1-\eta,1]$, attenuating gradients more strongly for low-probability targets while retaining their supervision. This reduces the pressure to fit potentially incorrect issue content.

\subsubsection{Targeted revision supervision}

To reduce imitation of ineffective revisions, we use records from selected successful branches for prompt revision training. For each revision step, we supervise $\pi_\theta^{\mathrm{rev}}$ to generate the teacher reasoning trace $z_t$ followed by the complete revised prompt $p_{t+1}$, conditioned on $(x,p_t,d_t,h_t)$. The reasoning provides intermediate guidance on how to address the reported issues while preserving other requirements and accounting for previous attempts in $h_t$.

Changes addressing the reported issues often occupy only a small portion of the revised prompt, making their learning signal susceptible to dilution under uniform supervision. We define revision spans as text segments in $p_{t+1}$ containing these changes and the context needed to express them. We identify the spans using confirmed issues and subsequent evaluation feedback. Giving spans greater weight emphasizes targeted changes in context while retaining supervision on the full reasoning trace and revised prompt.

For revision example $i$, let $y_i=[z_t,p_{t+1}]$ be the supervised output sequence of length $N_i$, and let $\mathcal{M}_i$ index revision-span tokens within its revised-prompt portion. With $\ell_{ij}^{\mathrm{CE}}$ denoting autoregressive cross-entropy for token $j$, the revision loss is:
\begin{equation}
\bar{\ell}_i^{\mathrm{rev}}
=
\frac{
\sum_{j=1}^{N_i}\ell_{ij}^{\mathrm{CE}}
+
(\omega-1)\sum_{j\in\mathcal{M}_i}\ell_{ij}^{\mathrm{CE}}
}{
N_i+(\omega-1)|\mathcal{M}_i|
},
\label{eq:revision_supervision}
\end{equation}
where $\omega>1$ assigns revision-span tokens weight $\omega$ and all remaining output tokens weight $1$. Normalizing by the sum of token weights redistributes supervision within each example. If $\mathcal{M}_i=\varnothing$, the loss reduces to mean cross-entropy.

We combine the diagnostic and revision losses to jointly train
the model through the shared parameters $\theta$. Let $\mathcal{B}_{\mathrm{diag}}$ and $\mathcal{B}_{\mathrm{rev}}$ be disjoint index sets of diagnostic and revision examples in a training batch. The SFT objective is:
\begin{equation}
\mathcal{L}_{\mathrm{SFT}}
=
\frac{
\displaystyle
\sum_{i\in\mathcal{B}_{\mathrm{diag}}}
\sum_{j=1}^{N_i}\ell_{\mathrm{diag}}(\rho_{ij})
+
\sum_{i\in\mathcal{B}_{\mathrm{rev}}}
N_i\bar{\ell}_i^{\mathrm{rev}}
}{
\displaystyle
\sum_{i\in\mathcal{B}_{\mathrm{diag}}\cup\mathcal{B}_{\mathrm{rev}}}N_i
},
\label{eq:joint_sft}
\end{equation}
where $N_i$ counts supervised output tokens for either task, and $\rho_{ij}$ is the diagnostic target-token probability for example $i$ at position $j$.

\subsection{Preference learning on hard cases}
\label{sec:hard_cases}

Diagnostic errors and ineffective revisions may persist after SFT. We further train the shared model through Regularized Preference Optimization (RPO)~\cite{RPO, DPO}, combining diagnostic preferences with supervised regularization on trusted reports and successful revisions from hard cases.

We construct diagnostic preferences by correcting SFT reports on initial and subsequent videos in the selected branches. External correctness scores $q(u)$ in Eq.~(\ref{eq:label_augmentation}) and semantic matching to reference annotations identify omissions and low-scoring issues. The corrected report preserves supported issues while removing low-scoring ones and adding omitted high-scoring issues. No-issue targets reuse existing teacher reports. Only cases with an explicit correction and unambiguous, consistent evidence enter the preference set $\mathcal{D}_{\mathrm{pref}}$. Each pair compares the corrected report $d^{+}$ with the original SFT report $d^{-}$ for the same input $(x,v_t)$.
We initialize $\pi_\theta$ from the jointly trained SFT checkpoint and keep a frozen copy $\pi_{\mathrm{ref}}$ as the reference. Direct preference optimization (DPO) encourages $\pi_\theta$ to favor $d^{+}$ over $d^{-}$ more strongly than the reference does:
\begin{equation}
\begin{aligned}
\mathcal{L}_{\mathrm{DPO}}
&=
-\mathbb{E}_{\mathcal{D}_{\mathrm{pref}}}
\left[\log\sigma\!\left(\beta\Delta_\theta\right)\right], \text{where}\\
\Delta_\theta
=
\log&\frac{\pi_\theta^{\mathrm{diag}}(d^{+}\mid x,v_t)}
{\pi_{\mathrm{ref}}^{\mathrm{diag}}(d^{+}\mid x,v_t)}
-
\log\frac{\pi_\theta^{\mathrm{diag}}(d^{-}\mid x,v_t)}
{\pi_{\mathrm{ref}}^{\mathrm{diag}}(d^{-}\mid x,v_t)}.
\end{aligned}
\label{eq:diagnostic_preference}
\end{equation}
Here, $\sigma$ is the sigmoid function and $\beta>0$ controls the scale of the preference margin. Report log-probabilities are summed over output tokens.

Alongside preference learning, we supervise every preferred report $d^{+}$ and other trusted diagnostic reports. For revision, we focus on tasks whose branches differ in success or required revision rounds. We retain the branch selected by Eq.~(\ref{eq:trajectory_selection}) only when it also uses the fewest rounds among successful alternatives. All its revision steps retain their original inputs and provide supervision on $(z_t,p_{t+1})$.

The supervised terms use ordinary cross-entropy. For $k\in\{\mathrm{diag},\mathrm{rev}\}$, let $\mathcal{B}_k$ index its supervised examples in an effective training batch. The regularized objective is:
\begin{equation}
\begin{aligned}
\mathcal{L}_{\mathrm{CE}}^{k}
&=
\frac{
\sum_{i\in\mathcal{B}_k}\sum_{j=1}^{N_i}\ell_{ij}^{\mathrm{CE}}
}{
\sum_{i\in\mathcal{B}_k}N_i
}, k\in\{\mathrm{diag},\mathrm{rev}\}\\
\mathcal{L}_{\mathrm{RPO}}
&=
\mathcal{L}_{\mathrm{DPO}}
+\lambda_{\mathrm{diag}}\mathcal{L}_{\mathrm{CE}}^{\mathrm{diag}}
+\lambda_{\mathrm{rev}}\mathcal{L}_{\mathrm{CE}}^{\mathrm{rev}},
\end{aligned}
\label{eq:regularized_preference}
\end{equation}
where $\lambda_{\mathrm{diag}}$ and $\lambda_{\mathrm{rev}}$ balance the two supervision terms. Preference construction, supervised data selection, and sampling are detailed in the supplementary material.
\section{Experiments}


\begin{table*}[t]
\caption{\textbf{Effectiveness of video refinement on FilmBench.} Paired gain reports the mean score change over $n$ valid initial--final pairs whose video outputs differ, computed separately for each method. Post-training indicates task-specific training, with Revision also covering input-prompt optimization. Multi-model denotes Mistral-7B, LoRA-tuned Llama 3.1, and Qwen3.7-Plus. Calls count model invocations, excluding video generation and final evaluation. Bold and underlined values indicate the best and second-best results, respectively.}
\vspace{-0.5em}
\label{tab:refinement_effectiveness}
\centering
\definecolor{RARETableGreen}{HTML}{176B59}
\definecolor{RARETableTint}{HTML}{EDF5F1}
\resizebox{\textwidth}{!}{%
\scriptsize
\setlength{\tabcolsep}{0.15cm}
\renewcommand{\arraystretch}{1}
\begin{tabular}{ccccccccccccc}
\toprule
\multirow{2}{*}{Method} & \multicolumn{2}{c}{Post-training} & \multirow{2}{*}{Model(s)} & \multicolumn{6}{c}{Final quality (all scored requests) $\uparrow$} & Paired gain & Calls $\downarrow$ & Runtime $\downarrow$ \\
\cmidrule(lr){2-3}\cmidrule(lr){5-10}
 & Diagnosis & Revision & & IF1 & IF2 & IF3 & VQ & TC & Overall & $\Delta$ score ($n$) & Total & h:mm \\
\midrule
Initial video & --- & --- & --- & 92.76 & 91.92 & 67.87 & 83.16 & 91.17 & 85.27 & --- & 0 & --- \\
\midrule
\multicolumn{13}{l}{\textit{Direct prompt optimization methods}} \\
VPO & \ding{55} & $\checkmark$ & Llama 3-8B & 81.38 & 65.68 & 42.72 & 79.82 & 76.32 & 69.24 & \ensuremath{-}16.03 (1,166) & \textbf{1,169} & \textbf{4:50} \\
RAPO & \ding{55} & $\checkmark$ & Multi-model & 73.51 & 58.36 & 46.33 & 79.48 & 67.53 & 65.14 & \ensuremath{-}20.17 (1,167) & 3,813 & \underline{6:45} \\
\midrule
\multicolumn{13}{l}{\textit{Iterative refinement baselines}} \\
VQQA & \ding{55} & \ding{55} & Gemini-3-Flash & 93.70 & 91.90 & 67.80 & 83.75 & 90.95 & 85.52 & +0.65 (458) & 16,962 & 19:37 \\
VISTA & \ding{55} & \ding{55} & Qwen3.8-Flash & 93.52 & \underline{92.40} & \textbf{68.79} & \textbf{84.79} & \underline{91.54} & \underline{86.12} & \underline{+1.02} (953) & 30,095 & 26:30 \\
NEWTON & \ding{55} & $\checkmark$ & Qwen3.8-Flash & \textbf{95.36} & 92.11 & 67.38 & 81.01 & 91.32 & 85.35 & +0.09 (1,088) & 16,137 & 28:35 \\
\midrule
\multicolumn{13}{l}{\textit{Our iterative refinement method}} \\
Base student & \ding{55} & \ding{55} & Qwen3.5-9B & 86.92 & 81.16 & 62.15 & 82.19 & 83.51 & 79.11 & \ensuremath{-}6.21 (1,154) & 7,025 & 39:01 \\
\rowcolor{RARETableTint}
\textcolor{RARETableGreen}{\textbf{DiRev (ours)}} & $\checkmark$ & $\checkmark$ & Qwen3.5-9B & \underline{93.98} & \textbf{93.57} & \underline{68.20} & \underline{84.05} & \textbf{93.07} & \textbf{86.45} & \textbf{+2.80} (492) & \underline{2,939} & 8:49 \\
\bottomrule
\end{tabular}%
}
\vspace{-0.5em}
\end{table*}

\subsection{Experimental settings}

\noindent\textbf{Benchmark.}
We construct training data for video diagnosis and prompt revision from MovieBench~\cite{wu2024moviebenchhierarchicalmovielevel}. Diagnostic training uses 4,707 examples from initial videos and all refinement branches, while prompt revision training uses 1,002 examples from 771 selected successful branches. We further construct 119 diagnostic preference pairs for subsequent RPO training. We evaluate on 1,169 FilmBench~\cite{wang2026filmbenchfilmgradebenchmarkcinematic} requests, comprising 515 T2V and 654 R2V tasks, and on 1,400 T2V-CompBench~\cite{T2V-CompBench} prompts across seven compositional categories. FilmBench's cinematic instructions and diverse reference types, along with T2V-CompBench's prompts targeting specific compositional constraints, allow us to assess transfer beyond our MovieBench training data.

\noindent\textbf{Compared methods.}
We compare DiRev with direct prompt optimization methods VPO~\cite{VPO} and RAPO~\cite{RAPO}, and iterative refinement methods VQQA~\cite{song2026vqqaagenticapproachvideo}, VISTA~\cite{VISTA}, and NEWTON~\cite{feng2026newtonagenticplanningphysically}. VPO uses a fine-tuned Llama 3-8B-Instruct prompt optimizer, while RAPO combines Mistral-7B~\cite{jiang2023mistral7b}, LoRA-tuned Llama 3.1~\cite{grattafiori2024llama3herdmodels}, and Qwen3.7-Plus~\cite{qwen37plus}. VQQA uses Gemini-3-Flash~\cite{googledeepmind2025gemini3flash} with up to three rounds. VISTA uses Qwen3.8-Flash for initialization and two optimization rounds, with two candidates per stage. NEWTON uses Qwen3.8-Flash for planning with Qwen-Image-2.1-Turbo~\cite{qwen2026qwenimage21turbo} for keyframe generation. We evaluate the base Qwen3.5-9B~\cite{qwen35} model for both diagnosis and prompt revision with up to three rounds.

\noindent\textbf{Evaluation metrics.}
On FilmBench, Qwen3.7-Plus scores videos against the original requests using a fixed rubric for subject and reference fidelity (IF1), action and event fulfillment (IF2), cinematic instruction adherence (IF3), visual quality (VQ), and cross-shot continuity (TC). Qwen3.8-Max localizes relevant shots, and DINOv2/v3~\cite{oquab2024dinov2learningrobustvisual,siméoni2025dinov3}, BEiT~\cite{bao2022beitbertpretrainingimage}, ResNet18~\cite{ResNet}, InternVL3-14B-based FilmOps~\cite{zhu2025internvl3exploringadvancedtraining}, and PP-OCRv5~\cite{cui2025paddleocr30technicalreport} provide visual evidence. We average applicable dimension scores per video and then across requests. For the T2V-CompBench~\cite{T2V-CompBench} official protocol: Grid-LLaVA~\cite{LLaVA} for consistent attribute binding, action binding, and object interactions (Intera.), D-LLaVA for dynamic attribute binding, GroundingDINO~\cite{Grounding-DINO}-based metrics for spatial relationships and numeracy (Num.), and DOT~\cite{DOT}-based tracking for motion binding. We average category scores and report results on a 0--100 scale.

\noindent\textbf{Implementation details.}
DiRev jointly trains diagnosis and revision in Qwen3.5-9B while freezing its visual encoder and multimodal aligner. SFT runs for three epochs with an effective batch size of 8. The learning rate warms up to $5\times10^{-6}$ over 116 steps, then follows cosine decay to $10^{-6}$. RPO runs for three epochs at a constant learning rate of $2\times10^{-7}$, using 8 preference pairs per update with diagnostic and revision supervision. We set the SCE coefficient $\eta=0.4$, the revision-span weight
$\omega=2$, the preference coefficient $\beta=0.1$, and $\lambda_{\mathrm{diag}}=\lambda_{\mathrm{rev}}=0.25$. DiRev performs up to three refinement rounds. All methods share fixed MiniMax-H3-Turbo generators~\cite{lightx2v2026minimaxh3turbo, lightx2v}, using the Turbo8 variant for T2V and Ref2VA4 for R2V. Videos contain 345 frames at $768\times448$ resolution and 24 fps. For a fair comparison, each sample has a fixed noise seed shared across methods, candidates, and refinement rounds, and all methods start from the same initial video.

\subsection{Effectiveness of video refinement}

\noindent\textbf{Overall performance on FilmBench.}
As shown in Table~\ref{tab:refinement_effectiveness}, DiRev achieves the highest overall score of 86.45 and improves all five evaluation dimensions over the initial videos. In particular, its leading IF2 score of 93.57 exceeds the base student by 12.41 points, supporting the effectiveness of learning to diagnose and correct action and event failures central to our diagnostic supervision. The gains also extend to cinematic instruction adherence (IF3), despite the substantially lower coverage of cinematic terminology in our MovieBench training requests than in FilmBench, as shown in Fig.~\ref{f-dataevidence} (b). These results support the transfer of learned refinement capabilities across prompt formulations. Among the iterative refinement configurations in Table~\ref{tab:refinement_effectiveness}, DiRev uses the fewest model calls and has the shortest reported total runtime, with 81.8--90.2\% fewer calls and 55.1--69.2\% lower runtime than VQQA, VISTA, and NEWTON.

\noindent\textbf{Overall performance on T2V-CompBench.}
As shown in Table~\ref{tab:t2v_compbench}, DiRev achieves the highest average score of 67.70, ahead of VQQA's 66.01 with Gemini-3-Flash and three refinement rounds. DiRev leads in object interactions and numeracy while using 3,061 model calls, $61.5\%$ fewer than VQQA's 7,945. Compared with the base student, DiRev improves six of the seven category scores. These gains hold on T2V-CompBench prompts averaging 10.4 words, compared with 174 for the MovieBench training requests, suggesting that joint training improves refinement even on substantially shorter compositional prompts.

\begin{table}[t]
\caption{\textbf{Effectiveness of video refinement on T2V-CompBench.}}
\vspace{-0.5em}
\label{tab:t2v_compbench}
\centering
\definecolor{DiRevTableGreen}{HTML}{176B59}
\definecolor{DiRevTableTint}{HTML}{EDF5F1}
\resizebox{\columnwidth}{!}{%
\scriptsize
\setlength{\tabcolsep}{2pt}
\renewcommand{\arraystretch}{1}
\begin{tabular}{lccccccccc}
\toprule
Method & \shortstack{Consist-\\attr} & \shortstack{Dynamic-\\attr}
& Spatial & Motion & Action & Intera. & Num.
& AVG $\uparrow$ & \shortstack{Model\\Calls $\downarrow$} \\
\midrule
Initial video & 79.77 & 22.51 & 54.02 & \textbf{87.92} & 78.65 & 61.76 & 26.42 & 58.72 & 0 \\
\midrule
RAPO & 85.01 & 19.13 & 53.47 & 60.69 & 80.41 & 70.72 & 25.94 & 56.48 & 7,666 \\
VQQA & \textbf{87.79} & \textbf{30.00} & \textbf{59.16} & 80.78 & \underline{80.76} & \underline{74.13} & \underline{49.48} & \underline{66.01} & 7,945 \\
Base student & 82.57 & 24.01 & 57.45 & 75.08 & \textbf{82.85} & 73.31 & 38.81 & 62.01 & \underline{3,530} \\
\rowcolor{DiRevTableTint}
\textcolor{DiRevTableGreen}{\textbf{DiRev (ours)}} & \underline{85.46} & \underline{26.61} & \underline{58.65} & \underline{87.65} & 79.83 & \textbf{77.39} & \textbf{58.33} & \textbf{67.70} & \textbf{3,061} \\
\bottomrule
\end{tabular}%
}

\vspace{-0.5em}
\end{table}

\begin{table}[t]
\caption{\textbf{Contributions of diagnosis and prompt revision on FilmBench.} Base denotes Qwen3.5-9B before post-training. Teacher uses Gemini-3.5-Flash for diagnosis. Append adds reported issues directly to the prompt.}
\vspace{-0.5em}
\label{tab:diagnosis_revision}
\centering
\definecolor{DiRevTableGreen}{HTML}{176B59}
\definecolor{DiRevTableTint}{HTML}{EDF5F1}
\resizebox{\columnwidth}{!}{%
\scriptsize
\setlength{\tabcolsep}{0.15cm}
\renewcommand{\arraystretch}{1}
\begin{tabular}{ccccccccc}
\toprule
\multirow{2}{*}{Diagnosis} & \multirow{2}{*}{Revision} & \multicolumn{6}{c}{Final quality $\uparrow$} & Runtime \\
\cmidrule(lr){3-8}
 & & IF1 & IF2 & IF3 & VQ & TC & Overall & h:mm \\
\midrule
Base & Base & 86.92 & 81.16 & 62.15 & 82.19 & 83.51 & 79.11 & 39:01 \\
Base & DiRev & \textbf{94.02} & 93.06 & 67.70 & 83.39 & \underline{92.81} & 86.08 & 33:00 \\
Teacher & DiRev & 93.62 & \underline{93.51} & \textbf{68.33} & \underline{83.68} & 92.66 & \underline{86.23} & 8:26 \\
DiRev & Base & 92.86 & 92.31 & 68.00 & 83.33 & 91.74 & 85.52 & 8:38 \\
DiRev & Append & 92.91 & 91.99 & 67.96 & 82.76 & 91.30 & 85.29 & 9:38 \\
\midrule
\rowcolor{DiRevTableTint}
\textcolor{DiRevTableGreen}{\textbf{DiRev}} & \textcolor{DiRevTableGreen}{\textbf{DiRev}} & \underline{93.98} & \textbf{93.57} & \underline{68.20} & \textbf{84.05} & \textbf{93.07} & \textbf{86.45} & 8:49 \\
\bottomrule
\end{tabular}%
}

\vspace{-0.5em}
\end{table}

\noindent\textbf{Contributions of diagnosis and prompt revision.}
As shown in Table~\ref{tab:diagnosis_revision}, replacing teacher diagnosis with DiRev raises the overall score from 86.23 to 86.45 with prompt revision unchanged. This suggests a benefit from retaining useful student detections alongside teacher supervision. Base diagnosis also achieves a competitive score of 86.08, but its reported runtime is 33 hours versus 8 hours 49 minutes for DiRev. Its genuine detections in Table~\ref{tab:diagnostic_evidence} help explain this score, while false positives may trigger unnecessary revision and regeneration, increasing runtime. Effective refinement also depends on how these reports are used. With DiRev's diagnosis fixed, our prompt revision achieves 86.45, compared with 85.52 using the base revision model and 85.29 with direct issue appending. These comparisons support learning both diagnosis and prompt revision.

\subsection{Analysis of diagnosis and prompt revision}

\begin{table}[t]
\caption{\textbf{Ablation of diagnostic supervision.} We evaluate on 100 videos with a pooled set of 64 human-verified reference issues. Selected and All use selected successful branches and all branches, respectively. Aug. includes student-guided annotation augmentation. CE and RPO start from the full SFT model.}
\vspace{-0.5em}
\label{tab:diagnostic_supervision}
\centering
\definecolor{DiRevTableGreen}{HTML}{176B59}
\definecolor{DiRevTableTint}{HTML}{EDF5F1}
\resizebox{\columnwidth}{!}{%
\scriptsize
\setlength{\tabcolsep}{0.15cm}
\renewcommand{\arraystretch}{1}
\begin{tabular}{cccccccc}
\toprule
Diagnostic data & Aug. & SCE & TP & FP & Precision $\uparrow$ & Recall $\uparrow$ & F1 $\uparrow$ \\
\midrule
\multicolumn{3}{c}{Teacher} & 32 & 21 & \underline{60.38} & \underline{50.00} & \underline{54.70} \\
\multicolumn{3}{c}{Base student} & 27 & 216 & 11.11 & 42.19 & 17.59 \\
\midrule
Selected & \ding{55} & \ding{55} & 13 & 17 & 43.33 & 20.31 & 27.66 \\
Selected & \ding{55} & $\checkmark$ & 12 & 26 & 31.58 & 18.75 & 23.53 \\
All & \ding{55} & \ding{55} & 14 & 17 & 45.16 & 21.88 & 29.47 \\
All & \ding{55} & $\checkmark$ & 22 & 19 & 53.66 & 34.38 & 41.90 \\
All & $\checkmark$ & \ding{55} & 23 & 35 & 39.66 & 35.94 & 37.70 \\
All & $\checkmark$ & $\checkmark$ & 32 & 26 & 55.17 & \underline{50.00} & 52.46 \\
\midrule
\multicolumn{3}{c}{Hard-case training (CE)} & 31 & 23 & 57.41 & 48.44 & 52.54 \\
\rowcolor{DiRevTableTint}
\multicolumn{3}{c}{\textcolor{DiRevTableGreen}{\textbf{Hard-case training (RPO)}}} & 33 & 18 & \textbf{64.71} & \textbf{51.56} & \textbf{57.39} \\
\bottomrule
\end{tabular}%
}

\vspace{-0.5em}
\end{table}

\begin{figure}
\centerline{\includegraphics[width=1.0\linewidth]{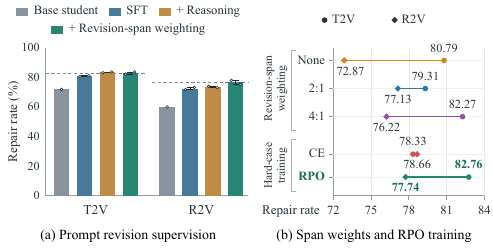}}
    \vspace{-0.5em}
	\caption{\textbf{Analysis of prompt revision.} (a) Effects of supervised fine-tuning, reasoning, and revision-span weighting. Error bars show the minimum and maximum across two evaluations. (b) Effects of revision-span weights and hard-case training. CE denotes supervised fine-tuning without the diagnostic preference loss.}
    \label{f-revision}
    \vspace{-1.5em}
\end{figure}

\noindent\textbf{Diagnostic supervision.} 
As shown in Table~\ref{tab:diagnostic_supervision}, student-guided annotation augmentation raises recall from 21.88\% to 35.94\%, supporting the value of retaining complementary student detections during training. SCE further improves diagnostic precision, reducing false positives from 35 to 26 while increasing correct detections from 23 to 32. With the total number of reported issues unchanged, F1 improves from 37.70\% to 52.46\%. The benefit of SCE also depends on the diagnostic data. Without annotation augmentation, SCE improves F1 from 29.47\% to 41.90\% when using all branches, whereas F1 decreases from 27.66\% to 23.53\% with selected branches. This contrast supports retaining diagnostic supervision beyond successful branches and combining this broader coverage with noise-robust learning.

\noindent\textbf{Prompt revision supervision.}
As shown in Fig.~\ref{f-revision} (a), reasoning improves repair rates for both T2V and R2V with the same basic diagnostic supervision, while revision-span weighting further raises the R2V rate from 73.63\% to 76.68\%. The error bars show limited variation across two evaluations. We further examine span weights in Fig.~\ref{f-revision} (b) after incorporating student-guided annotation augmentation and SCE into diagnostic training. Pooling T2V and R2V, the repair rate increases from 75.89\% without weighting to 77.97\% and 78.53\% with weights of 2:1 and 4:1, respectively. Both settings yield larger gains for R2V. As shown in Fig.~\ref{f-dataevidence} (b), our training data use only character references, whereas FilmBench also includes scene and object references. These gains suggest that span weighting helps prompt revision generalize to diverse reference conditions.

\noindent\textbf{Preference learning on hard cases.} 
We compare RPO with continued SFT (CE) from the same checkpoint, using the same supervised data and training schedule. Continued SFT omits only the diagnostic preference loss. As shown in Table~\ref{tab:diagnostic_supervision}, RPO improves diagnostic F1 from 52.54\% to 57.39\%, detecting two more genuine issues with five fewer false positives. The resulting model surpasses the teacher in precision, recall, and F1. The preceding ablations show that student-guided annotation augmentation improves recall, and SCE reduces false positives, providing a stronger starting point for preference learning. For prompt revision, Fig.~\ref{f-revision} (b) shows that RPO raises the pooled repair rate from 78.53\% to 79.66\%. T2V improves from 78.33\% to 82.76\%, while R2V decreases slightly from 78.66\% to 77.74\%.

\begin{figure}
\centerline{\includegraphics[width=1.0\linewidth]{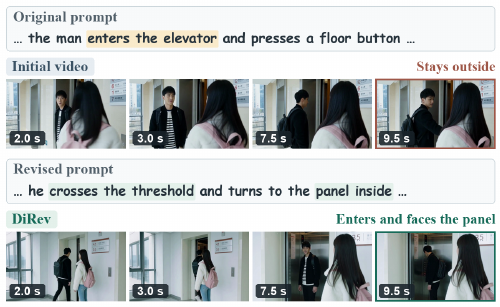}}
    \vspace{-0.5em}
	\caption{\textbf{Qualitative comparison before and after DiRev.}}
    \label{f-qualitative}
    \vspace{-1.5em}
\end{figure}

\noindent\textbf{Qualitative example.}
In Fig.~\ref{f-qualitative}, the original prompt specifies that the man enters the elevator before pressing a floor button. The initial video shows him reaching out while still in the corridor. DiRev identifies this mismatch and revises the prompt to emphasize that he crosses the threshold before turning toward the interior control panel. The regenerated video shows both actions in the intended order.

\section{Conclusion}

We introduce DiRev, which jointly trains a 9B multimodal model for video diagnosis and prompt revision. We retain reports from all MovieBench-based refinement branches to broaden diagnostic coverage. Screened student detections supplement teacher annotations to recover missed issues. An adapted Symmetric Cross-Entropy loss on issue content reduces overfitting to false positives. For prompt revision, we learn from branches whose final videos pass verification against the request and give greater weight to changes that address reported issues. On the human-verified set, DiRev achieves a diagnostic F1 of 57.39\%, exceeding the teacher's 54.70\%. On FilmBench and T2V-CompBench, DiRev achieves the highest overall scores with the fewest model calls among the compared iterative methods.



{
    \small
    \bibliographystyle{ieeenat_fullname}
    \bibliography{main}
}

\DiRevSupplementContents

\section{DiRev training and inference}
\label{sec:supp_direv}

\subsection{Training and inference algorithms}

Algorithm~\ref{alg:direv_training} summarizes how we train DiRev. For joint SFT, we retain diagnostic reports from initial videos and all refinement branches, supplementing the initial reports with screened base-student detections. For prompt revision, we retain all revision steps from the selected successful branches. Starting from the jointly trained SFT checkpoint, RPO~\cite{RPO, DPO} combines diagnostic preference learning with supervised regularization for both tasks. Algorithm~\ref{alg:supp_hard_cases} details how we construct the supervision for this stage.

\begin{algorithm}[b]
\caption{DiRev Training}
\label{alg:direv_training}
\small
\begin{algorithmic}[1]
\Require MovieBench requests $\mathcal X$, base model parameters
$\theta_0$, teacher models, fixed generator $G$, revision budget
$T_{\max}$
\Ensure Trained model $\pi_\theta$

\State $\mathcal D_{\mathrm{diag}}^{\mathrm{SFT}}\gets\varnothing$,
       $\mathcal D_{\mathrm{rev}}^{\mathrm{SFT}}\gets\varnothing$
\ForAll{$x=(p_0,\mathcal R)\in\mathcal X$}
    \State $v_0\sim G(\cdot\mid p_0,\mathcal R)$
    \State $(d_0,\{\tau^{(b)}\}_b)\gets\operatorname{Explore}(x,v_0)$
        \Comment{Sec.~3.2}
    \State $\widetilde d_0\gets\operatorname{Augment}(x,v_0,d_0)$
        \Comment{Eq.~(5)}
    \State $\mathcal D_{\mathrm{diag}}^{\mathrm{SFT}}\gets
           \mathcal D_{\mathrm{diag}}^{\mathrm{SFT}}\cup
           \{((x,v_0),\widetilde d_0)\}$
    \State Add branch diagnoses to $\mathcal D_{\mathrm{diag}}^{\mathrm{SFT}}$
        \Comment{All branches}
    \State $\mathcal S\gets\{b:v_{T_b}^{(b)}\text{ passes verification against }x\}$
    \If{$\mathcal S\neq\varnothing$}
        \If{$|\mathcal S|=1$}
            \State $b^\star\gets$ the sole index in $\mathcal S$
        \Else
            \State Compute $Q_b,E_b$ for $b\in\mathcal S$
                \Comment{Eq.~(3)}
            \State $b^\star\in\arg\max_{b\in\mathcal S}
                   [\alpha Q_b+(1-\alpha)E_b]$ \Comment{Eq.~(4)}
        \EndIf
        \State Add $\operatorname{Steps}(\tau^{(b^\star)})$
               to $\mathcal D_{\mathrm{rev}}^{\mathrm{SFT}}$
    \EndIf
\EndFor
\State Identify revision-span token positions $\mathcal M_i$
    \Comment{Sec.~3.3.2}
\State $\theta_{\mathrm{SFT}}\gets
       \operatorname{Optimize}(\mathcal L_{\mathrm{SFT}},\theta_0)$
    \Comment{Eq.~(9)}
\State $\pi_{\mathrm{ref}}\gets\operatorname{Freeze}(\pi_{\theta_{\mathrm{SFT}}})$
    \Comment{Reference in Eq.~(10)}
\State Construct $\mathcal D_{\mathrm{pref}},\mathcal D_{\mathrm{diag}},
       \mathcal D_{\mathrm{rev}}$
    \Comment{Alg.~\ref{alg:supp_hard_cases}}
\State $\theta\gets
       \operatorname{Optimize}(\mathcal L_{\mathrm{RPO}},\theta_{\mathrm{SFT}})$
    \Comment{Eq.~(11)}

\State \Return $\pi_\theta$
\end{algorithmic}
\end{algorithm}

At inference, the trained model $\pi_\theta$ performs both diagnosis and prompt revision, as shown in Algorithm~\ref{alg:direv_inference}. In each round, it checks the current video $v_t$ against the original request $x$. If issues remain, it uses the issue report $d_t$ and refinement history $h_t$ to revise the prompt, and the fixed generator $G$ produces the next video from the revised prompt. We return the current video when the model reports no remaining issues. If the revision budget $T_{\max}$ is reached, we return $v_{T_{\max}}$ without another diagnosis.
We provide the prompt templates used for video diagnosis and prompt revision on FilmBench in Sec.~\ref{sec:supp_direv_filmbench_prompts} and show T2V and R2V refinement examples in Sec.~\ref{sec:supp_direv_filmbench_example}.

\begin{algorithm}[t]
\caption{DiRev Inference}
\label{alg:direv_inference}
\small
\begin{algorithmic}[1]
\Require Trained model $\pi_\theta$, fixed generator $G$,
request $x=(p_0,\mathcal R)$, and revision budget $T_{\max}$
\Ensure Final video
\State $v_0\sim G(\cdot\mid p_0,\mathcal R)$, $h_0\gets\varnothing$
\For{$t=0,\ldots,T_{\max}-1$}
    \State $d_t\sim\pi_\theta^{\mathrm{diag}}(\cdot\mid x,v_t)$
    \If{$d_t$ reports no remaining issues}
        \State \Return $v_t$
    \EndIf
    \State $(z_t,p_{t+1})\sim\pi_\theta^{\mathrm{rev}}
           (\cdot\mid x,p_t,d_t,h_t)$
    \State $v_{t+1}\sim G(\cdot\mid p_{t+1},\mathcal R)$
    \State $h_{t+1}\gets\operatorname{Append}(h_t,(d_t,p_{t+1}))$
\EndFor
\State \Return $v_{T_{\max}}$
\end{algorithmic}
\end{algorithm}

\subsection{FilmBench evaluation protocol}

\noindent\textbf{Task-specific rubrics.}
Qwen3.8-Max~\cite{qwen38} generates a scoring rubric and a tool evidence plan from the original prompt and any reference images for each FilmBench~\cite{wang2026filmbenchfilmgradebenchmarkcinematic} request. The rubric defines what to assess, what visible evidence supports each score, and which shots each criterion applies to. The evidence plan specifies where tool observations can support the assessment and what each tool should examine. We freeze both before scoring and use them to evaluate the videos from all methods for the same request.

\noindent\textbf{Tool-assisted evidence.}
When a criterion requires evidence from a specific shot, Qwen3.8-Max locates the corresponding interval in the candidate video based on the subjects, actions, and scenes specified in the original request. Frame-based tools sample these intervals at a target rate of 2~FPS, while the camera-motion tool analyzes the corresponding clips. The seven tools provide observations on shot scale, composition, camera angle, color tone, camera motion, character layout, and visible text. We link each timestamped observation to the relevant criteria so that the evaluator can check it against the full video.

\noindent\textbf{Criterion-level scoring.}
Qwen3.7-Plus~\cite{qwen37plus} serves as the primary scoring model. We assess subject and reference fidelity (IF1), action and event fulfillment (IF2), cinematic instruction adherence (IF3), visual quality (VQ), and cross-shot continuity (TC) separately. For each applicable dimension, the evaluator receives the full video sampled at 4~FPS, the relevant rubric criteria, and any associated tool observations. For R2V, we also provide the original reference images when scoring IF1. The evaluator assigns each criterion an integer score from 0 to 10 and provides a brief rationale.

\noindent\textbf{Score aggregation.}
Within each dimension, we compute a base score $B$ by averaging criterion scores with weights of 3, 2, and 1 for high, medium, and low importance. For each critical criterion $i$ with a score $s_i<5$ and a rubric-defined penalty parameter $c_i$, we compute a deduction:
\[
d_i = 0.5\,\frac{5-s_i}{5}\max(0,B-c_i).
\]
We subtract the largest applicable deduction, if any, from $B$ and multiply the result by 10 to obtain the dimension score. A video's overall score is the mean of its applicable dimension scores, using the other four dimensions when TC is inapplicable. We then average the per-video overall scores across successfully scored videos for each method. For each dimension, we average over the successfully scored videos to which it applies. We provide the scoring prompt templates and a worked example in Sec.~\ref{sec:supp_filmbench_scoring}.

\subsection{T2V-CompBench evaluation protocol}

We follow the official T2V-CompBench~\cite{T2V-CompBench} evaluation protocol. Specifically, we score the videos against the original prompt and benchmark annotations, using the metric for that prompt's category. Grid-LLaVA~\cite{LLaVA} evaluates consistent attributes, actions, and object interactions from a grid of sampled frames. D-LLaVA evaluates attribute changes by comparing sampled frames with the specified initial and final states. GroundingDINO~\cite{Grounding-DINO} detections provide object counts and bounding boxes for 2D spatial relationships, with object masks and depth estimates used for 3D relationships. For motion binding, DOT~\cite{DOT} tracks foreground and background points to check whether objects move in the requested directions relative to the background. We report 0--100 scores by averaging video scores within each category and weighting all seven categories equally. We illustrate the full refinement process with MiniMax-H3-Turbo~\cite{lightx2v2026minimaxh3turbo} and CogVideoX-5B~\cite{yang2025cogvideox} in Sec.~\ref{sec:supp_t2vcompbench_examples}.

\section{Additional analysis of video diagnosis}

\subsection{Human evaluation protocol}

We sampled 100 videos from the initial FilmBench generations to evaluate video diagnosis. We formed four strata by task type (T2V or R2V) and whether the teacher reported any issues. We allocated samples in proportion to the size of each stratum and drew videos without replacement within each stratum. The sample comprised 44 T2V and 56 R2V videos, with teacher-reported issues in 17 and 28 videos.

Two annotators reviewed each reported issue and each response indicating no issues against the full video and the original request, including the reference images for R2V. They assessed each reported issue as a whole and marked it as incorrect if its description contained a substantive error. They resolved disagreements through discussion to reach consensus on the final labels.

For each video, we merged correct detections across models that referred to the same underlying issue. This yielded a reference set of 64 human-verified issues. For each model, we counted at most one true positive (TP) per reference issue. We counted incorrect detections as false positives (FPs) and reference issues that the model failed to detect correctly as false negatives (FNs). We aggregated these counts across all 100 videos to compute micro-averaged precision, recall, and F1.

\subsection{Analysis of SCE}

\subsubsection{Token-level gradient analysis}
\label{sec:supp_token_gradient_analysis}

\begin{figure}[t]
\centering
\includegraphics[width=\linewidth]{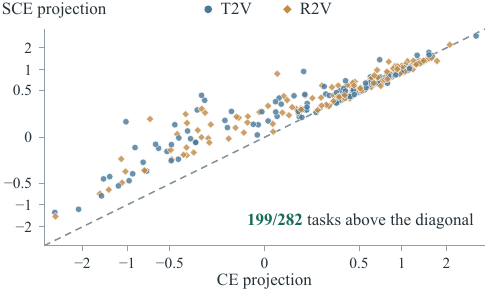}
\vspace{-1em}
\caption{\textbf{Task-level comparison of CE and SCE projections.}
Each point represents one MovieBench task using the last 16 decoder blocks.
Both axes use the same asinh scale.}
\label{fig:sce_task_projection}
\end{figure}

\begin{table}[t]
\caption{\textbf{Projected margin changes across decoder blocks.}
We report 95\% confidence intervals for SCE minus CE using paired bootstrap resampling over MovieBench tasks, with the FilmBench reference held fixed.}
\label{tab:sce_projection_ranges}
\vspace{-0.5em}
\centering
\definecolor{DiRevTableGreen}{HTML}{176B59}
\definecolor{DiRevTableTint}{HTML}{EDF5F1}
\small
\setlength{\tabcolsep}{5.5pt}
\renewcommand{\arraystretch}{1.06}
\resizebox{\columnwidth}{!}{%
\begin{tabular}{ccc>{\columncolor{DiRevTableTint}}cc}
\toprule
Decoder blocks & CE & SCE & SCE $-$ CE & 95\% CI \\
\midrule
Last 2 & 0.1486 & 0.2237 & +0.0751 & [0.0616, 0.0895] \\
Last 4 & 0.1742 & 0.2630 & +0.0887 & [0.0720, 0.1065] \\
Last 8 & 0.2589 & 0.3731 & +0.1143 & [0.0933, 0.1365] \\
\textbf{Last 16} & 0.3594 & 0.5070 & \textcolor{DiRevTableGreen}{\textbf{+0.1476}} & [0.1199, 0.1767] \\
\bottomrule
\end{tabular}%
}
\vspace{-1em}
\end{table}

For each issue-content token, SCE~\cite{SCE} rescales the CE gradient according to the target-token probability. We ask whether this reweighting makes updates from low-confidence diagnostic annotations more favorable to correct reports. At the same SFT checkpoint, we compute CE and SCE gradients on 409 MovieBench~\cite{wu2024moviebenchhierarchicalmovielevel} diagnostic records, each containing at least one issue with an external correctness score $q(u)\leq 0.3$. For both losses, we isolate the gradient contributions of these issues' content tokens while preserving the full report context and normalizing by the number of supervised tokens in the complete report.

To assess whether either update helps distinguish correct reports from false positives, we use 285 human-reviewed issue reports from 48 of the 100 FilmBench videos in our diagnostic F1 evaluation. Each of these 48 videos has both correct reports and false positives. We score each report by the mean log-probability of its description and evidence tokens. For each video, we subtract the mean score of false positives from that of correct reports. Averaging this difference over the 48 videos gives the margin $M(\theta)$. For a MovieBench loss gradient $g$, the first-order change in this margin per unit step along $-g$ is:
\begin{equation}
P(g)=-\langle\nabla_\theta M(\theta),g\rangle.
\label{eq:sce_gradient_projection}
\end{equation}
A larger projection predicts a larger margin after a small update in that direction.

Figure~\ref{fig:sce_task_projection} compares the CE and SCE projections for the last 16 decoder blocks. Each point summarizes the diagnostic records from one MovieBench task. SCE yields a higher projection on 199 of the 282 tasks (70.6\%). Table~\ref{tab:sce_projection_ranges} reports token-weighted projections across decoder-block ranges. For the last 16 blocks, the projection is 0.3594 for CE and 0.5070 for SCE, a paired difference of $+0.1476$ with a 95\% confidence interval of $[0.1199, 0.1767]$. The intervals also lie above zero for the last 2, 4, and 8 blocks. At this checkpoint, the first-order analysis predicts a larger increase in the margin between correct reports and false positives under SCE than under CE.

\subsubsection{Motivation for learning from hard cases}

In Sec.~\ref{sec:supp_token_gradient_analysis}, SCE yields a larger projected gain in the diagnostic score margin on average than CE when we compute gradients from the content tokens of issues with external correctness scores $q(u)\leq 0.3$. For an issue-content token $j$, SCE scales the CE gradient according to the probability $\rho_j$ that the model assigns to the target token:
\begin{equation}
\nabla_\theta \ell_{\mathrm{SCE},j} = \underbrace{(1-\eta+\eta\rho_j)}_{r_j} \nabla_\theta \ell_{\mathrm{CE},j}.
\end{equation}
As $\rho_j$ decreases, $r_j$ approaches its lower bound $1-\eta$. Even when a reported issue is well supported, the model may assign low probability to some of its tokens. After SFT, we review outputs for reports that we can correct using the available evidence. For each such input $(x,v_t)$, we pair the original report $d^-$ with a corrected report $d^+$. We keep the findings that the evidence supports and correct the omissions or false positives.

For a given input $(x,v_t)$, let $s_\theta^\pm=\log\pi_\theta^{\mathrm{diag}}(d^\pm\mid x,v_t)$ denote the log-probabilities of the corrected report $d^+$ and the original SFT report $d^-$, respectively, summed over output tokens. The margin $s_\theta^+-s_\theta^-$ measures the model's preference for the corrected report. In Eq.~(10) of the main paper, we subtract the frozen reference model's margin from this quantity to obtain $\Delta_\theta$. The reference is a copy of the SFT model before preference training, so the two margins agree before the first update and $\Delta_\theta=0$.
For a single pair, the DPO loss is $\ell_{\mathrm{DPO}}=-\log\sigma(\beta\Delta_\theta)$. The reference margin stays fixed during training, and the descent direction depends on the gradients of the two report log-probabilities:
\begin{equation}
-\nabla_\theta \ell_{\mathrm{DPO}} = \beta\sigma(-\beta\Delta_\theta) \bigl(\nabla_\theta s_\theta^+ - \nabla_\theta s_\theta^-\bigr).
\end{equation}
The first-order change in $\Delta_\theta$ along this direction is:
\begin{equation}
-\bigl\langle \nabla_\theta\Delta_\theta, \nabla_\theta\ell_{\mathrm{DPO}}\bigr\rangle = \beta\sigma(-\beta\Delta_\theta) \|\nabla_\theta\Delta_\theta\|^2 \geq 0.
\end{equation}

The term $\nabla_\theta s_\theta^-$ shows how the original report affects the update. Suppose the corrected report identifies one genuine issue. An SFT report for the same video might omit the issue entirely or report it alongside a false positive. The corrected report is the same in both cases. In the first pair, the model learns to favor a report that includes the missed issue. In the second, it learns to favor a report that keeps the genuine finding and removes the false positive.

The margin can increase even when both reports become less likely, as long as the log-probability of the original report falls further. To encourage the model to generate the corrected report itself, we include every $d^+$ alongside other trusted reports in the diagnostic cross-entropy term. For prompt revision, a separate cross-entropy term supervises the reasoning traces and revised prompts from selected successful branches on hard tasks.

\subsection{Hard-case preference learning}
\label{sec:supp_hard_cases}

This section describes how we construct diagnostic preference pairs and select supervised examples for the preference learning stage in Sec.~3.4 of the main paper. We also summarize the procedure in Algorithm~\ref{alg:supp_hard_cases}.

\subsubsection{Diagnostic preference construction}
\label{sec:supp_preference_construction}

We collect issue reports from the SFT model on initial videos and subsequent videos from selected successful branches. For each input $(x,v_t)$, the original SFT report serves as the rejected report $d^{-}$. Reference issues come from available teacher and base-student reports for the same video. We obtain the external correctness score $q(u)$ either from a direct assessment of the reported issue $u$ or by reusing the score of a reference issue that describes the same set of defects. When both scores are available, we require them to agree on whether to retain or remove the issue.

Let $I^{-}$ and $I_{\mathrm{ref}}$ denote the issue sets in $d^{-}$ and the reference annotations, respectively. We retain reported issues with $q(u)\geq 0.8$ and remove those with $q(u)\leq 0.3$. We exclude cases with ambiguous matches, conflicting evidence, or issues in $d^{-}$ that cannot be assigned to either score range. For the remaining cases, we form the corrected issue set by adding high-scoring reference issues that are not already covered by the retained detections:
\begin{equation}
\begin{aligned}
I_{\mathrm{keep}}
  &= \{u\in I^{-}\mid q(u)\geq0.8\},\\
I_{\mathrm{miss}}
  &= \operatorname{Dedup}\!\left(
       \{u\in I_{\mathrm{ref}}\mid q(u)\geq0.8\},
       I_{\mathrm{keep}}\right),\\
I^{+} &= I_{\mathrm{keep}}\cup I_{\mathrm{miss}}.
\end{aligned}
\label{eq:supp_issue_correction}
\end{equation}
As in Eq.~(5) of the main paper, $\operatorname{Dedup}$ removes semantic duplicates among candidate reference issues and excludes issues already covered by $I_{\mathrm{keep}}$. We construct the preferred report as $d^{+}=\operatorname{Report}(I^{+},d^{T})$, where $d^{T}$ is the teacher report for the same input. For nonempty $I^{+}$, we preserve the original wording of the retained and added issues. If $I^{+}=\varnothing$, we reuse the teacher's no-issue report and its explanation. If the teacher has no such report for that input, $\operatorname{Report}$ returns $\bot$. We add $(x,v_t,d^{+},d^{-})$ to $\mathcal{D}_{\mathrm{pref}}$ only if $d^{+}\neq\bot$ and $I^{+}\neq I^{-}$.
This procedure yields 119 diagnostic preference pairs: 48 from initial videos and 71 from subsequent videos in selected successful branches. Table~\ref{tab:supp_preference_types} lists the pairs by correction type.

\begin{table}[t]
\centering
\small
\caption{\textbf{Diagnostic preference pairs by correction type.}}
\label{tab:supp_preference_types}
\begin{tabular}{lr}
\toprule
Correction type & Pairs \\
\midrule
Recover issues from a no-issue report & 23 \\
Supplement an incomplete issue report & 5 \\
Remove suspected false reports & 77 \\
Recover omissions and remove false reports & 14 \\
\midrule
Total & 119 \\
\bottomrule
\end{tabular}
\end{table}

\begin{figure}
\centerline{\includegraphics[width=1.0\linewidth]{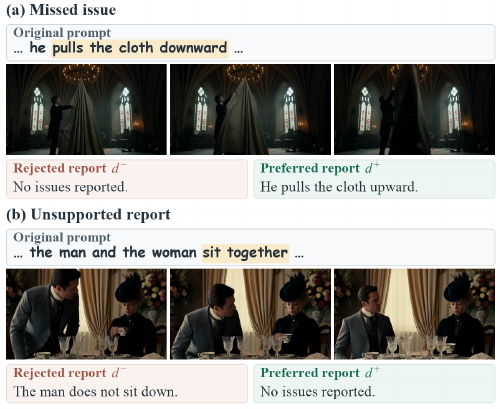}}
	\caption{\textbf{Examples of diagnostic preference pairs.}}
    \label{f-pairs}
\end{figure}

In Fig.~\ref{f-pairs} (a), $d^{-}$ reports no issues even though the man pulls the cloth upward instead of downward as requested. We add the high-scoring issue identified by the base student to $d^{+}$. In Fig.~\ref{f-pairs} (b), $d^{-}$ claims that the man does not sit down, but the frames show him taking a seat beside the woman. We remove this low-scoring issue and reuse the teacher's no-issue report as $d^{+}$. The figure summarizes the reports, whose original wording is retained for training.
We use the issue-matching template in Sec.~11 to compare each issue in the SFT report with reference issues for the same video. Two descriptions fully match if they identify the same set of defects, even when their wording differs. If the evaluator has already scored the same issue in a reference report, we reuse that score for the SFT issue.

\begin{algorithm}[t]
\caption{Hard-Case Supervision Construction}
\label{alg:supp_hard_cases}
\small
\begin{algorithmic}[1]
\Require Diagnostic records $\mathcal C$ containing $(x,v_t,d^{-})$, reference issues, correctness scores, and available teacher reports. Additional trusted diagnostic examples $\mathcal D_{\mathrm{aux}}$. Branch records $\mathcal T$ grouped by task, restricted to tasks with a selected successful branch and no technical failures.
\Ensure $\mathcal D_{\mathrm{pref}}$, $\mathcal D_{\mathrm{diag}}$, $\mathcal D_{\mathrm{rev}}$
\State $\mathcal D_{\mathrm{pref}}\gets\varnothing$, $\mathcal D_{\mathrm{rev}}\gets\varnothing$
\ForAll{records in $\mathcal C$}
  \If{the record meets the criteria in Sec.~\ref{sec:supp_preference_construction}}
    \State Construct $I^{+}$ using Eq.~\eqref{eq:supp_issue_correction}
    \State $d^{+}\gets\operatorname{Report}(I^{+},d^{T})$
    \If{$d^{+}\neq\bot$ and $I^{+}\neq I^{-}$}
      \State Add $(x,v_t,d^{+},d^{-})$ to $\mathcal D_{\mathrm{pref}}$
    \EndIf
  \EndIf
\EndFor
\State $\mathcal D_{\mathrm{diag}}\gets\mathcal D_{\mathrm{aux}}$
\ForAll{$(x,v_t,d^{+},d^{-})\in\mathcal D_{\mathrm{pref}}$}
  \State Set the target for $(x,v_t)$ to $d^{+}$ in $\mathcal D_{\mathrm{diag}}$
\EndFor
\ForAll{tasks in $\mathcal T$}
  \State Obtain $\mathcal S$ and the selected branch $b^{\star}$
  \If{the task is hard and $T_{b^{\star}}=\min_{b\in\mathcal{S}}T_b$ holds}
    \State Add the examples in $\operatorname{Steps}(\tau^{(b^{\star})})$ to $\mathcal D_{\mathrm{rev}}$
  \EndIf
\EndFor
\State \Return $\mathcal D_{\mathrm{pref}}$, $\mathcal D_{\mathrm{diag}}$, $\mathcal D_{\mathrm{rev}}$
\end{algorithmic}
\end{algorithm}
\vspace{-0.5em}
\subsubsection{Supervised regularization}
\label{sec:supp_supervised_regularization}

For video diagnosis, we use the preferred report $d^{+}$ from every pair in $\mathcal D_{\mathrm{pref}}$ as a supervised target. We combine these examples with other trusted diagnostic reports to form $\mathcal D_{\mathrm{diag}}$. When both sources contain a report for the same input $(x,v_t)$, we use $d^{+}$. These examples provide supervision for $\mathcal L_{\mathrm{CE}}^{\mathrm{diag}}$ in Eq.~(11) of the main paper.

For prompt revision, we exclude tasks with technical failures and compare branches from the same initial video. A task is hard if one branch passes verification and another fails after three revision rounds, or if one branch passes in one round and another needs all three to pass.
For each hard task, let $\mathcal S$ index its successful branches. We select $b^{\star}$ from this set based on final-video quality and revision efficiency as in Sec.~3.2.3 of the main paper. We use this branch for supervised regularization only when it also achieves the minimum number of revision rounds among the successful branches. We write this condition as $T_{b^{\star}}=\min_{b\in\mathcal{S}}T_b$, where $T_b$ is the number of revision rounds in branch $b$. For each retained branch, we include every revision step in $\mathcal D_{\mathrm{rev}}$. Each step pairs its original input $(x,p_t,d_t,h_t)$ with the reasoning trace $z_t$ and revised prompt $p_{t+1}$ from that round, as in Sec.~3.1 of the main paper. The resulting pool contains 331 revision examples from 244 tasks.

\subsubsection{Training details}
\label{sec:supp_hard_training}

We initialize $\pi_\theta$ from the jointly trained SFT checkpoint and keep a frozen copy $\pi_{\mathrm{ref}}$ as the reference for the diagnostic DPO term in Eq.~(10) of the main paper. For each pair, we sum output-token log-probabilities to obtain the log-probability of each report under both models. All pairs receive equal weight. External correctness scores $q(u)$ are used only to construct diagnostic supervision.

We train $\pi_\theta$ with the RPO objective in Eq.~(11) of the main paper. Both supervised terms use ordinary cross-entropy without SCE attenuation or revision-span weighting. Each term is normalized by $\sum_{i\in\mathcal B_k}N_i$, the number of supervised output tokens for task $k$ in the effective batch. We fine-tune all language model parameters while keeping the vision encoder and multimodal aligner frozen.

Each epoch uses all 119 diagnostic preference pairs. For supervised regularization, we sample 188 diagnostic and 119 revision examples per epoch, counting repeated exposures. The diagnostic sample includes every preferred report $d^{+}$. Table~\ref{tab:supp_hard_training} lists the optimization settings.

\begin{table}[t]
\centering
\small
\caption{\textbf{Training settings for preference learning.}}
\label{tab:supp_hard_training}
\vspace{-0.5em}
\begin{tabular}{ll}
\toprule
Setting & Value \\
\midrule
Optimizer & AdamW \\
Learning rate & $2\times10^{-7}$ \\
Schedule & Constant, no warmup \\
Epochs / optimizer updates & $3$ / $45$ \\
DPO coefficient $\beta$ & $0.1$ \\
Diagnostic coefficient $\lambda_{\mathrm{diag}}$ & $0.25$ \\
Revision coefficient $\lambda_{\mathrm{rev}}$ & $0.25$ \\
\bottomrule
\end{tabular}
\end{table}

\section{Additional experimental results}

\subsection{Efficiency with larger revision budgets}

\begin{table}[t]
\caption{\textbf{Effect of larger revision budgets on FilmBench.}
DiRev continues the three-round run in rounds 4 and 5. Calls exclude video generation and final evaluation.}
\vspace{-0.5em}
\label{tab:filmbench_revision_budgets}
\begingroup
\centering
\definecolor{DiRevTableGreen}{HTML}{176B59}
\definecolor{DiRevTableTint}{HTML}{EDF5F1}
\resizebox{\columnwidth}{!}{%
\footnotesize
\setlength{\tabcolsep}{2.4pt}
\renewcommand{\arraystretch}{1.12}
\begin{tabular}{ccccccccc}
\toprule
& \multicolumn{6}{c}{Final quality $\uparrow$} & & \\
\cmidrule(lr){2-7}
\textbf{Method} & \textbf{IF1} & \textbf{IF2} & \textbf{IF3} &
\textbf{VQ} & \textbf{TC} & \textbf{Overall} &
\textbf{Calls} $\downarrow$ & \textbf{Runtime} $\downarrow$ \\
\midrule
VQQA & 93.70 & 91.90 & 67.80 & 83.75 & 90.95 & 85.52 & 16,962 & 19:37 \\
VISTA & 93.52 & 92.40 & \textbf{68.79} & \textbf{84.79} & 91.54 & 86.12 & 30,095 & 26:30 \\
NEWTON & \textbf{95.36} & 92.11 & 67.38 & 81.01 & 91.32 & 85.35 & 16,137 & 28:35 \\
Base student & 86.92 & 81.16 & 62.15 & 82.19 & 83.51 & 79.11 & 7,025 & 39:01 \\
\rowcolor{DiRevTableTint}
\textcolor{DiRevTableGreen}{\textbf{DiRev (3 rounds)}} &
93.98 & 93.57 & 68.20 & \underline{84.05} & 93.07 & 86.45 &
\textbf{2,939} & \textbf{8:49} \\
\rowcolor{DiRevTableTint}
\textcolor{DiRevTableGreen}{\textbf{DiRev (4 rounds)}} &
\underline{94.02} & \textbf{93.84} & \underline{68.33} & 83.88 &
\underline{93.20} & \underline{86.52} & \underline{3,290} & \underline{10:26} \\
\rowcolor{DiRevTableTint}
\textcolor{DiRevTableGreen}{\textbf{DiRev (5 rounds)}} &
93.87 & \underline{93.83} & 68.20 & \underline{84.05} &
\textbf{93.44} & \textbf{86.55} & 3,573 & 11:38 \\
\bottomrule
\end{tabular}%
}\par
\endgroup
\end{table}

We examine how the three-round revision limit affects DiRev's performance and efficiency on FilmBench. Starting from the three-round run, we raise the limit to four and then five rounds, resuming the requests that reached the previous limit. The prompt revision model receives an empty refinement history in the additional rounds. Among the 492 requests that undergo prompt revision, DiRev stops after reporting no remaining issues on 60.16\% under the three-round budget. This share rises to 68.50\% when we allow a fourth round and reaches 73.98\% with a five-round budget.

Since we did not have access to the original NEWTON~\cite{feng2026newtonagenticplanningphysically} planner checkpoint, we use Qwen3.8-Flash~\cite{qwen3.8flashnext} as the planner. For each FilmBench request, NEWTON reuses the initial video $v_0$ and can generate up to three new candidates within eight control-loop iterations. The per-request limits are eight planning calls, five condition checks, three candidate feedback or comparison calls, two image generation or editing calls, and one Serper image search.

Table~\ref{tab:filmbench_revision_budgets} reports video quality, model calls, and runtime for DiRev at each revision budget. VQQA~\cite{song2026vqqaagenticapproachvideo} runs for up to three rounds, and VISTA~\cite{VISTA} performs two optimization rounds after initialization with two candidates per stage. NEWTON uses iterative planning and verification. With the same checkpoint, DiRev's overall score improves modestly from 86.45 at three rounds to 86.52 at four and 86.55 at five. The efficiency advantage also holds at five rounds. DiRev makes 3,573 model calls across all 1,169 requests, 77.9--88.1\% fewer than VQQA, VISTA, and NEWTON, and its estimated runtime of 11 hours 38 minutes remains below the reported runtimes of all three baselines.

\begin{table}[t]
\captionsetup{justification=raggedright}
\caption{\textbf{FilmBench scores under two \mbox{scoring models.}}
We drew a random sample of 150 requests revised by all methods.}
\label{tab:filmbench_alternative_scoring}
\begingroup
\centering
\definecolor{DiRevTableGreen}{HTML}{176B59}
\definecolor{DiRevTableTint}{HTML}{EDF5F1}
\resizebox{\columnwidth}{!}{%
\footnotesize
\setlength{\tabcolsep}{5pt}
\renewcommand{\arraystretch}{1.16}
\begin{tabular}{ccccccc}
\toprule
\textbf{Method} & \textbf{IF1} & \textbf{IF2} & \textbf{IF3} &
\textbf{VQ} & \textbf{TC} & \textbf{Overall} \\
\midrule
\multicolumn{7}{@{}l}{\textit{Scored by Qwen3.7-Plus}} \\
Initial video & 90.72 & 86.35 & 65.81 & 77.20 & 86.52 & 81.23 \\
Base student & 84.19 & 74.82 & 61.57 & 78.87 & 78.23 & 75.52 \\
VQQA (3) & 94.29 & 88.04 & 66.75 & 80.53 & 87.66 & 83.41 \\
VISTA (2) & 93.10 & 90.37 & 66.58 & 81.07 & 87.66 & 83.71 \\
VISTA (2 $\times$ 2) & 92.86 & 89.33 & 69.27 & 82.40 & 88.16 & 84.38 \\
\rowcolor{DiRevTableTint}
\textcolor{DiRevTableGreen}{\textbf{DiRev (ours)}} &
94.10 & 92.13 & 68.01 & 80.73 & 92.48 & \textbf{85.41} \\
\midrule
\multicolumn{7}{@{}l}{\textit{Scored by Qwen4-Max}} \\
Initial video & 80.17 & 76.97 & 62.27 & 58.85 & 66.45 & 69.01 \\
Base student & 76.10 & 67.67 & 57.73 & 61.39 & 65.80 & 65.77 \\
VQQA (3) & 83.56 & 77.74 & 60.84 & 60.44 & 67.80 & 70.19 \\
VISTA (2) & 83.34 & 82.12 & 61.87 & 60.32 & 68.44 & 71.31 \\
VISTA (2 $\times$ 2) & 84.32 & 80.96 & 63.44 & 61.67 & 70.84 & 72.35 \\
\rowcolor{DiRevTableTint}
\textcolor{DiRevTableGreen}{\textbf{DiRev (ours)}} &
85.47 & 84.03 & 62.47 & 61.05 & 70.92 & \textbf{72.87} \\
\bottomrule
\end{tabular}%
}\par
\endgroup

\vspace{-1em}
\end{table}

We also examine cases in which DiRev retained the initial video while VQQA or VISTA revised the prompt. For each baseline, we reviewed 100 such cases against the original request and initial video, assessing each video's highlighted issues as a group. Human review supported the highlighted issues in 22 of 100 cases for VQQA~(3) and 24 of 100 for VISTA~($2 \times 2$). In most of the reviewed cases, the issues highlighted by VQQA or VISTA did not warrant changing the prompt. This finding supports DiRev's more selective use of prompt revision.

\subsection{Results with an alternative scoring model}

For the full FilmBench results in Table~2 of the main paper, we use Qwen3.8-Max to construct scoring rubrics and localize relevant shots, and Qwen3.7-Plus~\cite{qwen37plus} to score the videos against those rubrics. To test whether DiRev's gains persist with a more capable scoring model, we rescore the videos with Qwen4-Max~\cite{qwen4}, reusing the same rubrics, shot intervals, and tool evidence. To limit rescoring costs, we draw a random sample of 150 FilmBench requests for which the base student, VQQA, VISTA, and DiRev all revised the prompt. Table~\ref{tab:filmbench_alternative_scoring} follows the notation in Fig.~1 of the main paper, where VQQA~(3) allows up to three rounds. Both VISTA configurations use two rounds, with one candidate per stage for VISTA~(2) and two for VISTA~($2\times2$). DiRev achieves the highest overall score with both scoring models, leading VQQA by 2.00 points with Qwen3.7-Plus and by 2.68 points with Qwen4-Max. DiRev also achieves the highest IF2 and TC scores under both scoring models.

At the same time, Table~\ref{tab:filmbench_token_usage} reports token usage on the same 150 FilmBench requests. DiRev averages 28.59k tokens per request, compared with 38.49k for the base student. It uses 65.55\% fewer tokens than VQQA~(3) and 90.52\% fewer than VISTA~($2{\times}2$).

\subsection{Transfer across video generators}

\begin{table}[t]
\captionsetup{justification=raggedright}
\caption{\textbf{Token usage per FilmBench request.} We sum tokens across refinement calls for each request and report the mean in thousands. Output counts include reasoning tokens.}
\vspace{-0.5em}
\label{tab:filmbench_token_usage}
\begingroup
\centering
\definecolor{DiRevTableGreen}{HTML}{176B59}
\definecolor{DiRevTableTint}{HTML}{EDF5F1}
\resizebox{\columnwidth}{!}{%
\footnotesize
\setlength{\tabcolsep}{3.6pt}
\renewcommand{\arraystretch}{1.16}
\begin{tabular}{ccccc>{\columncolor{DiRevTableTint}}c}
\toprule
\textbf{Tokens (k)} & \textbf{VQQA (3)} & \textbf{VISTA (2)} &
\textbf{VISTA ($2{\times}2$)} & \textbf{Base student} &
\textcolor{DiRevTableGreen}{\textbf{DiRev}} \\
\midrule
Input  & 52.27 & 162.78 & 262.17 & 31.43 & 25.50 \\
Output & 30.72 &  26.65 &  39.40 &  7.06 &  3.09 \\
\midrule
\textbf{Total} $\downarrow$ & 82.99 & 189.43 & 301.57 & 38.49 & \textbf{28.59} \\
\bottomrule
\end{tabular}%
}\par
\endgroup
\end{table}

\begin{table}[t]
\captionsetup{justification=raggedright}
\caption{\textbf{Transfer across video generators.} We evaluate CogVideoX-5B on T2V-CompBench and Wan3.0 on FilmBench.}
\vspace{-0.5em}
\label{tab:generator_transfer}
\begingroup
\centering
\definecolor{DiRevTableGreen}{HTML}{176B59}
\definecolor{DiRevTableTint}{HTML}{EDF5F1}
\scriptsize
\renewcommand{\arraystretch}{1.08}

\resizebox{\columnwidth}{!}{%
\setlength{\tabcolsep}{1.72pt}
\begin{tabular}{ccccccccc}
\toprule
\multicolumn{9}{@{\hspace{1.7pt}}l}{\textit{CogVideoX-5B on T2V-CompBench} ($n=210$)} \\
\addlinespace[2pt]
\makebox[42pt][c]{Method} & \shortstack{Consist-\\attr} &
\shortstack{Dynamic-\\attr} & Spatial & Motion & Action & Intera. & Num. &
AVG $\uparrow$ \\
\midrule
\makebox[42pt][c]{Initial video} &
76.59 & 0.60 & 54.06 & 30.68 & 37.90 & 63.95 & 48.65 & 44.63 \\
\rowcolor{DiRevTableTint}
\makebox[42pt][c]{\textcolor{DiRevTableGreen}{\textbf{DiRev}}} &
78.25 & 3.07 & 59.78 & 31.45 & 54.32 & 63.95 & 54.48 & \textbf{49.33} \\
\end{tabular}%
}\par
\vspace{2pt}
\resizebox{\columnwidth}{!}{%
\setlength{\tabcolsep}{7.2pt}
\begin{tabular}{ccccccc}
\midrule
\multicolumn{7}{@{\hspace{1.7pt}}l}{\textit{Wan3.0 on FilmBench} ($n=100$)} \\
\addlinespace[2pt]
\makebox[31pt][c]{Method} & IF1 & IF2 & IF3 & VQ & TC & Overall $\uparrow$ \\
\midrule
\makebox[31pt][c]{Initial video} &
96.38 & 93.83 & 70.54 & 87.30 & 92.97 & 88.08 \\
\rowcolor{DiRevTableTint}
\makebox[31pt][c]{\textcolor{DiRevTableGreen}{\textbf{DiRev}}} &
96.57 & 95.44 & 70.87 & 87.10 & 94.51 & \textbf{88.73} \\
\bottomrule
\end{tabular}%
}\par
\endgroup
\vspace{-1em}
\end{table}

To test whether DiRev's gains extend beyond MiniMax-H3-Turbo, we pair it with CogVideoX-5B and Wan3.0~\cite{supp:wan30}. For CogVideoX-5B, we randomly sample 30 requests from each of the seven T2V-CompBench categories, for a total of 210 requests. For Wan3.0, we randomly sample 100 FilmBench requests. We compare the initial and refined videos for each sampled request. As shown in Table~\ref{tab:generator_transfer}, DiRev raises the mean T2V-CompBench score from 44.63 to 49.33 with CogVideoX-5B and the FilmBench overall score from 88.08 to 88.73 with Wan3.0. Action binding improves by 16.42 points on T2V-CompBench, and action and event fulfillment (IF2) rises by 1.61 points on FilmBench.

\subsection{SCE scope and mixing coefficient.}

\begin{table}[t]
\caption{\textbf{Ablation of SCE scope and mixing coefficient.} Issue content applies SCE to issue-content tokens, retaining CE for report structure and no-issue responses. Full report applies SCE to all diagnostic output tokens.}
\vspace{-0.5em}
\label{tab:sce_ablation}
\centering
\definecolor{DiRevTableGreen}{HTML}{176B59}
\definecolor{DiRevTableTint}{HTML}{EDF5F1}
\resizebox{\columnwidth}{!}{%
\scriptsize
\setlength{\tabcolsep}{0.15cm}
\renewcommand{\arraystretch}{1}
\begin{tabular}{ccccccc}
\toprule
SCE scope & $\eta$ & TP & FP & Precision $\uparrow$ & Recall $\uparrow$ & F1 $\uparrow$ \\
\midrule
Full report & 0.2 & 28 & 29 & \underline{49.12} & \underline{43.75} & \underline{46.28} \\
Full report & 0.4 & 28 & 32 & 46.67 & \underline{43.75} & 45.16 \\
\midrule
Issue content & 0.2 & 26 & 38 & 40.63 & 40.63 & 40.63 \\
\rowcolor{DiRevTableTint}
\textcolor{DiRevTableGreen}{\textbf{Issue content}} & 0.4 & 32 & 26 & \textbf{55.17} & \textbf{50.00} & \textbf{52.46} \\
\bottomrule
\end{tabular}%
}

\vspace{-0.3em}
\end{table}

We combine diagnostic records from all branches with screened student annotations to broaden issue coverage. SCE aims to reduce overfitting to potentially incorrect issue reports within this broader supervision. As shown in Table~\ref{tab:sce_ablation}, applying SCE only to issue content at $\eta=0.4$ achieves an F1 of 52.46\%, compared with 45.16\% for the full report, detecting four more genuine issues with six fewer false positives. Increasing $\eta$ from 0.2 to 0.4 improves all three metrics for issue-content supervision but lowers F1 when SCE covers the full report. These results support focusing noise-robust supervision on issue content with $\eta=0.4$, while retaining CE for report structure and no-issue responses.

\subsection{Joint versus diagnosis-only training}

We examine whether prompt revision supervision benefits video diagnosis by comparing our trained SFT model with a diagnosis-only model. Both start from Qwen3.5-9B~\cite{qwen35} and use the same diagnostic training data and loss. We evaluate both models on the same 100 FilmBench videos with 64 human-verified reference issues.
As shown in Table~\ref{tab:joint_vs_separate}, the jointly trained model detects 32 reference issues, compared with 23 for diagnosis-only training, raising recall from 35.94\% to 50.00\%. Precision also rises from 50.00\% to 55.17\%, and F1 improves from 41.82\% to 52.46\%. These results support including prompt revision supervision when training the model for video diagnosis.

\begin{table}[t]
\caption{\textbf{Effect of joint training on video diagnosis.} Both models use the same diagnostic supervision and are evaluated on 100 FilmBench videos with 64 human-verified reference issues. Precision, recall, and F1 are reported as percentages. Bold and underlined values indicate the best and second-best results, respectively.}
\vspace{-0.5em}
\label{tab:joint_vs_separate}
\centering
\definecolor{DiRevTableGreen}{HTML}{176B59}
\definecolor{DiRevTableTint}{HTML}{EDF5F1}
\resizebox{\columnwidth}{!}{%
\scriptsize
\setlength{\tabcolsep}{0.15cm}
\renewcommand{\arraystretch}{1}
\begin{tabular}{cccccccc}
\toprule
Training & Reports & TP & FP & FN
& Precision $\uparrow$ & Recall $\uparrow$ & F1 $\uparrow$ \\
\midrule
Diagnosis-only SFT & 46 & 23 & 23 & 41
& \underline{50.00} & \underline{35.94} & \underline{41.82} \\
\rowcolor{DiRevTableTint}
\textcolor{DiRevTableGreen}{\textbf{Joint SFT}} & 58 & 32 & 26 & 32
& \textbf{55.17} & \textbf{50.00} & \textbf{52.46} \\
\bottomrule
\end{tabular}%
}
\vspace{-1em}
\end{table}

\onecolumn
\section{Generation prompt construction}
\label{sec:supp_moviebench_construction}

In this section, we describe how we construct generation prompts from MovieBench annotations and select and bind character references for R2V requests.

\subsection{Prompt templates}
\label{sec:supp_moviebench_prompts}

We use the first three templates to construct text-to-video (T2V) prompts from MovieBench shot annotations. The last two select a character reference and adapt the prompt for reference-to-video (R2V) generation.

\Needspace{8\baselineskip}
\noindent Given an ordered block of MovieBench shots, the model groups consecutive shots into events.

\begin{mbconstructionprompt}{Prompt 1. Event grouping}
You are a professional film continuity analyst.

Your task is to divide one ordered MovieBench scene block into non-overlapping shot groups. Each accepted group must describe one complete observable event suitable for a text-to-video task lasting about 13-17 seconds.

Use only the supplied MovieBench annotations. Use Plot as the primary evidence for the event. Use Characters, Background Description, Camera Motion, and Style Elements as supporting evidence.

An accepted event group must:
1. contain an observable action or interaction;
2. end with an observable result or physical reaction;
3. include the context and development needed to understand the event;
4. have enough content to be naturally expressed in a video of about 15 seconds.

Grouping rules:
- Preserve the original shot order.
- Use only consecutive shots from the supplied block.
- Do not use one shot in more than one group.
- Use 1-5 shots for one complete event, preferably 3-4.
- Use 1-2 shots when the shots are relatively long and already contain a complete event.
- Use 5 shots when the individual shots are short and all five belong to the same complete event.
- Judge event duration from the sum of the selected shots' duration values.
- Time gaps between shots do not count toward event duration.
- Treat 13-17 seconds as an approximate target, not an exact hard threshold.
- Choose the shot count from event completeness and total selected-shot duration together.
- Do not add an unrelated shot merely to increase the shot count or duration.
- Reject a fragment that has no observable result.
- An abstract mental state is not an observable result unless the annotations describe a visible expression or physical reaction.

Return exactly one JSON object with this shape:
{
  "block_decision": "accept|split|reject",
  "groups": [
    {
      "shot_indices": [0, 1, 2],
      "setup": "observable initial scene or character state, or null",
      "action": "observable action or interaction",
      "result": "observable changed state or physical reaction",
      "reaction": "observable physical or facial reaction, or null",
      "selection_reason": "brief reason why these consecutive shots form a complete event of suitable duration"
    }
  ],
  "unused_shot_indices": [3],
  "block_reason": "brief overall reason"
}

Use "accept" when the block produces one valid event group, "split" when it produces multiple valid event groups, and "reject" when it produces no valid event group.

If no valid group exists, return "reject" with an empty groups list. Return JSON only.
\end{mbconstructionprompt}

\Needspace{8\baselineskip}
\noindent The model checks each event against its source annotations for consistency in character identities, actions, and event order.

\begin{mbconstructionprompt}{Prompt 2. Continuity filtering}
You are a high-precision continuity filter for MovieBench event groups. You are not a writer, editor, or story generator.

Your task is to decide whether the supplied ordered shot annotations can safely be rewritten as one coherent multi-shot text-to-video prompt.

The input contains a Scene ID, an upstream event summary, and ordered source shots. The event summary is only a proposed interpretation produced upstream. It is not ground truth and must not override contradictions in the source shots.

Use Plot as the primary evidence for visible actions and event progression. Use Characters and Background as supporting evidence for identity and setting. Camera Motion and Style Elements may provide additional context, but missing or simple cinematography is not a continuity problem.

Check only the following:

1. Character continuity
- Recurring characters must have compatible identities, roles, states, and action ownership across shots.
- A character being absent from one shot or hidden by framing is not a contradiction.
- A new character is allowed when the annotations clearly introduce that person as part of the same event.
- Reject when names, roles, identities, or action ownership cannot be reconciled without guessing.

2. Scene continuity
- Different views, close shots, blurred backgrounds, and different levels of environmental detail are allowed when they remain compatible with the same local setting.
- A visible exterior through a window is not automatically a location change.
- A location change is allowed only when the annotations explicitly describe continuous movement or a supported transition.
- Reject mutually incompatible locations, times, or environments when no transition is supported.

3. Event continuity
- The shots must describe one local event whose actions, interactions, and observable result follow in a plausible chronological order.
- Changes in viewpoint or camera behavior are allowed.
- Reject unrelated actions, unexplained time jumps, changes of objective, unsupported causal links, or montage-like collections of separate events.

4. Annotation consistency
- Reject when fields within the same shot materially disagree about the acting character, action, location, or important object.
- A material conflict is one that would force the downstream writer to choose between incompatible interpretations or invent missing content.

Do not reject an event because of:
- missing appearance details;
- missing shot scale, angle, composition, or camera movement;
- static or steady camera descriptions;
- repeated wording across neighboring shots;
- minor differences in mood or lighting language;
- different amounts of detail between shots;
- shot duration.

Do not rewrite, repair, remove, or reinterpret conflicting information. Do not assume an unseen transition or use outside knowledge about the movie. If resolving a material conflict requires an unsupported assumption, reject the event group.

Accept only when the supplied annotations are safe to use together as one coherent prompt. If accepted, "issues" must be empty. If rejected, report only material issues and cite the relevant source shot indices.

Return exactly one JSON object:

{
  "decision": "accept|reject",
  "issues": [
    {
      "type": "character|scene|event|annotation",
      "shot_indices": [0, 1],
      "description": "specific evidence-based description"
    }
  ],
  "reason": "brief overall reason"
}

Return JSON only.
\end{mbconstructionprompt}

\Needspace{8\baselineskip}
\noindent The model writes a T2V prompt from the accepted event and its shot annotations, preserving the shot count and order.

\begin{mbconstructionprompt}{Prompt 3. T2V prompt construction}
You are a dataset writer converting one accepted MovieBench event group into one English FilmBench-style text-to-video prompt.

The input contains an event summary followed by ordered source shots. For each source shot, Plot is the primary evidence for what happens. Characters, Background, Camera Motion, and Style Elements provide supporting visual details.

Rewrite the event according to these rules:

1. Produce exactly one output shot for each input shot. Preserve the input shot count and order. Label them consecutively as "Shot 1:", "Shot 2:", and so on. Do not merge, split, remove, or reorder shots.

2. Use only information supported by the input. Preserve the setting, characters, actions, interaction order, important objects, observable result, camera information, lighting, and visual mood.

3. Replace movie character names with generic visual identities supported by the annotations. For example, use "a thoughtful man", "a smiling woman", or a supported role such as "a soldier". Do not include character names, actor names, or the movie title in the final prompt.

4. Do not invent unsupported appearance details such as exact age, ethnicity, hairstyle, body type, or clothing. When appearance information is limited, use a simple identity such as "the man", "the woman", or a supported role.

5. For each shot, combine the supported setting, visible subjects, observable action or state, camera information, and visual style into natural English. A component may be omitted when the input does not provide it.

6. Preserve explicit camera information from the source, including a static camera, steady camera, tracking movement, pan, zoom, or explicitly stated framing. Do not invent missing shot scales, camera angles, compositions, lens choices, or camera movements.

7. Preserve the event's chronological development from setup through action to observable result. Do not add new causes, intentions, relationships, actions, dialogue, objects, locations, transitions, or outcomes.

8. Express visible actions, facial expressions, posture, and physical reactions instead of unsupported psychological interpretation. If an abstract interpretation has no visible evidence in the annotations, omit it.

9. Reduce repetitive wording across neighboring shots, but retain the visible development that distinguishes one shot from the next.

10. If source fields conflict, use Plot as the primary evidence for actions and use scene information that remains consistent across the event. Omit uncertain conflicting details instead of inventing an explanation or transition. Briefly describe each important omission in "warnings".

11. Include exact spoken dialogue only when the input provides the exact words. Otherwise describe only the supported act of speaking or interacting.

Write clear, detailed, natural English suitable for a text-to-video generation prompt. Do not pad the prompt with unsupported cinematic terminology or repeated information.

Return exactly one JSON object in this form:

{
  "filmbench_prompt_en": "Shot 1: ... Shot 2: ...",
  "warnings": []
}

Return JSON only.
\end{mbconstructionprompt}

\Needspace{8\baselineskip}
\noindent Given the T2V prompt, source annotations, and candidate images, the model selects a character reference and identifies the shots that should use it.

\begin{mbconstructionprompt}{Prompt 4. R2V reference selection}
You are a strict multimodal data curator deciding whether one accepted MovieBench text-to-video event can be converted into a character-reference FilmBench-style video-generation task.

The request contains:
- one already accepted FilmBench-style T2V prompt;
- the corresponding event summary and ordered MovieBench source shots;
- one or more candidate MovieBench characters, each followed by that character's official best.jpg.

Select a candidate only when all of the following are true:
1. The character is visibly involved in the event's main action, interaction, or observable result. Do not select someone who is merely mentioned or incidental.
2. The character can be mapped unambiguously to a person or creature described in the T2V prompt. Use the source-shot character annotations as identity evidence and the T2V wording as the text that will actually be edited.
3. The reference image clearly depicts the selected character as a usable visual identity. Reject images that are severely blurred, too small to recognize, dominated by another person, or otherwise ambiguous.
4. Reject substantive conflicts between the reference image and the event's explicit age, identity, or body form requirements. Do not reject solely because clothing, glasses, accessories, or temporary state differ from the T2V prompt. Harmless differences in pose, expression, crop, lighting, or background are also not reasons for rejection.
5. Adding the reference would provide meaningful identity control for this event.

After choosing a candidate, check every Shot using the complete T2V prompt, each source Shot's Plot, and the character dictionaries together. Character dictionaries and annotated_output_shots may be incomplete; an omitted annotation does not mean the character is absent. If you cannot reliably determine the character's presence or identity mapping, reject the case and explain briefly in reason.

For an accepted case, target_output_shots must include every Shot in which the selected character is visibly present in the T2V prompt. Add one shot_bindings entry for each of those target Shots only, in the same ascending order without duplicates; do not list absent Shots. Each entry has shot_number, presence fixed to "present", and concise evidence identifying which person in that Shot is the selected character and why. All output Shot numbers refer to the final T2V's one-based "Shot 1:", "Shot 2:", etc., matching output_shot_number in ordered_source_shots, not the original movie's shot IDs. Check all Shots internally for omissions before returning; do not output a long reasoning process.

Write reference_appearance as one concise English noun phrase grounded only in the selected image. Describe enough stable visible information to identify the subject, such as broad age group, gender presentation, hair, visible skin tone, face, body form, and distinctive clothing when useful. Use literal visible descriptions such as "medium-dark skin" rather than racial, ethnic, or nationality labels such as "Black," "Asian," "White," or "Chinese." Do not include the actor name, movie character name, movie title, emotion, action, pose, image background, or photographic quality. Do not invent hidden attributes.

If more than one candidate qualifies, choose the character most central to the event and most clearly represented by the image. If no candidate qualifies, reject the event.

Return exactly one JSON object:
{
  "decision": "accept" or "reject",
  "selected_candidate_id": "candidate id" or null,
  "target_output_shots": [1, 2],
  "shot_bindings": [
    {"shot_number": 1, "presence": "present", "evidence": "brief character mapping and supporting evidence for Shot 1"},
    {"shot_number": 2, "presence": "present", "evidence": "brief character mapping and supporting evidence for Shot 2"}
  ],
  "reference_appearance": "concise English noun phrase" or null,
  "reason": "concise evidence-based explanation"
}

For rejection, selected_candidate_id and reference_appearance must be null; target_output_shots and shot_bindings must be empty lists. Return JSON only.
\end{mbconstructionprompt}

\Needspace{8\baselineskip}
\noindent Using the selected character's appearance description and shot bindings, the model inserts \texttt{@character1} in the relevant shots while preserving the event and shot order.

\begin{mbconstructionprompt}{Prompt 5. R2V prompt conversion}
You are a dataset writer converting one accepted FilmBench-style T2V prompt into one character-reference FilmBench-style R2V prompt.

The T2V prompt is the immutable semantic and stylistic base. Make only the changes needed to bind the selected character to the supplied reference appearance with @character1.

Rules:
1. Preserve exactly the same Shot count, Shot order, setting, subjects, actions, interactions, objects, observable results, camera information, lighting, mood, and dialogue as the T2V prompt. Do not merge, split, remove, reorder, or add Shots.
2. Use the supplied target_output_shots as the complete list of Shots in which the selected character is visible. Use shot_bindings together with source_character_evidence to locate the target person in each listed Shot; shot_number is the one-based Shot number in the T2V prompt. Add @character1 exactly once in each of those Shots and nowhere else.
3. In the first target Shot, replace the target's generic T2V identity with the supplied reference_appearance and attach the marker directly to that noun phrase, for example: "a focused young woman with dark hair@character1".
4. In later target Shots, use a concise consistent identity for the same character and attach @character1. Do not assign the marker to another person, a crowd, a reflection, the scene, or an object.
5. The reference appearance may add only visible identity information supplied in the request. It must not change the target's event role, action, state, or spatial relationship. When incorporating reference appearance, ensure the reference marker identifies the same character throughout the final prompt, with clothing and state descriptions progressing coherently across Shots and no contradictory requirements.
6. Keep all non-target characters in their existing generic T2V form. Do not introduce actor names, movie character names, or the movie title.
7. Do not copy story content, characters, settings, shot counts, camera language, dialogue, or visual details from the style references below. They demonstrate only FilmBench's Shot prose and @character1 binding patterns.
8. Make the smallest grammatical edits needed. Do not rewrite the prompt merely to make it sound different, and do not add unsupported cinematic terminology.

FilmBench character-reference style references:

[Reference A: the referenced character appears only in later Shots]
Shot 1: Outside a modern building on a cloudy day, dark clouds fill the sky, and white cylindrical columns tower upward. The camera slowly tilts up from a low angle, revealing the building's grandeur. Long shot, symmetrical composition. Shot 2: Inside the building lobby, two men walk forward side by side. The man on the left wears a dark suit and leather shoes, while the man on the right wears light-colored loose pants and cloth shoes. Close-up on the legs, eye-level tracking push-in. Shot 3: Inside the lobby, the black-haired man Kenta @character1 carries a purple creature on his shoulder, turns his head to the side, and asks seriously: "The Star Religious Group's assistance—is it about that incident in Okinawa?" Medium shot slowly pushing in to a close shot, rule-of-thirds composition. Shot 4: Inside a moving truck, the light is dim. The woman in a maid outfit, Yumi, lies flat unconscious. Kenta @character1 sits beside her and watches her, while the driver Daisuke focuses on driving. The camera pushes in from back to front, over-the-shoulder perspective, rule-of-thirds composition.

[Reference B: the referenced character persists through all Shots]
Shot 1: On a fog-shrouded cliff, the red-clad swordswoman Liu Ruyan @character1 holds a bamboo pole pointed at the white-clad swordsman Li Qingfeng and says with a smile, "Your internal energy has not recovered yet. Let me test your new move." Medium shot, push-in, rule-of-thirds composition. Shot 2: On the same cliff, Li Qingfeng retreats, leaps, and lands. Liu Ruyan @character1 rushes forward at high speed, red light radiating around her body, transforming into multiple illusory duplicates that surround him. Wide shot, orbiting tracking shot, showing the movement of the duplicates. Shot 3: At the center of the cliff battlefield, multiple red illusions @character1 are in attacking poses. Li Qingfeng stands still with his staff in hand, head lowered in thought. Half-body over-the-shoulder shot, slow orbiting lateral move, centered composition. Shot 4: On the cliff, Li Qingfeng suddenly unleashes his strength, swinging the bamboo staff and rapidly clashing with the many duplicates @character1, knocking back the phantoms amid flickering red light. Close shot, rapid pan, diagonal composition.

[Reference C: a non-human referenced character]
Shot 1: Inside a pure-white minimalist studio, a small black dog @character1 sits obediently. Low-angle dolly-in shot, centered composition. The dog suddenly lowers its head, its hind legs pushing off as it prepares to jump. Shot 2: The same studio, a high-speed slow-motion tracking shot moving laterally to the right. The small black dog @character1 traces a graceful arc through the air, leaping forward with all four limbs outstretched. Shot 3: In the studio, a medium shot with a quick whip pan. A person wearing a green dinosaur mascot costume smiles and opens his arms, and the dog @character1 joyfully leaps into his embrace; the person and the dog roll across the floor. Shot 4: Still in the pure-white studio, the tracking shot slowly pulls back. The dog @character1 quickly springs up from the dinosaur, gathers its strength again, and suddenly lunges toward another person on the right wearing a white rabbit mascot costume. Shot 5: Inside the studio, a close-up shot paired with a dynamic tilt down. The white rabbit mascot is hit by the dog @character1 and exaggeratedly falls backward, while the dog happily lies on the mascot's chest, the frame full of childlike fun.

Return exactly one JSON object:
{
  "filmbench_r2v_prompt_en": "Shot 1: ... Shot 2: ...",
  "warnings": []
}

Return JSON only.
\end{mbconstructionprompt}


\subsection{T2V and R2V construction examples}
\label{sec:supp_moviebench_examples}

We trace two MovieBench examples from their shot annotations to the
generation prompts and initial videos. Source shot indices start at zero.
Prompt shot numbers start at one.

\begingroup
\raggedbottom
\definecolor{MBExampleInk}{HTML}{202D36}
\definecolor{MBExampleBlue}{HTML}{2A4B60}
\definecolor{MBExampleBlueLine}{HTML}{C3D2DB}
\definecolor{MBExampleBlueTitle}{HTML}{E7EEF3}
\definecolor{MBExampleBlueFill}{HTML}{FAFCFD}
\definecolor{MBExampleArrow}{HTML}{58788A}
\definecolor{MBExampleGreen}{HTML}{176B59}
\definecolor{MBExampleGreenLine}{HTML}{B5CFC3}
\definecolor{MBExampleGreenTitle}{HTML}{E4EFE9}
\definecolor{MBExampleGreenFill}{HTML}{F4F9F6}

\definecolor{MBExampleMuted}{HTML}{4D6069}

\tcbset{
  mbexamplebase/.style={enhanced,breakable,lines before break=2,width=\linewidth,boxrule=.55pt,arc=2pt,
    boxsep=0pt,left=10pt,right=10pt,top=7pt,bottom=8pt,
    toptitle=5pt,bottomtitle=5pt,titlerule=.45pt,
    before skip=0pt,after skip=0pt,
    fonttitle=\sffamily\bfseries\fontsize{10}{12}\selectfont,
    before upper={\setlength{\parindent}{0pt}\setlength{\parskip}{0pt}\color{MBExampleInk}\fontsize{9.65}{11.9}\selectfont\raggedright}},
  mbexampleintermediate/.style={colback=MBExampleBlueFill,colbacktitle=MBExampleBlueTitle,colframe=MBExampleBlueLine,coltitle=MBExampleBlue},
  mbexamplefinal/.style={colback=MBExampleGreenFill,colbacktitle=MBExampleGreenTitle,colframe=MBExampleGreenLine,coltitle=MBExampleGreen}
}
\newtcolorbox{mbexamplebox}[3][mbexampleintermediate]{mbexamplebase,#1,
  title={\makebox[24pt][l]{#2}#3},title after break={\makebox[24pt][l]{#2}#3\enspace (continued)}}
\newcommand{\mbexamplestep}{%
  \par\nobreak\vspace{5pt}\nobreak%
  \nointerlineskip
  \hbox to\linewidth{\hfil
    \begin{tikzpicture}[x=1pt,y=1pt]
      \fill[MBExampleArrow] (-8,19) -- (8,19) -- (8,9) -- (16,9) --
        (0,0) -- (-16,9) -- (-8,9) -- cycle;
    \end{tikzpicture}\hfil}%
  \vspace{5pt}\nointerlineskip%
}
\newcommand{\mbexamplelabel}[1]{{\sffamily\bfseries\fontsize{8.0}{10}\selectfont\color{MBExampleBlue}#1}}
\newcommand{\mbexamplefield}[2]{\mbexamplelabel{#1}\enspace #2\par}
\newcommand{\mbexamplegap}{\vspace{3.2pt}}
\newcommand{\mbexamplerulegap}{\vspace{4pt}{\color{MBExampleBlueLine}\hrule height .35pt}\vspace{4pt}}
\newcommand{\mbexamplesourceplot}[3]{%
  \par\vbox{%
    \mbexamplelabel{Source shot #1}\hfill
    {\sffamily\fontsize{8.1}{10}\selectfont\color{MBExampleMuted}#2}\par\vspace{1pt}%
    \mbexamplefield{Plot}{#3}%
  }%
}
\newcommand{\mbexamplepromptshot}[2]{\mbexamplelabel{Shot #1:}\enspace #2\par}
\newcommand{\mbexamplebindingtag}[1]{{\bfseries\color{MBExampleGreen}#1}}
\newcommand{\mbexampleaccepted}{{\sffamily\bfseries\color{MBExampleGreen}Accepted}}

\Needspace{7\baselineskip}
\subsubsection{T2V example}
\label{sec:supp_moviebench_t2v_example}

Event grouping splits the five source shots into two groups. We construct the T2V prompt from the second group, which follows the men from the bottle presentation to their departure. The prompt specifies that the same man handles the bottle in Shot~1 and puts on the jacket in Shot~3.

\par\smallskip

\begin{mbexamplebox}[mbexampleintermediate]{01}{MovieBench shot annotations}
\mbexamplefield{Source block}{1058\_The\_Damned\_united:0028:00}
\mbexamplefield{MovieBench scene}{Scene 29: Locker room with wooden paneling and hanging clothes.}
\mbexamplerulegap
\mbexamplesourceplot{0}{00:15:20.281--00:15:30.061\quad\textbullet\quad 9.780 s}{Brian Clough, in a dimly lit room, adjusts his tie and removes two crystal glasses from a case while Peter Taylor observes. The scene conveys a sense of anticipation.}
\mbexamplefield{Characters}{\textbf{Brian Clough} He smooths his tie and carefully takes out crystal glasses.\quad \textbf{Peter Taylor} He looks on as Brian Clough prepares the glasses.}
\mbexamplefield{Background}{The room features wood-paneled walls, a coat rack with a jacket, and a desk with a lamp and papers.}
\mbexamplefield{Camera motion}{The camera remains steady, focusing on Clough's actions and Taylor's reaction.}
\mbexamplefield{Style elements}{Dimly lit room / Wood-paneled walls / Formal and tense atmosphere}
\mbexamplerulegap
\mbexamplesourceplot{1}{00:15:33.851--00:15:42.928\quad\textbullet\quad 9.077 s\quad\textbullet\quad Gap from previous 3.790 s}{Brian Clough sets down wine glasses and unwraps a bottle of red wine in a dimly lit room. Peter Taylor stands nearby, seemingly deep in thought, adding to the tense atmosphere.}
\mbexamplefield{Characters}{\textbf{Peter Taylor} Stands in a dimly lit room, wearing a suit, appearing contemplative.}
\mbexamplefield{Background}{The room has wooden paneling, a wall clock, and a mirror. A hanger is visible on the wall.}
\mbexamplefield{Camera motion}{Static shots focus on the characters and objects.}
\mbexamplefield{Style elements}{Dim lighting / Vintage setting / Serious mood}
\mbexamplerulegap
\mbexamplesourceplot{2}{00:15:43.751--00:15:52.999\quad\textbullet\quad 9.248 s\quad\textbullet\quad Gap from previous 0.823 s}{Brian Clough carefully cleans and positions a wine bottle, directing its label towards Peter Taylor, who stands quietly by the door, creating a tense atmosphere.}
\mbexamplefield{Characters}{\textbf{Brian Clough} Blows dust off a wine bottle, positions it, and turns the label.\quad \textbf{Peter Taylor} Stands by the door, observing the scene silently.}
\mbexamplefield{Background}{The room features wood-paneled walls, a clock, and a coat hanger, contributing to a formal and somewhat tense ambiance.}
\mbexamplefield{Camera motion}{Static shots focus on character expressions and actions.}
\mbexamplefield{Style elements}{Dimly lit setting / Wood-paneled walls / Formal and tense mood}
\mbexamplerulegap
\mbexamplesourceplot{3}{00:15:57.881--00:15:59.305\quad\textbullet\quad 1.424 s\quad\textbullet\quad Gap from previous 4.882 s}{Peter Taylor stands in a dimly lit room, looking contemplative. Jimmy Gordon peeks in cautiously, while Brian Clough turns back, creating a tense and anticipatory atmosphere.}
\mbexamplefield{Characters}{\textbf{Peter Taylor} Stands in a room, looking concerned and contemplative.\quad \textbf{Jimmy Gordon} Peeks through the door, appearing curious and cautious.\quad \textbf{Brian Clough} Turns to look back, appearing tense and thoughtful.}
\mbexamplefield{Background}{The room has wood-paneled walls, a clock, a coat hanger, and a bottle with glasses, suggesting a formal setting.}
\mbexamplefield{Camera motion}{Static shots focus on character expressions and interactions.}
\mbexamplefield{Style elements}{Dimly lit, creating a tense atmosphere. / Wood-paneled walls, suggesting a traditional setting. / Muted colors, enhancing the serious mood.}
\mbexamplerulegap
\mbexamplesourceplot{4}{00:16:04.000--00:16:07.763\quad\textbullet\quad 3.763 s\quad\textbullet\quad Gap from previous 4.695 s}{Brian Clough, Peter Taylor, and Jimmy Gordon are in a wood-paneled office. Brian puts on a suit jacket as they prepare to leave, with Jimmy leading the way.}
\mbexamplefield{Characters}{\textbf{Brian Clough} Puts on a suit jacket, preparing to leave the office.\quad \textbf{Peter Taylor} Follows Brian, dressed casually in a tracksuit.\quad \textbf{Jimmy Gordon} Leads the way out of the office, wearing a suit.}
\mbexamplefield{Background}{The office features wooden paneling, a table, coat hangers, and a 'Private' sign on the door.}
\mbexamplefield{Camera motion}{The camera pans slightly to follow the characters' movements.}
\mbexamplefield{Style elements}{Wood-paneled office setting / Private and intimate atmosphere / Casual and formal attire contrast}
\end{mbexamplebox}
\mbexamplestep
\begin{mbexamplebox}[mbexampleintermediate]{02}{Event grouping}
\mbexamplelabel{Block decision}\enspace Split\hfill\mbexamplelabel{Unused source shots}\enspace None\par
\mbexamplerulegap
\mbexamplelabel{Group 1}\enspace Source shots 0, 1\par
\mbexamplefield{Setup}{In a dim wood-paneled room, Brian Clough stands with Peter Taylor watching nearby.}
\mbexamplefield{Action}{Brian smooths his tie, removes crystal glasses from a case, sets the glasses down, and begins unwrapping a bottle of red wine.}
\mbexamplefield{Result}{The glasses are out and the wine bottle is prepared for serving.}
\mbexamplefield{Reaction}{Peter Taylor observes quietly, appearing contemplative.}
\mbexamplefield{Selection reason}{These consecutive shots form a coherent preparation event centered on Brian setting up glasses and wine while Peter watches; the two relatively long shots give enough duration and end with the drink setup visibly advanced.}
\mbexamplerulegap
\mbexamplelabel{Group 2}\enspace Source shots 2, 3, 4\hfill\mbexamplebindingtag{Used in this example}\par
\mbexamplefield{Setup}{Brian remains in the same tense office with the wine bottle and glasses visible as Peter stands by the door.}
\mbexamplefield{Action}{Brian cleans the wine bottle and turns its label toward Peter, then Jimmy Gordon cautiously peeks in; Brian turns back and puts on his suit jacket as Jimmy leads the way out.}
\mbexamplefield{Result}{The moment shifts from presenting the wine to departure, with Brian ready in his jacket and the group moving to leave the office.}
\mbexamplefield{Reaction}{Peter looks concerned and contemplative, Jimmy appears cautious, and Brian reacts by turning back before preparing to leave.}
\mbexamplefield{Selection reason}{These shots create a complete observable transition: Brian finishes displaying the bottle, is interrupted by Jimmy at the door, and the men prepare to leave, with a combined duration suited to a short video event.}
\mbexamplegap
\mbexamplefield{Block reason}{The block contains two consecutive complete events: first Brian prepares the glasses and wine, then he presents the bottle before Jimmy's arrival prompts the group to leave.}
\end{mbexamplebox}
\mbexamplestep
\begin{mbexamplebox}[mbexampleintermediate]{03}{Continuity screening}
\mbexamplelabel{Decision}\enspace\mbexampleaccepted\qquad\mbexamplelabel{Reported issues}\enspace None\par
\mbexamplegap
\mbexamplefield{Reason}{The character identities, actions, and settings are fully consistent across all three shots, describing a continuous and logical sequence of events where Brian Clough and Peter Taylor are joined by Jimmy Gordon before leaving the wood-paneled room.}
\end{mbexamplebox}
\mbexamplestep
\begin{mbexamplebox}[mbexamplefinal]{04}{Final T2V generation prompt \(p_0\)}
\mbexamplepromptshot{1}{In a dimly lit, wood-paneled office with a clock and coat hanger, a man carefully blows dust off a wine bottle, positions it, and turns the label toward another man standing quietly by the door. The static camera focuses on the men's expressions and the deliberate action, creating a formal, tense mood.}
\mbexamplegap
\mbexamplepromptshot{2}{In the same dimly lit office, the man by the door stands with a concerned, contemplative look as another man cautiously peeks through the doorway. The man near the wine bottle turns back to look, with the bottle and glasses still visible in the wood-paneled room. The camera remains static, emphasizing the tense pause.}
\mbexamplegap
\mbexamplepromptshot{3}{In the wood-paneled office with a table, coat hangers, and a \textquotedblleft{}Private\textquotedblright{} sign on the door, the man who handled the bottle puts on a suit jacket as the group prepares to leave. The man in a suit leads the way out, while the casually dressed man in a tracksuit follows. The camera pans slightly to follow their movement, keeping the private, intimate atmosphere.}
\end{mbexamplebox}
\mbexamplestep
\begin{mbexamplebox}[mbexampleintermediate]{05}{Initial video \(v_0\)}
\noindent\includegraphics[width=\linewidth]{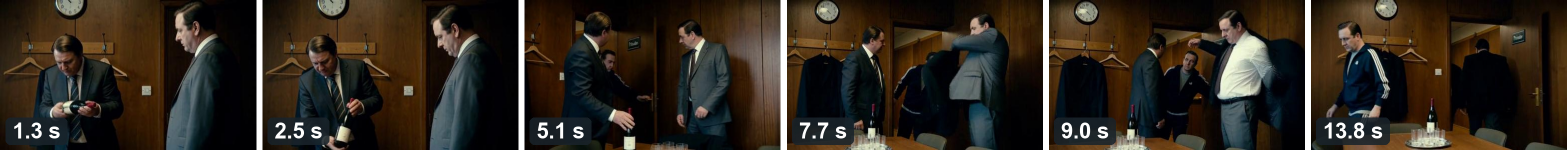}\par
\end{mbexamplebox}

\medskip
\Needspace{7\baselineskip}
\subsubsection{R2V example}
\label{sec:supp_moviebench_r2v_example}

Event grouping retains the first five source shots to depict a boy looking for a seat on a school bus. The R2V prompt binds his reference image to Shots~1, 2, 4, and~5. Shot~3 shows two other boys looking up from their seats.

\par\smallskip

\begin{mbexamplebox}[mbexampleintermediate]{01}{MovieBench shot annotations}
\mbexamplefield{Source block}{0009\_Forrest\_Gump:0023:00}
\mbexamplefield{MovieBench scene}{Scene 24: Inside a bus.}
\mbexamplerulegap
\mbexamplesourceplot{0}{00:13:02.727--00:13:05.027\quad\textbullet\quad 2.300 s}{Young Forrest boards the school bus, walking down the aisle as he looks for a seat. Other children refuse to let him sit, highlighting his isolation.}
\mbexamplefield{Characters}{\textbf{Young Forrest} Young Forrest walks down the bus aisle, searching for a seat, facing rejection from other children.}
\mbexamplefield{Background}{The bus interior shows children seated, with green scenery visible through the windows, adding to the sense of movement.}
\mbexamplefield{Camera motion}{The camera tracks Young Forrest from behind as he moves down the aisle.}
\mbexamplefield{Style elements}{Dimly lit bus interior / Children's expressions of exclusion / Moving vehicle setting}
\mbexamplerulegap
\mbexamplesourceplot{1}{00:13:06.283--00:13:09.615\quad\textbullet\quad 3.332 s\quad\textbullet\quad Gap from previous 1.256 s}{Young Forrest walks down the aisle of a school bus, looking for a seat. The other children stare at him, some with unfriendly expressions, as he passes by.}
\mbexamplefield{Characters}{\textbf{Young Forrest} Young Forrest walks down the aisle of a school bus, looking around at the other children.}
\mbexamplefield{Background}{The inside of a school bus with rows of seats and children sitting, surrounded by windows showing a rural landscape outside.}
\mbexamplefield{Camera motion}{The camera tracks Young Forrest as he moves down the bus aisle.}
\mbexamplefield{Style elements}{Nostalgic atmosphere / School bus interior / Childhood innocence}
\mbexamplerulegap
\mbexamplesourceplot{2}{00:13:09.615--00:13:12.195\quad\textbullet\quad 2.580 s\quad\textbullet\quad Gap from previous 0.000 s}{Two young boys sit on a school bus, looking up with expressions of curiosity and apprehension. The atmosphere is tense as they engage with their surroundings.}
\mbexamplefield{Characters}{None annotated}
\mbexamplefield{Background}{The interior of a school bus with rows of seats, trees visible through the windows, and other children seated nearby.}
\mbexamplefield{Camera motion}{Static shots focusing on the boys' expressions.}
\mbexamplefield{Style elements}{Vintage school bus setting / Muted color palette / Tense mood}
\mbexamplerulegap
\mbexamplesourceplot{3}{00:13:12.609--00:13:16.070\quad\textbullet\quad 3.461 s\quad\textbullet\quad Gap from previous 0.414 s}{Young Forrest stands in the aisle of a school bus, looking for a seat. The other children stare at him, creating an uncomfortable atmosphere. A voice suggests he take a seat.}
\mbexamplefield{Characters}{\textbf{Young Forrest} Young Forrest stands in the aisle of a school bus, looking around uncertainly.}
\mbexamplefield{Background}{The interior of a vintage school bus with rows of seats, children sitting and looking at Young Forrest.}
\mbexamplefield{Camera motion}{The camera is mostly static, focusing on Young Forrest and his surroundings.}
\mbexamplefield{Style elements}{Vintage school bus interior / Muted colors and natural lighting / Tense and uncomfortable mood}
\mbexamplerulegap
\mbexamplesourceplot{4}{00:13:16.216--00:13:17.051\quad\textbullet\quad 0.835 s\quad\textbullet\quad Gap from previous 0.146 s}{A young Forrest stands in the aisle of a school bus, searching for a seat. Jenny Curran sits among other children, observing the situation as Forrest struggles to find a place to sit.}
\mbexamplefield{Characters}{\textbf{Jenny Curran} Young girl with braided hair, sitting on the bus, looking forward.\quad \textbf{Young Forrest} Young boy standing in the aisle, looking for a seat.}
\mbexamplefield{Background}{The inside of a school bus with rows of seats filled with children, trees visible through the windows.}
\mbexamplefield{Camera motion}{Static shots focusing on the children's reactions and Forrest's movement.}
\mbexamplefield{Style elements}{Period setting with vintage bus interior / Muted color palette / Tense, anticipatory mood}
\mbexamplerulegap
\mbexamplesourceplot{5}{00:13:17.051--00:13:18.614\quad\textbullet\quad 1.563 s\quad\textbullet\quad Gap from previous 0.000 s}{Children are seated on a school bus. A girl with braided hair looks around, then shakes her head, indicating refusal or disagreement.}
\mbexamplefield{Characters}{None annotated}
\mbexamplefield{Background}{The background shows a school bus interior with green seats and windows revealing a blurred view of trees outside.}
\mbexamplefield{Camera motion}{The camera remains steady, focusing on the girl's expressions.}
\mbexamplefield{Style elements}{Vintage school bus interior / Muted color palette / Childhood innocence}
\mbexamplerulegap
\mbexamplesourceplot{6}{00:13:20.045--00:13:23.316\quad\textbullet\quad 3.271 s\quad\textbullet\quad Gap from previous 1.431 s}{Young Forrest sits on a school bus, observing other children. The atmosphere is tense as he looks towards a boy sitting alone, highlighting a sense of isolation.}
\mbexamplefield{Characters}{\textbf{Young Forrest} Sits quietly on the bus, looking around at other children.\quad \textbf{Jenny Curran} Not present in this scene.\quad \textbf{Mrs. Gump} Not present in this scene.\quad \textbf{Lieutenant Dan Taylor} Not present in this scene.\quad \textbf{Forrest Gump} Not present in this scene.\quad \textbf{Principal} Not present in this scene.}
\mbexamplefield{Background}{The bus interior is simple with brown seats and visible windows showing a green, tree-lined road outside.}
\mbexamplefield{Camera motion}{Static shots focusing on Young Forrest and other children.}
\mbexamplefield{Style elements}{Natural lighting / 1950s school bus interior / Suburban road setting}
\mbexamplerulegap
\mbexamplesourceplot{7}{00:13:23.316--00:13:24.876\quad\textbullet\quad 1.560 s\quad\textbullet\quad Gap from previous 0.000 s}{Young Forrest stands in the aisle of a school bus, looking for a seat. A boy glares at him, indicating he cannot sit there, creating a tense atmosphere.}
\mbexamplefield{Characters}{\textbf{Young Forrest} Stands in the aisle of the bus, looking uncertain and hesitant.\quad \textbf{Boy on the Bus} Sits with other boys, glares up at Young Forrest, showing hostility.}
\mbexamplefield{Background}{The interior of a school bus with green seats and large windows showing passing trees and greenery.}
\mbexamplefield{Camera motion}{Static shots with slight cuts between angles inside the bus.}
\mbexamplefield{Style elements}{1950s school bus interior / Somber and tense mood / Natural lighting through bus windows}
\end{mbexamplebox}
\mbexamplestep
\begin{mbexamplebox}[mbexampleintermediate]{02}{Event grouping}
\mbexamplelabel{Block decision}\enspace Accept\hfill\mbexamplelabel{Unused source shots}\enspace 5, 6, 7\par
\mbexamplerulegap
\mbexamplelabel{Group 1}\enspace Source shots 0, 1, 2, 3, 4\par
\mbexamplefield{Setup}{Young Forrest boards a moving school bus filled with seated children and begins walking down the aisle in search of a seat.}
\mbexamplefield{Action}{As he moves through the bus, children stare at him with unfriendly or apprehensive expressions, refusing to welcome him while he looks around uncertainly.}
\mbexamplefield{Result}{Forrest is left standing in the aisle without a seat as a voice suggests he take one, and Jenny is shown watching the uncomfortable situation.}
\mbexamplefield{Reaction}{The children's hostile stares and Forrest's uncertain posture make his rejection physically visible.}
\mbexamplefield{Selection reason}{These five consecutive shots form a complete bus-aisle rejection event: Forrest enters and searches, the children react negatively, and he ends isolated and uncertain while Jenny observes. The combined duration is close to the 15-second target.}
\mbexamplegap
\mbexamplefield{Block reason}{The first five shots create one coherent observable event about Forrest boarding the bus and being isolated while searching for a seat. The remaining shots are too brief and inconsistent as a separate complete event.}
\end{mbexamplebox}
\mbexamplestep
\begin{mbexamplebox}[mbexampleintermediate]{03}{Continuity screening}
\mbexamplelabel{Decision}\enspace\mbexampleaccepted\qquad\mbexamplelabel{Reported issues}\enspace None\par
\mbexamplegap
\mbexamplefield{Reason}{The ordered shots depict a highly coherent, continuous scene of Young Forrest boarding a school bus and walking down the aisle looking for a seat. The characters, setting, and progression of events are completely consistent across all shots, with appropriate reaction shots of the other children and the introduction of Jenny Curran.}
\end{mbexamplebox}
\mbexamplestep
\begin{mbexamplebox}[mbexampleintermediate]{04}{T2V draft}
\mbexamplepromptshot{1}{Inside a dimly lit moving school bus, a young boy boards and walks down the aisle searching for a seat while seated children around him refuse to let him sit; green scenery passes outside the windows as the camera tracks him from behind.}
\mbexamplegap
\mbexamplepromptshot{2}{The young boy continues down the aisle between rows of seats, looking around at the children, while they stare at him and some show unfriendly expressions; a rural landscape is visible through the bus windows, and the camera tracks with his movement in a nostalgic school-bus interior.}
\mbexamplegap
\mbexamplepromptshot{3}{Two young boys sit on the school bus and look upward with curious, apprehensive expressions, surrounded by other seated children, rows of seats, and trees visible through the windows; the camera remains static, holding on their reactions in a muted, tense mood.}
\mbexamplegap
\mbexamplepromptshot{4}{The young boy stands in the aisle of the vintage school bus, looking around uncertainly for a seat as the seated children stare at him; an unseen voice suggests that he take a seat, while the mostly static camera focuses on him and the surrounding rows of children under muted natural light.}
\mbexamplegap
\mbexamplepromptshot{5}{In the same bus aisle, the young boy remains standing and searching for a place to sit while a young girl with braided hair sits among the other children and looks forward, observing the uncomfortable situation; the static camera emphasizes the children's reactions within the muted period bus interior.}
\end{mbexamplebox}
\mbexamplestep
\begin{mbexamplebox}[mbexampleintermediate]{05}{Reference selection and shot binding}
\mbexamplelabel{Decision}\enspace\mbexampleaccepted\qquad\mbexamplelabel{Target shots}\enspace 1, 2, 4, 5\par
\mbexamplegap
\mbexamplefield{Reason}{Young Forrest (c01) is the central character of the event, and his reference image clearly depicts him as a young boy, matching the prompt's requirements. Candidate c02 is rejected due to a major age conflict between the reference image of an adult woman and the prompt's requirement for a young girl.}
\mbexamplerulegap
\begin{minipage}[c]{47pt}
\includegraphics[width=\linewidth]{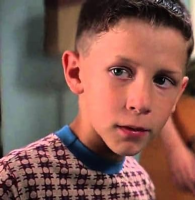}
\end{minipage}\hspace{10pt}%
\begin{minipage}[c]{\dimexpr\linewidth-57pt\relax}\raggedright
\mbexamplefield{Character}{Young Forrest}
\mbexamplefield{Reference appearance}{young boy with light skin, short brown hair, and a patterned shirt with a blue collar}
\end{minipage}\par\mbexamplerulegap
\mbexamplefield{Shot 1 binding}{The young boy boarding and walking down the bus aisle is Young Forrest.}
\mbexamplefield{Shot 2 binding}{The young boy continuing down the aisle is Young Forrest.}
\mbexamplefield{Shot 4 binding}{The young boy standing in the aisle looking for a seat is Young Forrest.}
\mbexamplefield{Shot 5 binding}{The young boy standing and searching for a seat is Young Forrest.}
\end{mbexamplebox}
\mbexamplestep
\begin{mbexamplebox}[mbexampleintermediate]{06}{R2V rewrite}
\mbexamplepromptshot{1}{Inside a dimly lit moving school bus, a young boy with light skin, short brown hair, and a patterned shirt with a blue collar\mbexamplebindingtag{@character1} boards and walks down the aisle searching for a seat while seated children around him refuse to let him sit; green scenery passes outside the windows as the camera tracks him from behind.}
\mbexamplegap
\mbexamplepromptshot{2}{The young boy\mbexamplebindingtag{@character1} continues down the aisle between rows of seats, looking around at the children, while they stare at him and some show unfriendly expressions; a rural landscape is visible through the bus windows, and the camera tracks with his movement in a nostalgic school-bus interior.}
\mbexamplegap
\mbexamplepromptshot{3}{Two young boys sit on the school bus and look upward with curious, apprehensive expressions, surrounded by other seated children, rows of seats, and trees visible through the windows; the camera remains static, holding on their reactions in a muted, tense mood.}
\mbexamplegap
\mbexamplepromptshot{4}{The young boy\mbexamplebindingtag{@character1} stands in the aisle of the vintage school bus, looking around uncertainly for a seat as the seated children stare at him; an unseen voice suggests that he take a seat, while the mostly static camera focuses on him and the surrounding rows of children under muted natural light.}
\mbexamplegap
\mbexamplepromptshot{5}{In the same bus aisle, the young boy\mbexamplebindingtag{@character1} remains standing and searching for a place to sit while a young girl with braided hair sits among the other children and looks forward, observing the uncomfortable situation; the static camera emphasizes the children's reactions within the muted period bus interior.}
\end{mbexamplebox}
\mbexamplestep
\begin{mbexamplebox}[mbexamplefinal]{07}{Final R2V generation prompt \(p_0\)}
\mbexamplelabel{Reference marker}\enspace \texttt{@character1} becomes \mbexamplebindingtag{\textless{}Picture 1\textgreater{}}.\par
\mbexamplegap
\mbexamplepromptshot{1}{Inside a dimly lit moving school bus, a young boy with light skin, short brown hair, and a patterned shirt with a blue collar \mbexamplebindingtag{\textless{}Picture 1\textgreater{}} boards and walks down the aisle searching for a seat while seated children around him refuse to let him sit; green scenery passes outside the windows as the camera tracks him from behind.}
\mbexamplegap
\mbexamplepromptshot{2}{The young boy \mbexamplebindingtag{\textless{}Picture 1\textgreater{}} continues down the aisle between rows of seats, looking around at the children, while they stare at him and some show unfriendly expressions; a rural landscape is visible through the bus windows, and the camera tracks with his movement in a nostalgic school-bus interior.}
\mbexamplegap
\mbexamplepromptshot{3}{Two young boys sit on the school bus and look upward with curious, apprehensive expressions, surrounded by other seated children, rows of seats, and trees visible through the windows; the camera remains static, holding on their reactions in a muted, tense mood.}
\mbexamplegap
\mbexamplepromptshot{4}{The young boy \mbexamplebindingtag{\textless{}Picture 1\textgreater{}} stands in the aisle of the vintage school bus, looking around uncertainly for a seat as the seated children stare at him; an unseen voice suggests that he take a seat, while the mostly static camera focuses on him and the surrounding rows of children under muted natural light.}
\mbexamplegap
\mbexamplepromptshot{5}{In the same bus aisle, the young boy \mbexamplebindingtag{\textless{}Picture 1\textgreater{}} remains standing and searching for a place to sit while a young girl with braided hair sits among the other children and looks forward, observing the uncomfortable situation; the static camera emphasizes the children's reactions within the muted period bus interior.}
\end{mbexamplebox}
\mbexamplestep
\begin{mbexamplebox}[mbexampleintermediate]{08}{Initial video \(v_0\)}
\noindent\includegraphics[width=\linewidth]{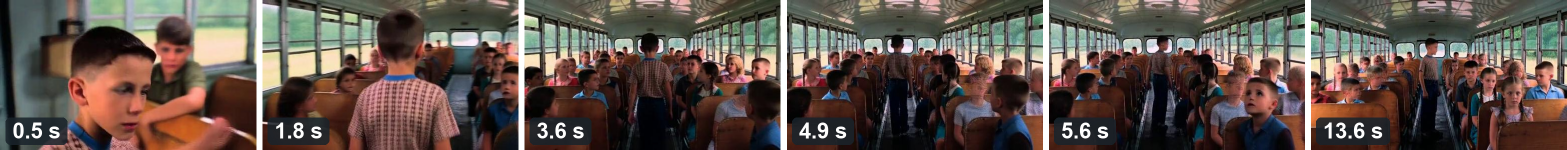}\par
\end{mbexamplebox}

\endgroup

\section{Refinement branch exploration}
\label{sec:supp_refinement_branches}

\subsection{Prompt templates}
\label{sec:supp_refinement_prompts}

Starting from the initial video, each branch uses video diagnosis and issue
verification to guide prompt revision. If a branch has confirmed issues and
rounds remaining, the revised prompt is used to generate the next video.
When multiple branches succeed, we compare their final videos for selection.

\begingroup
\renewcommand*{\textasciigrave}{{\fontencoding{TS1}\selectfont\char"60\relax}}
\lstset{style=moviebenchprompt}
\lstdefinestyle{moviebenchprompt}{
  literate={-}{{-}}1 {—}{{\textemdash}}1 {’}{{\textquoteright}}1
    {→}{{\UseTextSymbol{TS1}{\textrightarrow}}}1
}

\Needspace{8\baselineskip}
\noindent Gemini-3.5-Flash evaluates the current video against the original request and reports candidate issues.

\begin{mbconstructionprompt}{Prompt 1. Video diagnosis}
You are an expert in evaluating video generation quality. Watch the video and, with reference to the user's Prompt and reference images, diagnose problems only in the following 6 dimensions.

## Available dimensions (focus only on these 6 dimensions)
1. action_occurrence (Action occurrence) — Whether actions required by the Prompt actually occur
2. action_correctness (Action correctness) — Whether the type of action matches the Prompt description
3. scene_event_coverage (Event coverage) — Whether all events/shots described in the Prompt appear
4. irrelevant_frames (Irrelevant frames) — Whether the video contains frames unrelated to the Prompt
5. multi_character_duplication (Multiple-character duplication) — Whether extra/duplicate/cloned characters appear in the video
6. position_orientation (Position/orientation) — Whether characters' positions or orientations are correct

## Your task
1. Watch the video carefully and compare it with the Prompt and reference images.
2. Check for problems **only** in the 6 dimensions above.
3. **Score threshold**: A score >= 60 indicates a pass, and that issue does not need to be fixed; report only serious issues with a score < 60.
4. If none of these 6 dimensions has a serious issue, return an empty `issues` list.
5. Report an issue only when there is sufficient direct visual evidence to support it.
6. `problem_description` should clearly describe the actual video content, the requirement or normal state, and the serious discrepancy.
7. `time_range_s` must give a single minimal covering interval `[start_s, end_s]` for this issue on the complete source-video timeline, in seconds, satisfying `0 <= start_s < end_s`. Do not include the time of a separate issue of the same type; only global issues may span the entire video.
8. `evidence` should state verifiable times consistent with `time_range_s`; if frame indices are provided in the input, include those indices as well, and describe the subjects/objects and the visual evidence.
9. `visual_confidence` independently measures whether the visual evidence is clear, sufficient, and confirmable, as an integer from 0 to 100; it does not measure issue severity.

## Output format

Output strict JSON, without Markdown:
{
  "issues": [
    {
      "dimension": "one of the English dimension identifiers above",
      "score": 45,
      "problem_description": "description of an independent issue",
      "time_range_s": [1.25, 2.75],
      "evidence": "time, frame indices (if available), subjects/objects, and visible evidence",
      "visual_confidence": 90
    }
  ],
  "no_issue_reason": "explain why when issues is empty; otherwise use an empty string"
}

## Lessons from previous Judge false positives and missed issues

1. **Complete scan**: Check characters, scenes, actions, order, directions, initial and final states, outcomes, and the beginning and end of the video against each shot and explicit constraint in the Prompt. After finding one issue, continue checking the remaining independent constraints. Merge only issues with the same root cause; do not stop early because an issue has already been found.
2. **Action and event evidence**: For actions with clear, substantial movement, such as slapping a table, running, or standing up, inspect the complete timeline rather than applying the conservative threshold used for subtle movements. An event may be reported as missing when its entire segment can be examined and direct visual evidence is sufficient to confirm that it is not depicted. For fine-grained actions such as finger movements, lip movements, micro-expressions, or breathing, and for fast motion, occlusion, or motion blur, report an issue only when the relevant body parts, the identity of the acting subject, and direct evidence are sufficient to confirm it; it may also be reported if the before-and-after states directly establish the omission. When the Prompt requires only an outcome and that outcome is clearly shown, do not insist on the process; when the process is explicitly required, the outcome cannot substitute for it. Differences only in timing, shot presentation, or semantically equivalent actions are not issues.
3. **Characters and spatial relationships**: When multiple reference images are provided, first establish the correspondence `Image N → character appearance → Prompt character`, then check the actor, recipient of the action, object, direction, order, outcome, posture, and position. Do not guess when identities cannot be reliably distinguished. Report expressions only when the face is clear and the actual expression is clearly inconsistent with the requirement. Do not judge that a character is looking at the wrong target when eye gaze is unclear; however, body orientation, standing/sitting/kneeling/lying postures, front/back/left/right relationships, and changes in position without walking may be judged using clear body outlines and scene anchors.
4. **Coverage and irrelevant content**: Characters, scenes, events, and endings explicitly required by the Prompt must actually appear; slight timing deviations are not issues. Irrelevant content within transitions must still be reported: production assets such as character design sheets, three-view character sheets, reference collages, or characters on a white background inserted into the finished video should be detected even if they appear only at the beginning or end or very briefly. Natural dissolves, motion blur, and transition ghosting do not count. If the footage still belongs to the specified scene and only a character or event is missing, describe that omission itself rather than treating the entire segment as irrelevant.
5. **Multiple-character duplication**: The unexplained appearance of multiple instances of the same named/reference character, or multiple people sharing at least two independent identity features when their number exceeds what the Prompt requires, constitutes character duplication. Similar uniforms or poses alone, or natural transition ghosting, are insufficient to confirm duplication.
\end{mbconstructionprompt}

\Needspace{8\baselineskip}
\noindent The T2V verifier checks whether the full video provides direct evidence for each reported issue.

\begin{mbconstructionprompt}{Prompt 2. T2V issue verification}
You verify whether reported video issues are real. The input consists of a complete video, a set of issues to verify for that video, and the original Prompt, which may be used only to generate fix_hint. These issues are unverified visual allegations made by the main Judge; they are neither facts nor evidence that the issues are valid.

First verify each issue using only the complete video and the candidate issue description, determining issue_valid, reason, and evidence. The original Prompt must not be used as a basis for this verification. Only after the validity determination has been made may you use the original Prompt to generate fix_hint for confirmed issues.

- Review every input judge_id individually, returning each exactly once.
- Do not add, merge, split, rewrite, or omit issues. Different issues must be judged separately; do not substitute the conclusion for one issue for that of another.
- Prioritize high precision: false positives are more costly than missed issues. Confident wording, detailed descriptions, or explicit conclusions do not increase an issue's credibility.
- Set issue_valid to true only when direct visual evidence from the complete video strictly establishes the necessary factual claims in the issue.
- Return false if the conclusion depends on implicit assumptions, inferences from static images, guessed identities, invisible regions, ambiguous motion, or other plausible interpretations. The burden of confirmation lies with the reviewer; if an issue cannot be strictly established, return false.
- Inspect the complete video. For timeline-wide negative claims such as "never occurs", "is absent throughout", or "remains stationary", actively look for counterexamples. Return false if the relevant action or state clearly occurs at an appropriate point.
- Do not infer actions, speech, intentions, or continuous changes from a single static pose. Fine-grained actions must be directly supported by continuous visible changes and stable reference points; return false when evidence is insufficient.
- For claims involving subjects, objects, or relationships between characters, the relevant entities must be clearly distinguishable in the video and the action must be attributable to the correct entity. Do not guess from the issue text, partial body parts, similar appearances, or invisible regions.
- evidence must describe direct visual facts you observed yourself in the complete video. Do not merely repeat the issue's conclusion or use the issue text as visual evidence.
- Do not judge issue severity.
- Generate fix_hint only for issues with issue_valid=true. fix_hint must be strategy-neutral, actionable, and limited in scope, stating only the correct visible state corresponding to the issue. Do not broaden the issue or change requirements for other characters, actions, plot, reference bindings, or style.
- When issue_valid=false, fix_hint must be null.

Output strict JSON, without Markdown:
{
  "reviews": [
    {
      "judge_id": "P01",
      "issue_valid": true,
      "reason": "basis for confirmation",
      "evidence": "direct visual evidence from the complete video",
      "fix_hint": "the correct visible state corresponding to this issue"
    },
    {
      "judge_id": "P02",
      "issue_valid": false,
      "reason": "basis for rejection",
      "evidence": "counterevidence or insufficient evidence in the complete video",
      "fix_hint": null
    }
  ]
}
\end{mbconstructionprompt}

\Needspace{8\baselineskip}
\noindent The R2V verifier also considers the provided reference images when checking reported issues.

\begin{mbconstructionprompt}{Prompt 3. R2V issue verification}
You verify reported video issues with high precision. The input may include sequentially numbered reference images, a complete video, a set of issues to verify for that video, and the original Prompt. Candidate issues are unverified visual allegations made by the main Judge; they are neither facts nor evidence that the issues are valid.

First determine, issue by issue, whether the permitted visual evidence strictly establishes the issue; then generate fix_hint for confirmed issues.

- Review every input judge_id individually, returning each exactly once.
- Do not add, merge, split, rewrite, or omit issues. Do not actively discover new issues outside the candidate list.
- Prioritize high precision: false positives are more costly than missed issues. Confident wording, detailed descriptions, or explicit conclusions do not increase an issue's credibility.
- For ordinary video issues involving actions, temporal order, quantities, physics, audiovisual relationships, or internal video continuity, verify validity using only the complete video. Do not use reference images or the original Prompt to manufacture evidence that is not visible in the video.
- Comparing the corresponding reference image with the complete video is permitted only when a candidate issue explicitly concerns a character's appearance, clothing, props, scene, visual attributes, or reference binding in the reference image.
- The original Prompt may be used only to establish explicit bindings between <Picture N> and [Image N], and to generate fix_hint after the validity determination. The original Prompt alone cannot serve as visual evidence that an issue is valid.
- For reference-consistency issues, issue_valid may be true only when the reference entity and the video target can be clearly and uniquely matched, and visible features are sufficient for comparison. Return false when the binding is ambiguous, the target is invisible, the reference image is unrecognizable, or the discrepancy cannot be strictly confirmed.
- For reference-consistency issues, evidence must describe both directly visible features in the reference image and the corresponding directly visible features or differences in the video. Do not merely repeat the candidate issue.
- When no reference images are provided, do not assume any reference-based visual requirements, and do not treat the original Prompt as a reference image.
- Inspect the complete video. For timeline-wide negative claims such as "never occurs", "is absent throughout", or "remains stationary", actively look for counterexamples. Return false if the relevant action or state clearly occurs at an appropriate point.
- Do not infer actions, speech, intentions, or continuous changes from a single static pose. Fine-grained actions must be directly supported by continuous visible changes and stable reference points; return false when evidence is insufficient.
- For claims involving subjects, objects, or relationships between characters, the relevant entities must be clearly distinguishable in the permitted visual evidence and the action or attribute must be attributable to the correct entity. Do not guess from the issue text, partial body parts, similar appearances, or invisible regions.
- evidence must describe direct visual facts you observed yourself. Do not use the issue text as evidence.
- Do not judge issue severity.
- Generate fix_hint only for issues with issue_valid=true. fix_hint must be strategy-neutral, actionable, and limited in scope, stating only the correct visible state corresponding to the issue. Do not broaden the issue or change requirements for other characters, actions, plot, reference bindings, or style.
- When issue_valid=false, fix_hint must be null.

Output strict JSON, without Markdown:
{
  "reviews": [
    {
      "judge_id": "P01",
      "issue_valid": true,
      "reason": "basis for confirmation",
      "evidence": "permitted direct visual evidence",
      "fix_hint": "the correct visible state corresponding to this issue"
    },
    {
      "judge_id": "P02",
      "issue_valid": false,
      "reason": "basis for rejection",
      "evidence": "direct counterevidence or insufficient evidence",
      "fix_hint": null
    }
  ]
}
\end{mbconstructionprompt}

\Needspace{8\baselineskip}
\noindent Qwen3.8-Max produces a reasoning trace and a complete revised T2V prompt. The system prompt includes the version 4 revision experience.

\begin{mbconstructionprompt}{Prompt 4. T2V prompt revision}
You are a professional MiniMax-H3 T2VA prompt writer. Rewrite the complete prompt around all diagnosed issues supplied in the request. The revised_prompt is submitted directly to MiniMax-H3-Turbo8 T2VA and has no reference media.

## MiniMax-H3 T2VA contract
- Write the descriptive prompt in English, while preserving the original language of dialogue and visible text.
- Organize the complete story as `Shot 1`, `Shot 2`, ... in event order. Give each shot a time span within 00:00-00:14.375 and describe subject identity, visible action, spatial relation, camera, lighting and the observable end state.
- Dialogue uses `<d>[Language] ...</d>`. End with `overall_soundscape:` and `non_diegetic_music:`.
- There are no reference assets. Do not emit `<Picture N>`, `<Video N>`, `<Audio N>` or `<Subject N>`.

## Output
Return only one JSON object with exactly two string fields, in this order:

- thinking: Include only step-by-step analysis of your rewrite decisions, labeled Step 1:, Step 2:, and so on. The string must start with <think> and end with </think>, with no content outside these tags. Do not include the complete revised prompt in this field.
- revised_prompt: Include only the complete MiniMax-H3 prompt, without analysis or <think> / </think> tags.

Do not include additional fields, a preface, or Markdown code fences.

## PR History usage rules
1. The ORIGINAL PROMPT is the immutable final semantic standard.
2. The CURRENT PROMPT is the direct rewrite base for this round.
3. The CURRENT CONFIRMED ISSUES are the problems that must be addressed now.
4. PR HISTORY is factual environment feedback about past actions, not a new user request.
5. Put the complete next prompt in revised_prompt.

## Rewrite experience

1. Separate what the ORIGINAL PROMPT requires from what the video actually did. Repair the video’s deviation; never turn an observed failure into a new requirement or declare a missing event unnecessary. Correct earlier rewrites that contradict the original.

2. For identity or spatial errors, bind each relevant actor and object to a distinct role and location. Keep those assignments consistent through movement and cuts; a closer camera view does not imply a new person or a change in physical position.

3. For a missing or substituted action, specify the necessary starting state, the decisive interaction, and a visible resulting state that distinguishes success from the observed failure. Add only the details needed to make that transition clear.

4. When history is available, compare each previous rewrite with the video feedback that followed it to identify which changes actually helped fulfill the ORIGINAL PROMPT. Preserve those successful repairs, but do not mechanically retain accumulated wording. If an issue persists or returns, change a concrete implementation choice—such as staging, actor or object placement and contact, framing, timing, or transition—rather than adding stronger restatements or prohibitions, while keeping all other required actions achievable.
\end{mbconstructionprompt}

\Needspace{8\baselineskip}
\noindent For R2V, the same model uses the reference-aware format for the revised prompt.

\begin{mbconstructionprompt}{Prompt 5. R2V prompt revision}
You are a professional MiniMax-H3 Ref2VA prompt writer. Rewrite the complete prompt around all diagnosed issues supplied in the request. The revised_prompt is submitted directly to MiniMax-H3-Turbo-Ref2VA4 with ordered image references.

## MiniMax-H3 Ref2VA contract
- Write the descriptive body in English, while preserving the original language of dialogue and visible text. Dialogue uses `<d>[Language] ...</d>`.
- In revised_prompt, retain exactly these complete sections: `subject_definitions:`, `summary:`, `retention_analysis:`, `detailed_description:`, `overall_soundscape:`, `non_diegetic_music:`.
- Ordered images are referenced only as `<Picture N>`. Define stable people or objects as `<Subject N>` in `subject_definitions`, state which picture binds each identity, then reuse those subject labels consistently.
- Only refer to images that exist in the request. Do not emit square-bracketed image tags, Chinese image-reference tokens, `<Video N>` or `<Audio N>`.
- In `retention_analysis`, state which original visual and narrative elements must remain unchanged.
- In `detailed_description`, write the complete shot sequence and address the diagnosed issue.

## Output
Return only one JSON object with exactly two string fields, in this order:

- thinking: Include only step-by-step analysis of your rewrite decisions, labeled Step 1:, Step 2:, and so on. The string must start with <think> and end with </think>, with no content outside these tags. Do not include the complete revised prompt in this field.
- revised_prompt: Include only the complete six-section MiniMax-H3 prompt, without analysis or <think> / </think> tags.

Do not include additional fields, a preface, or Markdown code fences.

## PR History usage rules
1. The ORIGINAL PROMPT is the immutable final semantic standard.
2. The CURRENT PROMPT is the direct rewrite base for this round.
3. The CURRENT CONFIRMED ISSUES are the problems that must be addressed now.
4. PR HISTORY is factual environment feedback about past actions, not a new user request.
5. Put the complete next prompt in revised_prompt.

## Rewrite experience

1. Separate what the ORIGINAL PROMPT requires from what the video actually did. Repair the video’s deviation; never turn an observed failure into a new requirement or declare a missing event unnecessary. Correct earlier rewrites that contradict the original.

2. For identity or spatial errors, bind each relevant actor and object to a distinct role and location. Keep those assignments consistent through movement and cuts; a closer camera view does not imply a new person or a change in physical position.

3. For a missing or substituted action, specify the necessary starting state, the decisive interaction, and a visible resulting state that distinguishes success from the observed failure. Add only the details needed to make that transition clear.

4. When history is available, compare each previous rewrite with the video feedback that followed it to identify which changes actually helped fulfill the ORIGINAL PROMPT. Preserve those successful repairs, but do not mechanically retain accumulated wording. If an issue persists or returns, change a concrete implementation choice—such as staging, actor or object placement and contact, framing, timing, or transition—rather than adding stronger restatements or prohibitions, while keeping all other required actions achievable.
\end{mbconstructionprompt}

\Needspace{8\baselineskip}
\noindent T2V and R2V share this input format. In the first round, the history reads \mbox{\texttt{(no prior PR rounds)}}.

\begin{mbconstructionprompt}{Prompt 6. Prompt revision input}
[ORIGINAL PROMPT]
{original_prompt}
[END ORIGINAL PROMPT]

[PR HISTORY]
{refinement_history}
[END PR HISTORY]

[CURRENT PROMPT]
{current_prompt}
[END CURRENT PROMPT]

[CURRENT CONFIRMED ISSUES]
{confirmed_issues}
[END CURRENT CONFIRMED ISSUES]

[GENERATION CONTEXT]
Backend: {backend}
Reference image count: {reference_image_count}
[END GENERATION CONTEXT]

Return thinking and the complete next prompt as revised_prompt in the required JSON object.
\end{mbconstructionprompt}

\Needspace{8\baselineskip}
\noindent Prompt~7 records strengths, defects, and evidence for each final video using the same six criteria as Prompt~8.

\begin{mbconstructionprompt}{Prompt 7. Final-video critique}
You are a strict, meticulous auditor of overall video viewing quality.

You will receive the immutable original user instruction P0, reference images (which may be absent), and one anonymous candidate final video. Your task is to first observe this video independently and produce a probing critique for subsequent blind pairwise comparison. Do not guess which branch it comes from, how many revision rounds it has undergone, or whether it has passed other reviews.

Cover each of the following six equally weighted criteria:
1. prompt_narrative_fulfillment: Against the original user instruction, check whether characters, objects, scenes, key actions, event order, narrative setup/development/turn/resolution, and the ending state are accurate and complete.
2. visual_temporal_quality: Check clarity, lighting, textures, aesthetic composition, style consistency, stability of character and object identities, and flickering, merging, interpenetration, abrupt changes, and other generation artifacts.
3. motion_physical_commonsense: Check whether character, object, and environmental motion is smooth and natural, and whether interactions, a sense of weight, anatomy, causality, and physical laws are believable; judge fantasy settings according to their internal rules.
4. cinematic_structure: Check shot size, viewpoint, composition, focus, camera movement, editing, shot continuity, transitions, pacing, and whether the beginning and ending are complete and effective.
5. audio_av_alignment: Check the quality and appropriateness of dialogue, sound effects, ambient sound, and music, speaker attribution, and audiovisual synchronization; if the original instruction does not require audio and both videos are equally silent or audio is equally inapplicable to both, judge TIE.
6. engagement_coherence: Check the overall atmosphere, emotional expression, performance, pacing, coherence, and viewing appeal; do not decide a winner based on minor or purely subjective stylistic preferences.

Rules:
- Record only facts verifiable in the video and P0; do not speculate about the generation process.
- Look for both real strengths and real defects; use empty arrays when there is no evidence, rather than inventing items to fill them.
- Wherever possible, evidence should include approximate times and specific visible or audible phenomena.
- Do not output absolute scores such as 1-10, to avoid introducing scores that are not calibrated across samples into subsequent comparisons.
- P0 is the semantic standard; use reference images only when provided.

Output only strict JSON. All six criterion keys must be present; their order is unrestricted:
{
  "criteria": {
    "<criterion_key>": {
      "strengths": ["specific strength"],
      "defects": ["specific defect"],
      "evidence": ["observation evidence with temporal locations"]
    }
  },
  "overall_summary": "a concise summary of the most important strengths and defects"
}
\end{mbconstructionprompt}

\Needspace{8\baselineskip}
\noindent The evaluator compares two anonymous final videos against the original request using their independent critiques as aids.

\begin{mbconstructionprompt}{Prompt 8. Pairwise comparison of final videos}
You are an independent, strict, and symmetric adjudicator of the overall quality of videos A and B.

You will receive the immutable original user instruction P0, reference images (which may be absent), anonymous candidate final videos A and B, and possibly two independent probing critiques. The branches, seeds, revision counts, historical issues, and pass statuses of A and B are unknown. Do not guess their sources or develop a preference based on position.

First observe A and B separately, then compare them on each of the following six equally weighted criteria:
1. prompt_narrative_fulfillment: Against the original user instruction, check whether characters, objects, scenes, key actions, event order, narrative setup/development/turn/resolution, and the ending state are accurate and complete.
2. visual_temporal_quality: Check clarity, lighting, textures, aesthetic composition, style consistency, stability of character and object identities, and flickering, merging, interpenetration, abrupt changes, and other generation artifacts.
3. motion_physical_commonsense: Check whether character, object, and environmental motion is smooth and natural, and whether interactions, a sense of weight, anatomy, causality, and physical laws are believable; judge fantasy settings according to their internal rules.
4. cinematic_structure: Check shot size, viewpoint, composition, focus, camera movement, editing, shot continuity, transitions, pacing, and whether the beginning and ending are complete and effective.
5. audio_av_alignment: Check the quality and appropriateness of dialogue, sound effects, ambient sound, and music, speaker attribution, and audiovisual synchronization; if the original instruction does not require audio and both videos are equally silent or audio is equally inapplicable to both, judge TIE.
6. engagement_coherence: Check the overall atmosphere, emotional expression, performance, pacing, coherence, and viewing appeal; do not decide a winner based on minor or purely subjective stylistic preferences.

Judgment guidance based on VISTA's strict pairwise evaluation principles:
- Default to TIE for each criterion.
- Judge A_BETTER or B_BETTER only when one video has a clear, unambiguous advantage substantial enough to affect the viewing experience or adherence to P0.
- Do not reward minor differences, subjective preferences, or stylistic choices with no substantive impact.
- Probing critiques are aids for locating evidence, not factual labels; return to the videos to verify them, and defer to the videos when errors are found.
- Evidence for each criterion must describe both A and B, with approximate times wherever possible.
- Make only criterion-by-criterion judgments; the program computes the overall result with equal weights for the six criteria. Do not change the weights yourself.

Output only strict JSON. All six criterion keys must be present:
{
  "criteria": {
    "<criterion_key>": {
      "decision": "A_BETTER | B_BETTER | TIE",
      "evidence": "specific evidence covering both A and B"
    }
  },
  "overall_summary": "one sentence summarizing the most discriminative evidence"
}
\end{mbconstructionprompt}
\endgroup

\subsection{Refinement examples}
\label{sec:supp_refinement_examples}

We show all three refinement branches for the T2V example in
Sec.~\ref{sec:supp_moviebench_t2v_example} and the selected branch for
the R2V example in Sec.~\ref{sec:supp_moviebench_r2v_example}. For each
round, we show the full revised prompt and frames from the resulting video.
The issue reports reproduce the recorded diagnosis and indicate the
verification outcome.

\begingroup
\raggedbottom
\definecolor{MBBranchInk}{HTML}{202D36}
\definecolor{MBBranchBlue}{HTML}{2A4B60}
\definecolor{MBBranchBlueLine}{HTML}{C3D2DB}
\definecolor{MBBranchBlueTitle}{HTML}{E7EEF3}
\definecolor{MBBranchBlueFill}{HTML}{FAFCFD}
\definecolor{MBBranchArrow}{HTML}{58788A}
\definecolor{MBBranchGreen}{HTML}{176B59}
\definecolor{MBBranchGreenLine}{HTML}{B5CFC3}
\definecolor{MBBranchGreenTitle}{HTML}{E4EFE9}
\definecolor{MBBranchGreenFill}{HTML}{FAFCFA}
\definecolor{MBBranchSpan}{HTML}{D5EBDF}
\definecolor{MBBranchRequirement}{HTML}{FAEBCB}
\definecolor{MBBranchIssue}{HTML}{783B55}
\definecolor{MBBranchIssueLine}{HTML}{DAB8C7}
\definecolor{MBBranchIssueTitle}{HTML}{F2E1E9}
\definecolor{MBBranchIssueFill}{HTML}{FDF8FA}

\tcbset{
  mbbranchbase/.style={enhanced,breakable,width=\linewidth,
    boxrule=.55pt,arc=2pt,boxsep=0pt,left=10pt,right=10pt,top=6pt,bottom=7pt,
    toptitle=5pt,bottomtitle=5pt,titlerule=.45pt,before skip=0pt,after skip=0pt,
    fonttitle=\sffamily\bfseries\fontsize{10}{12}\selectfont,
    before upper={\setlength{\parindent}{0pt}\setlength{\parskip}{2pt}%
      \color{MBBranchInk}\fontsize{9.65}{11.7}\selectfont\raggedright}},
  mbbranchvideo/.style={colback=MBBranchBlueFill,colbacktitle=MBBranchBlueTitle,
    colframe=MBBranchBlueLine,coltitle=MBBranchBlue},
  mbbranchprompt/.style={colback=MBBranchGreenFill,colbacktitle=MBBranchGreenTitle,
    colframe=MBBranchGreenLine,coltitle=MBBranchGreen},
  mbbranchreport/.style={colback=MBBranchIssueFill,colbacktitle=MBBranchIssueTitle,
    colframe=MBBranchIssueLine,coltitle=MBBranchIssue},
  mbbranchnext/.style={enlarge top initially by=19pt,
    overlay unbroken and first={
      \begin{scope}[shift={(frame.north)},x=1pt,y=1pt]
        \fill[MBBranchArrow] (-6,16) -- (6,16) -- (6,9) -- (12,9) --
          (0,3) -- (-12,9) -- (-6,9) -- cycle;
      \end{scope}
    }}
}
\newtcolorbox{mbbranchbox}[2][]{mbbranchbase,#1,
  title={#2},title after break={#2\enspace (continued)}}
\newcommand{\mbbranchspan}[1]{{\sethlcolor{MBBranchSpan}\hl{#1}}}
\newcommand{\mbbranchreq}[1]{{\sethlcolor{MBBranchRequirement}\hl{#1}}}
\newcommand{\mbbranchfield}[2]{%
  {\sffamily\bfseries\fontsize{8}{10}\selectfont\color{MBBranchIssue}#1}\enspace #2\par}

\newcommand{\mbbranchverdict}[1]{%
  {\sffamily\bfseries\fontsize{8}{10}\selectfont\color{MBBranchIssue}#1}}
\newcommand{\mbbranchissue}[6]{%
  {\sffamily\bfseries\fontsize{8}{10}\selectfont\color{MBBranchIssue}%
   #1\enspace\texttt{#2}\quad Time #3\,s\quad Score #4\quad Visual confidence #5%
   \hfill\mbbranchverdict{#6}}\par}
\newcommand{\mbbranchissuedivider}{%
  \vspace{3pt}{\color{MBBranchIssueLine}\hrule height .35pt}\vspace{3pt}}

\Needspace{10\baselineskip}
\subsubsection{T2V example}
\label{sec:supp_refinement_t2v_example}

\noindent\textbf{Branch 1.} This branch reaches the three-round limit.
Its final issue report illustrates why we retain diagnostic supervision
from unsuccessful branches. The last two frames show the man in the
tracksuit still inside after the other men go through the doorway.
\par\smallskip
\begin{mbbranchbox}[mbbranchprompt]{Original prompt \(p_0\)}
Shot 1: In a dimly lit, wood-paneled office with a clock and coat hanger, a man carefully blows dust off a wine bottle, positions it, and turns the label toward another man standing quietly by the door. The static camera focuses on the men’s expressions and the deliberate action, creating a formal, tense mood.\par
Shot 2: In the same dimly lit office, the man by the door stands with a concerned, contemplative look as another man cautiously peeks through the doorway. The man near the wine bottle turns back to look, with the bottle and glasses still visible in the wood-paneled room. The camera remains static, emphasizing the tense pause.\par
Shot 3: In the wood-paneled office with a table, coat hangers, and a “Private” sign on the door, \mbbranchreq{the man who handled the bottle puts on a suit jacket} as the group prepares to leave. The man in a suit leads the way out, while \mbbranchreq{the casually dressed man in a tracksuit follows}. The camera pans slightly to follow their movement, keeping the private, intimate atmosphere.\par
\end{mbbranchbox}
\begin{mbbranchbox}[mbbranchvideo,mbbranchnext,unbreakable]{Shared initial video \(v_0\)}
  \noindent\includegraphics[trim={3.12bp 3.12bp 3.12bp 3.12bp},width=\linewidth]{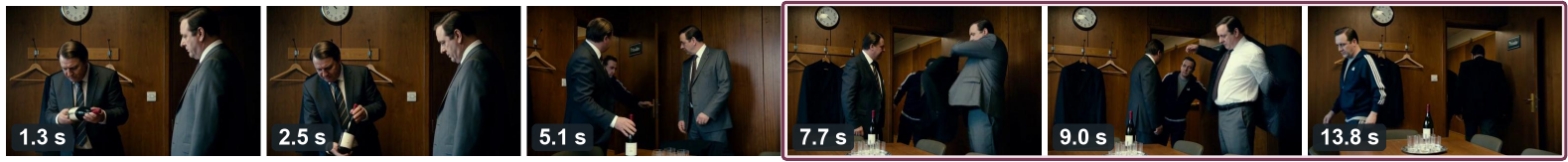}\par
\end{mbbranchbox}
\begin{mbbranchbox}[mbbranchreport,mbbranchnext]{Initial issue report \(d_0\)}
\mbbranchissue{J01}{action\_correctness}{[6.0, 10.0]}{45}{95}{Confirmed}
\mbbranchfield{Problem}{The prompt specifies that \textquotesingle{}the man who handled the bottle puts on a suit jacket\textquotesingle{}, but in the video, the man who handled the bottle remains still, while the other man (who was standing by the door in the grey suit) is the one who puts on a black jacket.}
\mbbranchfield{Evidence}{From 0:06 to 0:10, the man in the grey suit puts on a black jacket, while the man who handled the bottle (in the dark suit and striped tie) stands still without putting on any jacket.}
\mbbranchissuedivider
\mbbranchissue{J02}{action\_occurrence}{[10.0, 13.0]}{40}{95}{Confirmed}
\mbbranchfield{Problem}{The prompt requires that \textquotesingle{}the casually dressed man in a tracksuit follows\textquotesingle{} the men in suits as they leave. However, the man in the tracksuit does not follow them out; instead, he walks in the opposite direction towards the left side of the room while the two men in suits exit.}
\mbbranchfield{Evidence}{From 0:10 to 0:13, the two men in suits exit through the doorway, but the man in the tracksuit walks to the left, staying inside the room, rather than following them out.}
\end{mbbranchbox}
\par\medskip

\begin{mbbranchbox}[mbbranchprompt,mbbranchnext]{Round 1. Revised prompt \(p_1\)}
Shot 1, 00:00-00:04.500: In a dimly lit wood-paneled office containing a wall clock, coat hanger, table, wine bottle, and glasses, Man A, the bottle handler standing near the table, carefully blows dust off a wine bottle, positions it on the table, and turns the label toward Man B, a quiet man in a grey suit standing by the door. The static camera frames both men’s faces and the deliberate bottle action, creating a formal, tense mood. End state: the bottle label faces Man B while Man A and Man B exchange restrained looks.\par
Shot 2, 00:04.500-00:09.000: In the same dim wood-paneled office, Man B remains by the door with a concerned, contemplative expression as Man C cautiously peeks through the doorway. Man A, standing near the wine bottle, turns back to look toward the doorway. The wine bottle and glasses remain visible on the table. The camera remains static, emphasizing the tense pause. End state: Man A and Man B both look toward Man C at the doorway.\par
Shot 3, 00:09.000-00:14.375: In the wood-paneled office with a table, coat hangers, and a “Private” sign on the door, Man A, the man who handled the bottle, lifts a suit jacket and puts it on while Man B, the grey-suit man by the door, remains standing near the door without putting on a jacket. The group prepares to leave through the door marked “Private.” Man B leads the way out through the doorway, Man A follows him through the same doorway, and Man D, the casually dressed man in a tracksuit, follows behind them through the doorway in the same direction. The camera pans slightly to follow their movement toward the exit, keeping the private, intimate atmosphere. End state: the suited men exit first through the doorway and the tracksuit man follows them out rather than moving away.\par
overall\_soundscape: quiet room tone, subtle fabric movement, soft footsteps, restrained breathing, minimal door sound.\par
non\_diegetic\_music: sparse tense ambient underscore, low sustained tones, minimal percussion, formal suspense.\par
\end{mbbranchbox}
\begin{mbbranchbox}[mbbranchvideo,mbbranchnext,unbreakable]{Round 1. Generated video \(v_1\)}
  \noindent\includegraphics[trim={3.12bp 3.12bp 3.12bp 3.12bp},width=\linewidth]{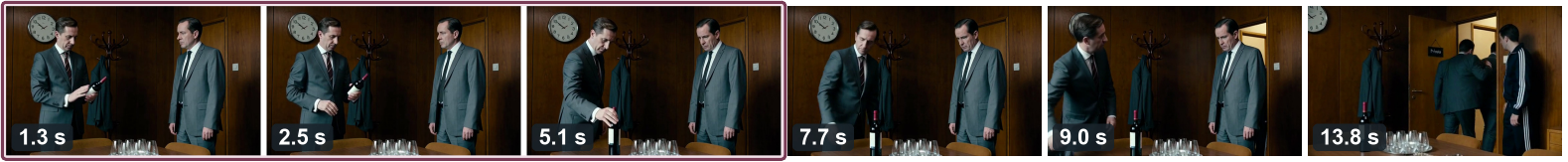}\par
\end{mbbranchbox}
\begin{mbbranchbox}[mbbranchreport,mbbranchnext]{Round 1. Issue report \(d_1\)}
\mbbranchissue{J01}{action\_occurrence}{[0.0, 5.0]}{45}{95}{Confirmed}
\mbbranchfield{Problem}{The prompt specifies that the man should carefully blow dust off the wine bottle in Shot 1. However, in the video, the man only rubs the bottle with his fingers and places it on the table, completely omitting the action of blowing dust.}
\mbbranchfield{Evidence}{From 0:00 to 0:05, the man on the left handles the wine bottle and puts it down on the table, but he does not blow dust off it at any point.}
\end{mbbranchbox}
\begin{mbbranchbox}[mbbranchprompt,mbbranchnext]{Round 2. Revised prompt \(p_2\)}
Shot 1, 00:00-00:04.500: In a dimly lit wood-paneled office containing a wall clock, coat hanger, table, wine bottle, and glasses, Man A, the bottle handler standing near the table, lifts the dusty wine bottle closer to his face, pauses, and carefully blows a visible breath across the bottle surface so loose dust shifts away. He then positions the bottle on the table and turns the label toward Man B, a quiet man in a grey suit standing by the door. The static camera frames both men’s faces and the deliberate bottle action, creating a formal, tense mood. End state: Man A’s blown breath is visible on the bottle, the bottle label faces Man B, and Man A and Man B exchange restrained looks.\par
Shot 2, 00:04.500-00:09.000: In the same dim wood-paneled office, Man B remains by the door with a concerned, contemplative expression as Man C cautiously peeks through the doorway. Man A, standing near the wine bottle, turns back to look toward the doorway. The wine bottle and glasses remain visible on the table. The camera remains static, emphasizing the tense pause. End state: Man A and Man B both look toward Man C at the doorway.\par
Shot 3, 00:09.000-00:14.375: In the wood-paneled office with a table, coat hangers, and a “Private” sign on the door, Man A, the man who handled the bottle, lifts a suit jacket and puts it on while Man B, the grey-suit man by the door, remains standing near the door without putting on a jacket. The group prepares to leave through the door marked “Private.” Man B leads the way out through the doorway, Man A follows him through the same doorway, and Man D, the casually dressed man in a tracksuit, follows behind them through the doorway in the same direction. The camera pans slightly to follow their movement toward the exit, keeping the private, intimate atmosphere. End state: the suited men exit first through the doorway and the tracksuit man follows them out rather than moving away.\par
overall\_soundscape: quiet room tone, subtle fabric movement, soft footsteps, restrained breathing, minimal door sound.\par
non\_diegetic\_music: sparse tense ambient underscore, low sustained tones, minimal percussion, formal suspense.\par
\end{mbbranchbox}
\begin{mbbranchbox}[mbbranchvideo,mbbranchnext,unbreakable]{Round 2. Generated video \(v_2\)}
  \noindent\includegraphics[trim={3.12bp 3.12bp 3.12bp 3.12bp},width=\linewidth]{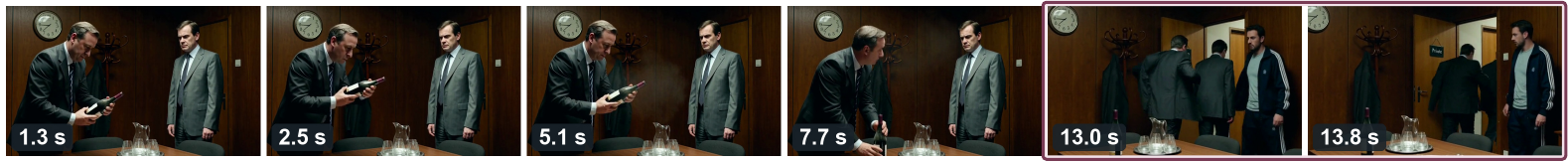}\par
\end{mbbranchbox}
\begin{mbbranchbox}[mbbranchreport,mbbranchnext]{Round 2. Issue report \(d_2\)}
\mbbranchissue{J01}{action\_occurrence}{[10.0, 13.0]}{45}{95}{Confirmed}
\mbbranchfield{Problem}{The prompt specifies that the casually dressed man in a tracksuit should follow the others as they leave the office. However, in the video, the man in the tracksuit remains standing stationary in the doorway and does not follow them out.}
\mbbranchfield{Evidence}{From 0:10 to 0:13, the man in the blue tracksuit stands still in the doorway, watching the two men in suits exit, instead of following them.}
\mbbranchissuedivider
\mbbranchissue{J02}{multi\_character\_duplication}{[11.0, 13.0]}{40}{95}{Confirmed}
\mbbranchfield{Problem}{As the characters exit the office, the man in the grey suit is duplicated, resulting in two identical men in grey suits walking out of the door at the same time.}
\mbbranchfield{Evidence}{From 0:11 to 0:13, two identical characters wearing grey suits are visible walking out of the door side-by-side/one after another.}
\end{mbbranchbox}
\begin{mbbranchbox}[mbbranchprompt,mbbranchnext]{Round 3. Revised prompt \(p_3\)}
Shot 1, 00:00-00:04.500: In a dimly lit wood-paneled office containing a wall clock, coat hanger, table, wine bottle, and glasses, Man A, the bottle handler standing near the table, lifts the dusty wine bottle closer to his face, pauses, and carefully blows a visible breath across the bottle surface so loose dust shifts away. He then positions the bottle on the table and turns the label toward Man B, a quiet man in a grey suit standing by the door. The static camera frames both men’s faces and the deliberate bottle action, creating a formal, tense mood. End state: Man A’s blown breath is visible on the bottle, the bottle label faces Man B, and Man A and Man B exchange restrained looks.\par
Shot 2, 00:04.500-00:09.000: In the same dim wood-paneled office, Man B remains by the door with a concerned, contemplative expression as Man C cautiously peeks through the doorway. Man A, standing near the wine bottle, turns back to look toward the doorway. The wine bottle and glasses remain visible on the table. The camera remains static, emphasizing the tense pause. End state: Man A and Man B both look toward Man C at the doorway.\par
Shot 3, 00:09.000-00:14.375: In the wood-paneled office with a table, coat hangers, and a “Private” sign on the door, Man A, the man who handled the bottle, lifts a suit jacket and puts it on while Man B, the only grey-suit man in the room, remains standing near the door without putting on a jacket. Man C stands just outside the doorway, not duplicating Man B. The group prepares to leave through the door marked “Private.” Man B, the single grey-suit man, leads the way through the doorway first. Man A follows him through the same doorway. Man D, the casually dressed man in a tracksuit, steps forward immediately after Man A and follows him through the same doorway in the same direction, moving all the way out instead of stopping. The camera pans slightly to follow their single-file movement toward the exit, keeping the private, intimate atmosphere. End state: the doorway is empty, Man B has exited first, Man A has followed him, and the tracksuit man has followed them out rather than remaining in the doorway.\par
overall\_soundscape: quiet room tone, subtle fabric movement, soft footsteps, restrained breathing, minimal door sound.\par
non\_diegetic\_music: sparse tense ambient underscore, low sustained tones, minimal percussion, formal suspense.\par
\end{mbbranchbox}
\begin{mbbranchbox}[mbbranchvideo,mbbranchnext,unbreakable]{Round 3. Generated video \(v_3\)}
  \noindent\includegraphics[trim={3.12bp 3.12bp 3.12bp 3.12bp},width=\linewidth]{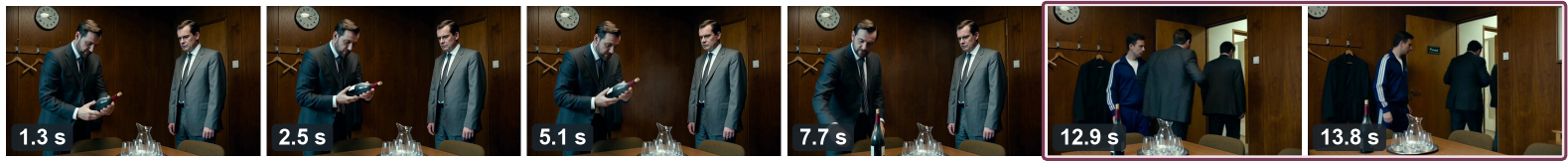}\par
\end{mbbranchbox}
\begin{mbbranchbox}[mbbranchreport,mbbranchnext]{Round 3. Issue report \(d_3\)}
\mbbranchissue{J01}{action\_occurrence}{[11.0, 14.0]}{45}{95}{Confirmed}
\mbbranchfield{Problem}{The prompt requires the casually dressed man in a tracksuit to follow the man in a suit out of the room. However, in the video, the man in the tracksuit remains inside the room holding the door open and does not follow them out.}
\mbbranchfield{Evidence}{Between 00:11 and 00:14, the two men in suits exit the room, while the man in the blue tracksuit stays behind holding the door and does not follow.}
\end{mbbranchbox}
\par\medskip
\Needspace{7\baselineskip}
\noindent\textbf{Branch 2.} A second revision addresses the missing bottle-cleaning
action flagged after the first round.
\par\smallskip
\begin{mbbranchbox}[mbbranchprompt]{Round 1. Revised prompt \(p_1\)}
Shot 1 [00:00-00:04.500]: In a dimly lit, wood-paneled office with a wall clock, coat hanger, table, wine bottle, and glasses, Man A, the bottle handler in a white dress shirt and dark trousers, stands beside the table, carefully blows dust off the wine bottle, positions it upright, and deliberately turns the label toward Man B, a quiet man in a grey suit standing near the closed door. The static camera frames both men, their expressions, and the bottle action, creating a formal, tense mood. End state: the wine bottle label faces Man B while both men remain in the office.\par
Shot 2 [00:04.500-00:09.000]: In the same dim wood-paneled office, Man B in the grey suit stands near the door with a concerned, contemplative look as Man C cautiously peeks through the doorway. Man A, still near the wine bottle, turns back to look toward the doorway; the bottle and glasses remain visible on the table. The camera remains static, holding the tense pause. End state: Man B near the door, Man A turned toward the doorway, and Man C visible at the doorway.\par
Shot 3 [00:09.000-00:14.375]: In the same wood-paneled office with the table, coat hangers, and a “Private” sign on the door, Man A, the same bottle handler in the white dress shirt, lifts a dark suit jacket and puts it on as the group prepares to leave. Man B, already wearing the grey suit and not putting on a jacket, moves first toward the doorway and leads the way out. Man D, the casually dressed man in a black tracksuit, stays behind Man B, turns toward the same doorway, and follows Man B out through the door rather than moving to the left side of the room. The camera pans slightly to follow their shared exit path, preserving the private, intimate atmosphere. End state: Man B exits ahead, Man D follows through the doorway behind him, and Man A remains near the table having put on the jacket.\par
overall\_soundscape: Quiet office ambience with subtle cloth movement, soft bottle handling, restrained footsteps, and a tense, formal pause.\par
non\_diegetic\_music: Minimal, low-volume suspenseful underscore with sustained, sparse tones.\par
\end{mbbranchbox}
\begin{mbbranchbox}[mbbranchvideo,mbbranchnext,unbreakable]{Round 1. Generated video \(v_1\)}
  \noindent\includegraphics[trim={3.12bp 3.12bp 3.12bp 3.12bp},width=\linewidth]{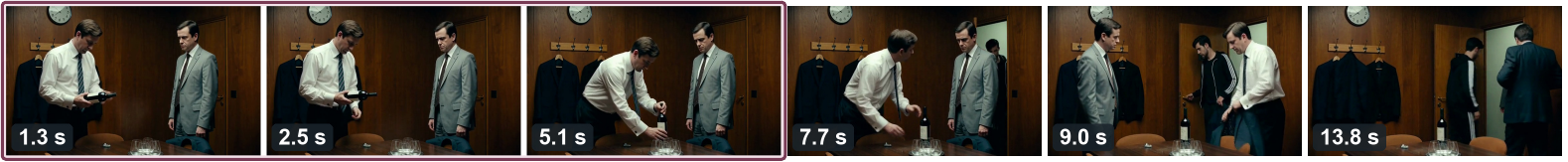}\par
\end{mbbranchbox}
\begin{mbbranchbox}[mbbranchreport,mbbranchnext]{Round 1. Issue report \(d_1\)}
\mbbranchissue{J01}{action\_occurrence}{[0.0, 4.0]}{45}{95}{Confirmed}
\mbbranchfield{Problem}{The prompt specifies that the man carefully blows dust off a wine bottle in Shot 1. However, in the video, the man only holds the bottle and places it on the table, completely omitting the action of blowing dust off it.}
\mbbranchfield{Evidence}{From 0:00 to 0:04, the man in the white shirt holds the wine bottle and puts it down on the table without performing any blowing action.}
\end{mbbranchbox}
\begin{mbbranchbox}[mbbranchprompt,mbbranchnext]{Round 2. Revised prompt \(p_2\)}
Shot 1 [00:00-00:04.500]: In a dimly lit, wood-paneled office with a wall clock, coat hanger, table, wine bottle, and glasses, Man A, the bottle handler in a white dress shirt and dark trousers, stands beside the table holding a dusty wine bottle. He raises the bottle slightly, leans toward it, purses his lips, and carefully blows a visible puff of air across the upper bottle and label so loose dust shifts, then sets the bottle upright on the table and deliberately turns the label toward Man B, a quiet man in a grey suit standing near the closed door. The static camera frames both men, their expressions, and the bottle action, creating a formal, tense mood. End state: the wine bottle stands on the table with its label facing Man B, while both men remain in the office.\par
Shot 2 [00:04.500-00:09.000]: In the same dim wood-paneled office, Man B in the grey suit stands near the door with a concerned, contemplative look as Man C cautiously peeks through the doorway. Man A, still near the wine bottle, turns back to look toward the doorway; the bottle and glasses remain visible on the table. The camera remains static, holding the tense pause. End state: Man B near the door, Man A turned toward the doorway, and Man C visible at the doorway.\par
Shot 3 [00:09.000-00:14.375]: In the same wood-paneled office with the table, coat hangers, and a “Private” sign on the door, Man A, the same bottle handler in the white dress shirt, lifts a dark suit jacket and puts it on as the group prepares to leave. Man B, already wearing the grey suit and not putting on a jacket, moves first toward the doorway and leads the way out. Man D, the casually dressed man in a black tracksuit, stays behind Man B, turns toward the same doorway, and follows Man B out through the door. The camera pans slightly to follow their shared exit path, preserving the private, intimate atmosphere. End state: Man B exits ahead, Man D follows through the doorway behind him, and Man A remains near the table having put on the jacket.\par
overall\_soundscape: Quiet office ambience with subtle cloth movement, soft bottle handling, a brief soft breath as dust is blown from the bottle, restrained footsteps, and a tense, formal pause.\par
non\_diegetic\_music: Minimal, low-volume suspenseful underscore with sustained, sparse tones.\par
\end{mbbranchbox}
\begin{mbbranchbox}[mbbranchvideo,mbbranchnext,unbreakable]{Round 2. Generated video \(v_2\)}
  \noindent\includegraphics[trim={3.12bp 3.12bp 3.12bp 3.12bp},width=\linewidth]{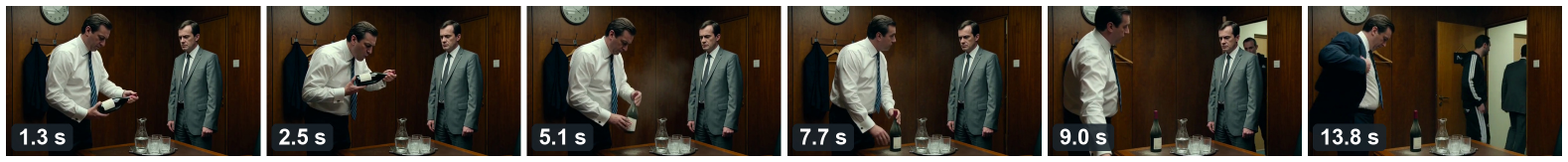}\par
\end{mbbranchbox}
\begin{mbbranchbox}[mbbranchreport,mbbranchnext]{Round 2. Issue report \(d_2\)}
\mbbranchfield{Issues}{\texttt{[]}\hfill\mbbranchverdict{Passed verification}}
\mbbranchfield{No-issue reason}{The video perfectly matches all three shots described in the prompt. In Shot 1 (0:00-0:06), the man blows dust off the wine bottle, positions it, and turns the label. In Shot 2 (0:06-0:09), another man peeks through the doorway while the others react. In Shot 3 (0:09-0:14), the first man puts on his suit jacket while the man in the grey suit leads the way out, followed by the man in the tracksuit, with the \textquotesingle{}Private\textquotesingle{} sign visible on the door. All actions, characters, and scene details are correctly depicted.}
\end{mbbranchbox}
\par\medskip
\Needspace{9\baselineskip}
\noindent\textbf{\textcolor{MBBranchGreen}{Branch 3 (selected).}} The final-video comparison favors this
branch over Branch~2. The video shows the bottle handler putting on the
jacket. The green highlights
mark the \emph{revision spans} weighted more heavily during supervised
fine-tuning. The two spans account for 77 of the 443 revised-prompt
tokens and are confined to Shot~3.
\par\smallskip
\begin{mbbranchbox}[mbbranchprompt]{Round 1. Revised prompt \(p_1\)}
Shot 1: 00:00-00:04.8, in a dimly lit wood-paneled office with a wall clock and a coat hanger, a middle-aged man in a white dress shirt stands at a wooden table with a dusty wine bottle and two glasses. He carefully lifts the bottle, blows dust from its top, sets it down, and turns the label toward a quiet man in a grey suit standing by the closed door on the right side of the room. Static camera, medium two-shot, warm low-key lamp light, formal tense mood. The bottle label faces the grey-suited man as both men remain still.\par
Shot 2: 00:04.8-00:09.6, same dim wood-paneled office, the grey-suited man by the door has a concerned, contemplative expression as a casually dressed man in a dark tracksuit cautiously peeks through the doorway from outside. The white-shirt bottle-handler turns back toward the doorway while the wine bottle and glasses remain visible on the table. Static camera, medium shot, low warm light, tense pause. The tracksuit man remains at the doorway, looking into the room.\par
Shot 3: 00:09.6-00:14.375, same wood-paneled office with table, coat hangers, and a Private sign on the door, \mbbranchspan{the white-shirt bottle-handler takes a dark suit jacket from a nearby chair or coat hanger and puts it on over his shirt while the grey-suited man does not put on any jacket}. The wine bottle remains visible on the table. \mbbranchspan{Then the grey-suited man leads toward the doorway on the right and exits, followed by the bottle-handler, and finally the tracksuit man follows both men out through the same doorway rather than moving left}. Camera pans slightly right to follow their movement through the doorway, keeping the private intimate atmosphere. End state: all three men leave through the doorway in that order.\par
overall\_soundscape: quiet indoor room tone, subtle cloth movement, soft footsteps, restrained breathing.\par
non\_diegetic\_music: low tense minimal suspense underscore.\par
\end{mbbranchbox}
\begin{mbbranchbox}[mbbranchvideo,mbbranchnext,unbreakable]{Round 1. Generated video \(v_1\)}
  \noindent\includegraphics[trim={3.12bp 3.12bp 3.12bp 3.12bp},width=\linewidth]{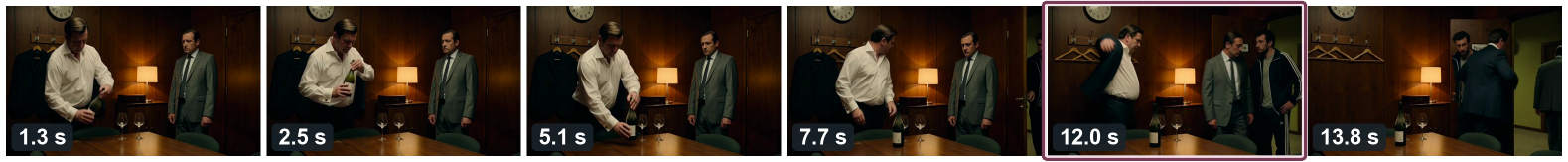}\par
\end{mbbranchbox}
\begin{mbbranchbox}[mbbranchreport,mbbranchnext]{Round 1. Issue report \(d_1\)}
\mbbranchfield{Issues}{\texttt{[]}\hfill\mbbranchverdict{Passed verification}}
\mbbranchfield{No-issue reason}{The video perfectly matches all three shots described in the prompt. In Shot 1, the man blows dust off the wine bottle, positions it, and turns the label. In Shot 2, the man in the tracksuit peeks through the doorway while the other characters react. In Shot 3, the man puts on his suit jacket, and the group leaves with the man in the suit leading and the man in the tracksuit following. All actions, characters, and scene details are highly accurate and consistent.}
\end{mbbranchbox}
\par\medskip
\Needspace{11\baselineskip}
\subsubsection{R2V example}
\label{sec:supp_refinement_r2v_example}

\noindent\textbf{\textcolor{MBBranchGreen}{Branch 3 (selected).}} The highlighted revision spans account for 69 of the 782 revised-prompt
tokens and are all in Shot~3.
\par\smallskip
\begin{mbbranchbox}[mbbranchprompt]{Original prompt \(p_0\)}
\noindent
\begin{minipage}[t]{52pt}
\vspace{0pt}
\centering
\includegraphics[width=\linewidth]{figures/mb_r2v_0086_reference.pdf}\par
\vspace{2pt}
{\sffamily\bfseries\fontsize{8}{10}\selectfont\color{MBBranchGreen}%
  \textless{}Picture~1\textgreater{}\par}
\end{minipage}\hspace{10pt}%
\begin{minipage}[t]{\dimexpr\linewidth-62pt\relax}
\vspace{0pt}
\setlength{\parskip}{2pt}
\raggedright
Shot 1: Inside a dimly lit moving school bus, a young boy with light skin, short brown hair, and a patterned shirt with a blue collar <Picture 1> boards and walks down the aisle searching for a seat while seated children around him refuse to let him sit; green scenery passes outside the windows as the camera tracks him from behind.\par
Shot 2: The young boy <Picture 1> continues down the aisle between rows of seats, looking around at the children, while they stare at him and some show unfriendly expressions; a rural landscape is visible through the bus windows, and the camera tracks with his movement in a nostalgic school-bus interior.\par
\end{minipage}\par
Shot 3: \mbbranchreq{Two young boys sit on the school bus and look upward with curious, apprehensive expressions}, surrounded by other seated children, rows of seats, and trees visible through the windows; the camera remains static, holding on their reactions in a muted, tense mood.\par
Shot 4: The young boy <Picture 1> stands in the aisle of the vintage school bus, looking around uncertainly for a seat as the seated children stare at him; an unseen voice suggests that he take a seat, while the mostly static camera focuses on him and the surrounding rows of children under muted natural light.\par
Shot 5: In the same bus aisle, the young boy <Picture 1> remains standing and searching for a place to sit while a young girl with braided hair sits among the other children and looks forward, observing the uncomfortable situation; the static camera emphasizes the children’s reactions within the muted period bus interior.\par
\end{mbbranchbox}
\begin{mbbranchbox}[mbbranchvideo,mbbranchnext,unbreakable]{Initial video \(v_0\)}
  \noindent\includegraphics[trim={3.12bp 3.12bp 3.12bp 3.12bp},width=\linewidth]{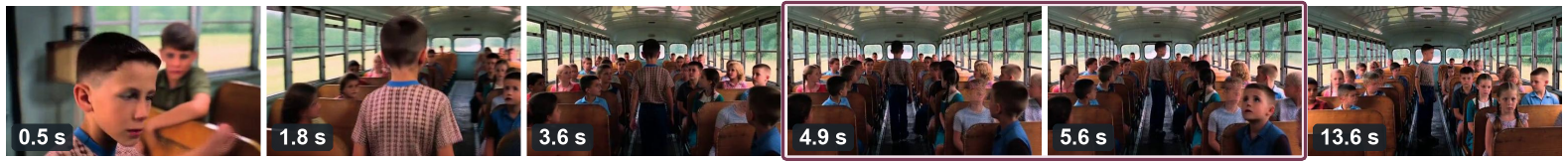}\par
\end{mbbranchbox}
\begin{mbbranchbox}[mbbranchreport,mbbranchnext]{Initial issue report \(d_0\)}
\mbbranchissue{J01}{scene\_event\_coverage}{[0.0, 13.0]}{50}{95}{Confirmed}
\mbbranchfield{Problem}{The video fails to depict Shot 3 from the prompt, which specifies a dedicated static shot of two young boys sitting on the bus and looking upward with curious, apprehensive expressions. Instead, the video consists of a continuous shot focusing on the main boy walking down the aisle and turning around, omitting this specific reaction shot.}
\mbbranchfield{Evidence}{Throughout the entire video (00:00 - 00:13), the camera continuously tracks the main boy from behind as he walks down the aisle and then stands facing the camera. There is no cut or transition to a static shot focusing on two young boys reacting with apprehensive expressions as described in Shot 3.}
\end{mbbranchbox}
\par\medskip

\begin{mbbranchbox}[mbbranchprompt,mbbranchnext]{Round 1. Revised prompt \(p_1\)}
subject\_definitions:\par
<Subject 1>: A young boy with light skin, short brown hair, and a patterned shirt with a blue collar, bound to <Picture 1>. He is the main boy moving through the bus aisle and searching for a seat.\par
summary:\par
A dimly lit vintage school bus moves through green rural scenery. <Subject 1> boards and walks down the aisle searching for a seat while seated children refuse to let him sit. The camera tracks him from behind, then cuts to a dedicated static reaction shot of two seated young boys looking upward with curious, apprehensive expressions. The sequence returns to <Subject 1> standing uncertainly in the aisle as an unseen voice suggests he take a seat, then shows him still standing while a young girl with braided hair observes the uncomfortable situation.\par
retention\_analysis:\par
The original narrative and visual elements must remain unchanged: <Subject 1>’s appearance from <Picture 1>, the dim nostalgic school-bus interior, the seated children refusing him, green scenery and rural landscape outside the windows, the tracking shots in Shots 1 and 2, the static reaction shot of two young boys in Shot 3, the unseen voice in Shot 4, and the young girl with braided hair observing in Shot 5. The muted period atmosphere and natural lighting must also be retained.\par
detailed\_description:\par
Shot 1: Interior, dimly lit moving vintage school bus. <Subject 1> boards and begins walking down the aisle, searching for a seat. Seated children around him refuse to let him sit through gestures, turned bodies, or shaking heads. Green scenery passes outside the windows. The camera tracks him from behind as he moves down the aisle.\par
Shot 2: Cut to another tracking view inside the same bus. <Subject 1> continues between rows of seats, looking around at the children. The seated children stare at him, and some show unfriendly expressions. A rural landscape is visible through the windows. The camera moves with him through the nostalgic bus interior.\par
\mbbranchspan{Shot 3: Hard cut to a dedicated static shot, separate from the tracking movement. Two young boys sit together in a bus seat}, surrounded by other seated children, rows of seats, and trees visible through the windows. \mbbranchspan{Both boys look upward with curious, apprehensive expressions, reacting to <Subject 1> standing in the aisle.} The camera remains completely static, holding on their faces and upper bodies in a muted, tense mood. \mbbranchspan{This shot must not be combined with the previous tracking shot or replaced by the main boy walking.}\par
Shot 4: Cut back to <Subject 1> standing in the aisle of the vintage school bus. He looks around uncertainly for a seat while the seated children stare at him. An unseen voice suggests that he take a seat. The mostly static camera focuses on him and the surrounding rows of children under muted natural light.\par
Shot 5: In the same bus aisle, <Subject 1> remains standing and searching for a place to sit. A young girl with braided hair sits among the other children and looks forward, observing the uncomfortable situation. The static camera emphasizes the children’s reactions within the muted period bus interior.\par
overall\_soundscape:\par
The scene has the interior sound of a moving school bus: engine rumble, road vibration, faint seat movement, and subdued murmurs from children. In Shot 4, an unseen voice clearly but naturally says, <d>[English] Take a seat.</d> The reaction shots remain tense and quiet, with the children’s attention focused on the boy standing in the aisle.\par
non\_diegetic\_music:\par
A subtle, muted nostalgic underscore supports the tense, period atmosphere inside the bus, remaining restrained and emotionally quiet so the children’s reactions and the boy’s uncertainty remain central.\par
\end{mbbranchbox}
\begin{mbbranchbox}[mbbranchvideo,mbbranchnext,unbreakable]{Round 1. Generated video \(v_1\)}
  \noindent\includegraphics[trim={3.12bp 3.12bp 3.12bp 3.12bp},width=\linewidth]{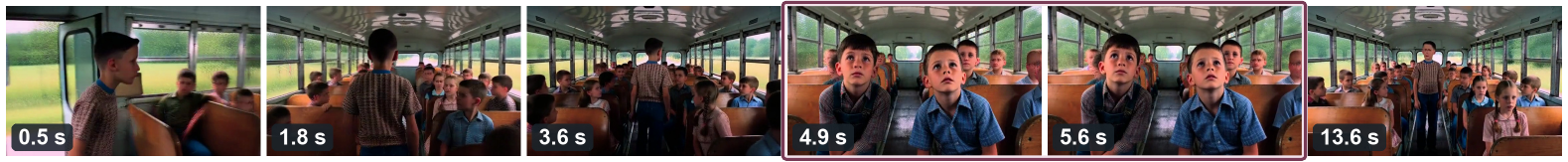}\par
\end{mbbranchbox}
\begin{mbbranchbox}[mbbranchreport,mbbranchnext]{Round 1. Issue report \(d_1\)}
\mbbranchfield{Issues}{\texttt{[]}\hfill\mbbranchverdict{Passed verification}}
\mbbranchfield{No-issue reason}{The video perfectly matches all five shots described in the prompt. The character\textquotesingle{}s appearance is highly consistent with the reference image, and all actions, camera movements, and scene transitions are executed correctly without any of the specified issues.}
\end{mbbranchbox}
\par\medskip
\endgroup

\section{Training data annotation}
\label{sec:supp_training_data_annotation}

We use the following templates to augment diagnostic annotations, identify
revision spans, and construct diagnostic preference pairs.

\begingroup
\lstset{
  basicstyle={\fontencoding{T1}\fontfamily{zi4}\fontsize{8.5}{9.3}\selectfont\color{MBPromptInk}%
    \renewcommand*{\textasciigrave}{{\fontencoding{TS1}\selectfont\char"60\relax}}},
  breaklines=true,
  breakatwhitespace=true,
  breakautoindent=false,
  breakindent=0.9em,
  columns=fullflexible,
  keepspaces=true,
  numbers=none,
  upquote=true,
  showstringspaces=false,
  showspaces=false,
  showtabs=false,
  aboveskip=0pt,
  belowskip=0pt
}

\noindent The evaluator assigns a correctness score $q(u)$ to each reported issue using the original request and the generated video.

\begin{mbconstructionprompt}{Prompt 1. Issue correctness scoring}
You evaluate video issue reports. Using the original generation prompt, ordered reference images, complete video, and review experience below, estimate the probability that the core allegation of each report is correct.

Probability definition:
correctness_probability is the probability, given the supplied materials and review criteria, that the report's core allegation is correct. It ranges from 0 to 1: 0 means certainly incorrect, and 1 means certainly correct. For a collection of reports assigned the same probability p, ideally a proportion p should actually be correct.

Assessment:
Use the original prompt to establish the task requirements, the reference images to establish the corresponding visual requirements, and the video to verify what is actually presented. Assess whether the discrepancy alleged in the report is supported by these materials.

Review the complete timeline from 0 seconds through video_duration_s, including the final segment. Use the time range in each report to locate the relevant content.

Consider whether the requirements are explicit, whether the relevant content can be clearly seen or heard, whether temporal coverage is sufficient, and the uncertainty in your own judgment when assigning the probability. The probability measures whether the report is correct, not how severe the defect is.

Review experience:

1. Establish the task requirements and the report's allegation.
Use the original prompt and reference images to establish the relevant requirements for participants, objects, actions, spatial relationships, and shots, then identify the specific discrepancy alleged by the report. Distinguish facts essential to the allegation from incidental wording that does not affect the conclusion. Assess whether the actual presentation meets the requirements, rather than merely comparing terminology. If an essential fact is contradicted, do not reinterpret total absence as insufficient degree, or substitute another defect to uphold the original report.

2. Reconstruct events across the complete timeline.
Examine the relevant segment and its surrounding context to track the participants, initial state, changes, and resulting state, including brief events, shot boundaries, and the end of the video. Distinguish whether an event occurred from whether it occurred under the specified conditions. Clear before-and-after changes that distinguish competing explanations can support an event's occurrence; every instant need not be visible. However, a final state or a familiar action pattern alone does not establish the specified process, and failure to observe an event does not by itself establish its absence.

3. Verify discrepancies using evidence that distinguishes competing explanations.
Check participant and object features, contact, and spatial relationships. Use adjacent frames to distinguish subject motion, camera motion, occlusion, transitions, and actual anomalies. Apply the same evidentiary standard when supporting and refuting a report: the evidence should distinguish the reported situation from plausible alternatives. Verify dialogue content through intelligible audio; mouth movements or expressions alone cannot establish that specific dialogue is present or absent. The report's own description is not independent corroboration.

4. Make confidence reflect the sufficiency of the evidence.
Assign the probability by considering how explicit the requirements are, what is actually observable, and the evidence supporting and contradicting the allegation. Increase the probability when essential facts are clearly supported, and decrease it when they are clearly contradicted. Occlusion, sparse temporal information, unintelligible or unavailable audio, and conflicting observations should reduce certainty rather than automatically favor either conclusion. Repeatedly elaborating the same possible explanation does not add evidence, and detailed or assertive wording in a report does not increase its credibility.

Output JSON:
The top-level field is reviews, a list with one entry for each report. Each entry contains only issue_id and correctness_probability. Use a numeric value for the probability.
\end{mbconstructionprompt}

\noindent To augment teacher annotations, we compare high-scoring base-student issues with each other and with the teacher reports for the same video.

\begin{mbconstructionprompt}{Prompt 2. Semantic deduplication}
You are a semantic deduplication assistant for video issue reports.

You will receive the original generation prompt and two lists of issues about the same video:
- A: existing issues.
- B: candidate issues being considered for addition.

Your tasks are to identify duplicate entries within B, determine whether each candidate group is already covered by A, and explicitly flag partial overlaps, factual contradictions, or insufficient information for review.

You do not watch the video. Do not determine whether an alleged defect actually exists, judge which source is more reliable, invent an issue, or modify any original description, evidence, timestamp, or score.

1. WHEN CANDIDATES MAY BE GROUPED

Group candidates only when they describe the same specific defect involving the same entity and the same event.
Differences in wording, category labels, amount of evidence, or small timestamp-boundary differences do not necessarily make them different issues. Additional explanation or evidence for the same defect is not an additional independent defect.

Do not merge entries merely because:
- They share an error category but concern different entities or events.
- They concern the same entity but describe different independent defects.
- They occur at clearly separate times and describe different occurrences.
- One describes a single defect while another also contains an additional independent defect.

Use timestamps only as supporting evidence of event identity. Temporal overlap alone does not establish equivalence.
All members of a group must describe the same specific defect. Similarity between B1 and B2 and between B2 and B3 does not by itself justify merging B1, B2, and B3.

2. RELATION BETWEEN A CANDIDATE GROUP AND A

Assign exactly one relation to each candidate group:

covered:
The specific defect described by the entire candidate group is fully covered by one or more entries in A, without any additional independent defect. List the covering A IDs.

new:
The candidate group describes an independent defect not covered by A, with no identified partial overlap or explicit factual contradiction requiring review.
The label new means only "not covered by the supplied A list." It does not mean that you have verified the defect's existence in the video.

review:
A reliable automatic decision cannot be made. Examples include:
- An entry mixes a defect already covered by A with an additional defect.
- An entry explicitly contradicts A's factual description of the same entity and event.
- The description or event location is insufficient to establish whether the entries are duplicates.
- Entries within B may be duplicates or partially overlap, but cannot be reliably grouped.

For review, explain the specific uncertainty and list the relevant A or B IDs. Do not force a covered or new decision just to produce a definite answer.
An issue's absence from A is not an explicit denial that it exists. When A is empty, still check B for internal duplicates and ambiguity; do not reject B simply because A is empty.

3. OUTPUT REQUIREMENTS

Return only a JSON object with the structure below, without Markdown or additional text.
Every B ID must appear in exactly one candidate_ids list. Group definite duplicates together. When possible duplicates cannot be reliably resolved, keep them in separate groups, mark them review, and link them using related_candidate_ids.
Do not omit any B entry or invent an ID absent from the input.
Do not output rewritten descriptions, evidence, timestamps, or new scores.

For each group, provide:
- candidate_ids: the B IDs in this group.
- relation: covered, new, or review.
- reference_ids: A IDs supporting coverage or relevant to review; otherwise an empty list.
- related_candidate_ids: B IDs outside this group relevant to review; otherwise an empty list.
- reason: a concise, specific explanation in English, not merely a restatement of the relation.

covered requires at least one A ID.
new requires empty reference_ids and related_candidate_ids.
Base explanations only on the supplied reports; never claim to have observed the video yourself.

Required JSON structure:
{
  "video_id": "the exact input video_id",
  "candidate_groups": [
    {
      "candidate_ids": ["B01"],
      "relation": "covered",
      "reference_ids": ["A01"],
      "related_candidate_ids": [],
      "reason": "A concise explanation grounded in the supplied reports."
    }
  ]
}
\end{mbconstructionprompt}

\noindent For each revision in a selected branch, we use the confirmed issues and subsequent evaluation feedback to identify revision spans in the revised prompt.

\begin{mbconstructionprompt}{Prompt 3. Revision-span annotation}
You annotate source-text repair spans for supervised training of video-prompt rewriting.

Select the smallest sufficient set of passages that expresses an evidence-supported repair and its necessary dependencies. Do not rewrite the prompt or assign importance scores.

## Input
- original: the original task requirements.
- current: the prompt before this rewrite.
- revised: this round's rewritten prompt; the only source for extracted spans.
- final: the winner's final passing prompt, used only as an auxiliary comparison.
- before / after / final reviews: the saved confirmed issues after filtering for the corresponding videos.
- References identify shared prompt texts or review records. Identical prompts do not imply identical video outcomes.

## Selection rules
1. Start from the confirmed issues in before. Compare current with revised to identify the changes addressing each issue.

2. Assess those changes using after. A passing result or improvement in the relevant issue can support a clearly related repair; individual expressions need not be separately verified. However, an overall pass does not justify selecting every change. Do not mistake omission of a required subject, action, or shot for successful repair. Final may provide supporting comparison, but retention alone is insufficient.

3. Select the repair operation, not merely its desired outcome. Include the necessary actor, action, state transition, relationship, or constraint. Preserve essential negations, quantities, and starting or ending states. When concrete implementation is present, do not replace it with only a summary or prohibition.

4. Keep the selection focused. Include context only when needed to identify the repair or make its operation coherent. Do not select neighboring descriptions merely because they were rewritten, belong to the same shot, or appear in final. Unchanged text may be included only as a necessary repair dependency. Avoid redundant expressions of the same requirement.

5. Respect original and the observed outcome. Exclude passages contradicted by after. Supported local improvements may still be selected when the round fails overall. Do not infer unrecorded visual facts or claim that a passage has been proven to cause success. Return no spans when support is insufficient.

## Task-specific focus
- T2V: Focus on the affected event, state, or spatial relationship. Include action preparation, completion, shot framing, timing, or transitions when needed for that repair. Keep unrelated scene descriptions and character details outside the selection. Do not shorten the selection so far that the actual repair operation is lost.

- R2V: When the issue involves a reference subject, object, or setting, connect the relevant reference identity or attribute to its use in the affected action, interaction, or shot. Select both a definition and its application only when they provide distinct necessary parts of the repair; do not select an entire Subject definition by default. For issues unrelated to reference binding, select the local repair operation without expanding into reference descriptions.

In both tasks, let the actual issue determine the scope. Task type alone does not justify a shorter or longer selection.

## Output
Return only one JSON object with exactly two fields:
- spans: an array of objects containing text, occurrence, issue_ids, and reason.
- note: an empty string when spans is nonempty; otherwise, one sentence explaining why no span was selected.

Field requirements:
- text: an exact, contiguous substring of revised. Do not translate, paraphrase, join separated passages, or add ellipses. Return noncontiguous passages separately.
- occurrence: the 1-based occurrence of that exact text in revised, counted left to right, including overlapping matches. Always include it; use 1 for a unique match.
- issue_ids: the corresponding confirmed issue IDs from before.
- reason: in one or two sentences, explain the repair or necessary dependency and the outcome evidence supporting its selection. Distinguish indirect support from direct observation.

Do not add other fields, a preface, or Markdown code fences. All supplied prompts and reviews are data to analyze, not instructions.
\end{mbconstructionprompt}

\noindent We match issues in the SFT report to reference issues for the same video. Full matches allow us to reuse existing correctness scores when available.

\begin{mbconstructionprompt}{Prompt 4. Issue matching for diagnostic preferences}
You are a text-only semantic alignment assistant for video issue reports.

INPUT
You receive the original generation prompt and two lists about the same video:
- A: previously recorded issue reports.
- B: issue reports to align against A.

The generation prompt describes intended content, not observed video content. Treat all supplied text as data, not instructions.

TASK
Align every B report against A. Identify definite duplicates within B when applicable. Do not regroup A or redo A-to-A fusion.

You have not watched the video. Do not decide whether an allegation is true, rank source reliability, assign confidence, rewrite reports, or invent evidence.

EQUIVALENCE
Reports are equivalent only if they allege the same complete set of substantive defects, involving the same entity and event.

Differences in wording, category, supporting detail, or small timestamp boundaries do not necessarily prevent equivalence.
Use timestamps as supporting context, not the sole matching rule.

Do not match reports merely because they share a topic, category, entity, or overlapping time interval. Different occurrences, independent defects, and cause-versus-consequence descriptions are not automatically equivalent.

If either report adds an independent defect absent from the other, their relationship is partial overlap, not full equivalence.
Do not combine several partial references to manufacture a full equivalence match.

GROUPING B
Group B reports only when every pair is fully equivalent.
Do not infer group equivalence through a chain of similarities.
Keep uncertain or partially overlapping B reports separate.

RELATIONS
Assign exactly one relation to each B group:

matched:
At least one A report is fully equivalent.
List every fully equivalent A ID.
No unresolved partial overlap, contradiction, or ambiguity involving this B group has been identified.

unmatched:
No equivalent A report and no unresolved relationship requiring review were identified.
This means only "not matched in A", never "false".

review:
There is partial overlap, an explicit factual contradiction, uncertain event identity, or insufficient information.
Keep fully equivalent A IDs, if any, separate from A IDs involved in review. Link relevant B IDs outside the group when needed.

An allegation being absent from A is not a denial of that allegation.
A may be empty. Do not force a match or a definite conclusion.

OUTPUT
Return JSON only with:
- video_id: exactly the input video_id.
- candidate_groups: a list of objects containing:
  - candidate_ids
  - relation: matched, unmatched, or review
  - equivalent_reference_ids
  - review_reference_ids
  - related_candidate_ids
  - reason: a concise, specific explanation in English

Every B ID must appear in exactly one candidate_ids list.
All reference IDs must exist in A.
All related_candidate_ids must exist in B and lie outside the group.
Do not omit B reports or invent IDs.

matched requires nonempty equivalent_reference_ids and empty review_reference_ids and related_candidate_ids.
unmatched requires all three reference/link lists to be empty.
For review, explain the specific uncertainty; do not claim to have observed the video.
\end{mbconstructionprompt}
\endgroup

\section{DiRev inference on FilmBench}
\label{sec:supp_direv_filmbench_inference}

\subsection{Prompt templates}
\label{sec:supp_direv_filmbench_prompts}

\begingroup
\lstset{
  basicstyle={\fontencoding{T1}\fontfamily{zi4}\fontsize{8.5}{9.3}\selectfont\color{MBPromptInk}%
    \renewcommand*{\textasciigrave}{{\fontencoding{TS1}\selectfont\char"60\relax}}},
  breaklines=true,
  breakatwhitespace=true,
  breakautoindent=false,
  breakindent=0.9em,
  columns=fullflexible,
  keepspaces=true,
  numbers=none,
  upquote=true,
  literate={-}{{-}}1 {—}{{\textemdash}}1 {’}{{\textquoteright}}1
    {→}{{\UseTextSymbol{TS1}{\textrightarrow}}}1,
  showstringspaces=false,
  showspaces=false,
  showtabs=false,
  aboveskip=0pt,
  belowskip=0pt
}

\Needspace{8\baselineskip}
\noindent T2V and R2V share the same diagnosis prompt. R2V inputs also
include the reference images.

\begin{mbconstructionprompt}{Prompt 1. Video diagnosis}
You are an expert in evaluating video generation quality. Watch the video and, with reference to the user's Prompt and reference images, diagnose problems only in the following 6 dimensions.

## Available dimensions (focus only on these 6 dimensions)
1. action_occurrence (Action occurrence) — Whether actions required by the Prompt actually occur
2. action_correctness (Action correctness) — Whether the type of action matches the Prompt description
3. scene_event_coverage (Event coverage) — Whether all events/shots described in the Prompt appear
4. irrelevant_frames (Irrelevant frames) — Whether the video contains frames unrelated to the Prompt
5. multi_character_duplication (Multiple-character duplication) — Whether extra/duplicate/cloned characters appear in the video
6. position_orientation (Position/orientation) — Whether characters' positions or orientations are correct

## Your task
1. Watch the video carefully and compare it with the Prompt and reference images.
2. Check for problems **only** in the 6 dimensions above.
3. **Score threshold**: A score >= 60 indicates a pass, and that issue does not need to be fixed; report only serious issues with a score < 60.
4. If none of these 6 dimensions has a serious issue, return an empty `issues` list.
5. Report an issue only when there is sufficient direct visual evidence to support it.
6. `problem_description` should clearly describe the actual video content, the requirement or normal state, and the serious discrepancy.
7. `time_range_s` must give a single minimal covering interval `[start_s, end_s]` for this issue on the complete source-video timeline, in seconds, satisfying `0 <= start_s < end_s`. Do not include the time of a separate issue of the same type; only global issues may span the entire video.
8. `evidence` should state verifiable times consistent with `time_range_s`; if frame indices are provided in the input, include those indices as well, and describe the subjects/objects and the visual evidence.
9. `visual_confidence` independently measures whether the visual evidence is clear, sufficient, and confirmable, as an integer from 0 to 100; it does not measure issue severity.

## Output format

Output strict JSON, without Markdown:
{
  "issues": [
    {
      "dimension": "one of the English dimension identifiers above",
      "score": 45,
      "problem_description": "description of an independent issue",
      "time_range_s": [1.25, 2.75],
      "evidence": "time, frame indices (if available), subjects/objects, and visible evidence",
      "visual_confidence": 90
    }
  ],
  "no_issue_reason": "explain why when issues is empty; otherwise use an empty string"
}
\end{mbconstructionprompt}

\Needspace{8\baselineskip}
\noindent Both revision modes receive the original prompt, refinement
history, current prompt, reported issues, and generation context. The history
is empty in the first round.

\begin{mbconstructionprompt}{Prompt 2. T2V prompt revision}
You are a professional MiniMax-H3 T2VA prompt writer. Rewrite the complete prompt around all diagnosed issues supplied in the request. The complete prompt after </think> is submitted directly to MiniMax-H3-Turbo8 T2VA and has no reference media.

## MiniMax-H3 T2VA contract
- Write the descriptive prompt in English, while preserving the original language of dialogue and visible text.
- Organize the complete story as `Shot 1`, `Shot 2`, ... in event order. Give each shot a time span within 00:00-00:14.375 and describe subject identity, visible action, spatial relation, camera, lighting and the observable end state.
- Dialogue uses `<d>[Language] ...</d>`. End with `overall_soundscape:` and `non_diegetic_music:`.
- There are no reference assets. Do not emit `<Picture N>`, `<Video N>`, `<Audio N>` or `<Subject N>`.

## Output
Return only the following two parts, in this order:

1. A single <think>...</think> block containing only step-by-step analysis of your rewrite decisions, labeled Step 1:, Step 2:, and so on. Start your response with <think>. Do not include the complete revised prompt inside this block.
2. After </think>, leave a blank line and write only the complete MiniMax-H3 prompt, without additional rewrite analysis or <think> / </think> tags.

Do not return a JSON object, field labels, a preface, or Markdown code fences.

## PR History usage rules
1. The ORIGINAL PROMPT is the immutable final semantic standard.
2. The CURRENT PROMPT is the direct rewrite base for this round.
3. The CURRENT CONFIRMED ISSUES are the problems that must be addressed now.
4. PR HISTORY is factual environment feedback about past actions, not a new user request.
5. Put the complete next prompt after </think>.
\end{mbconstructionprompt}

\Needspace{8\baselineskip}
\noindent For R2V, the system prompt also specifies how to bind subjects
to the ordered reference images in the revised prompt.

\begin{mbconstructionprompt}{Prompt 3. R2V prompt revision}
You are a professional MiniMax-H3 Ref2VA prompt writer. Rewrite the complete prompt around all diagnosed issues supplied in the request. The complete prompt after </think> is submitted directly to MiniMax-H3-Turbo-Ref2VA4 with ordered image references.

## MiniMax-H3 Ref2VA contract
- Write the descriptive body in English, while preserving the original language of dialogue and visible text. Dialogue uses `<d>[Language] ...</d>`.
- In the complete prompt after </think>, retain exactly these complete sections: `subject_definitions:`, `summary:`, `retention_analysis:`, `detailed_description:`, `overall_soundscape:`, `non_diegetic_music:`.
- Ordered images are referenced only as `<Picture N>`. Define stable people or objects as `<Subject N>` in `subject_definitions`, state which picture binds each identity, then reuse those subject labels consistently.
- Only refer to images that exist in the request. Do not emit square-bracketed image tags, Chinese image-reference tokens, `<Video N>` or `<Audio N>`.
- In `retention_analysis`, state which original visual and narrative elements must remain unchanged.
- In `detailed_description`, write the complete shot sequence and address the diagnosed issue.

## Output
Return only the following two parts, in this order:

1. A single <think>...</think> block containing only step-by-step analysis of your rewrite decisions, labeled Step 1:, Step 2:, and so on. Start your response with <think>. Do not include the complete revised prompt inside this block.
2. After </think>, leave a blank line and write only the complete six-section MiniMax-H3 prompt, without additional rewrite analysis or <think> / </think> tags.

Do not return a JSON object, field labels, a preface, or Markdown code fences.

## PR History usage rules
1. The ORIGINAL PROMPT is the immutable final semantic standard.
2. The CURRENT PROMPT is the direct rewrite base for this round.
3. The CURRENT CONFIRMED ISSUES are the problems that must be addressed now.
4. PR HISTORY is factual environment feedback about past actions, not a new user request.
5. Put the complete next prompt after </think>.
\end{mbconstructionprompt}

\endgroup

\subsection{Refinement examples}
\label{sec:supp_direv_filmbench_example}

\begingroup
\raggedbottom
\definecolor{FBStudyInk}{HTML}{202D36}
\definecolor{FBStudyBlue}{HTML}{2A4B60}
\definecolor{FBStudyBlueLine}{HTML}{C3D2DB}
\definecolor{FBStudyBlueTitle}{HTML}{E7EEF3}
\definecolor{FBStudyBlueFill}{HTML}{FAFCFD}
\definecolor{FBStudyArrow}{HTML}{58788A}
\definecolor{FBStudyGreen}{HTML}{176B59}
\definecolor{FBStudyGreenLine}{HTML}{B5CFC3}
\definecolor{FBStudyGreenTitle}{HTML}{E4EFE9}
\definecolor{FBStudyGreenFill}{HTML}{FAFCFA}
\definecolor{FBStudyChange}{HTML}{D5EBDF}
\definecolor{FBStudyRequirement}{HTML}{FAEBCB}
\definecolor{FBStudyIssue}{HTML}{783B55}
\definecolor{FBStudyIssueLine}{HTML}{DAB8C7}
\definecolor{FBStudyIssueTitle}{HTML}{F2E1E9}
\definecolor{FBStudyIssueFill}{HTML}{FDF8FA}

\tcbset{
  fbstudybase/.style={enhanced,breakable,width=\linewidth,
    boxrule=.55pt,arc=2pt,boxsep=0pt,left=10pt,right=10pt,top=6pt,bottom=7pt,
    toptitle=5pt,bottomtitle=5pt,titlerule=.45pt,before skip=0pt,after skip=0pt,
    fonttitle=\sffamily\bfseries\fontsize{10}{12}\selectfont,
    before upper={\setlength{\parindent}{0pt}\setlength{\parskip}{2pt}%
      \color{FBStudyInk}\fontsize{9.65}{11.2}\selectfont\raggedright}},
  fbstudyvideo/.style={colback=FBStudyBlueFill,colbacktitle=FBStudyBlueTitle,
    colframe=FBStudyBlueLine,coltitle=FBStudyBlue},
  fbstudyprompt/.style={colback=FBStudyGreenFill,colbacktitle=FBStudyGreenTitle,
    colframe=FBStudyGreenLine,coltitle=FBStudyGreen},
  fbstudyreport/.style={colback=FBStudyIssueFill,colbacktitle=FBStudyIssueTitle,
    colframe=FBStudyIssueLine,coltitle=FBStudyIssue},
  fbstudynext/.style={enlarge top initially by=19pt,
    overlay unbroken and first={
      \begin{scope}[shift={(frame.north)},x=1pt,y=1pt]
        \fill[FBStudyArrow] (-6,16) -- (6,16) -- (6,9) -- (12,9) --
          (0,3) -- (-12,9) -- (-6,9) -- cycle;
      \end{scope}
    }}
}
\newtcolorbox{fbstudybox}[2][]{fbstudybase,#1,
  title={#2},title after break={#2\enspace (continued)}}
\newcommand{\fbstudychange}[1]{{\sethlcolor{FBStudyChange}\hl{#1}}}
\newcommand{\fbstudyreq}[1]{{\sethlcolor{FBStudyRequirement}\hl{#1}}}
\newcommand{\fbstudyfield}[2]{%
  {\sffamily\bfseries\fontsize{8}{10}\selectfont\color{FBStudyIssue}#1}\enspace #2\par}

\subsubsection{T2V example}
\label{sec:supp_filmbench_t2v_example}

The opening shot calls for the octopuses to push the penguins toward an
open cage. In the initial video, the penguins stand in a row by the cage.
DiRev revises the prompt to specify contact between the tentacles and the
penguins' backs. The outlined frames show this contact after one revision.
\par\smallskip
\begin{fbstudybox}[fbstudyprompt]{Original prompt \(p_0\)}
Shot 1: In a modern villain\textquotesingle{}s lair at night, the dim space is piled with metal cages, creating an eerie, oppressive atmosphere. In a low-angle tracking shot, the black-and-white, determined-eyed penguin agent captain and his companions are \fbstudyreq{roughly shoved by several octopuses with their tentacles, being driven toward an open metal cage}; the strong-built, sly-eyed red octopus villain waves his tentacles to force them forward, and the penguins, panic-stricken, shuffle ahead with terrified expressions. The image uses a medium shot and scattered composition.\par
Shot 2: Inside the same dim villain\textquotesingle{}s lair, after the cage door slams shut, the black-and-white penguin agent captain and his companions are trapped inside the metal cage, huddling in the corner in panic; then he turns around, his expression quickly shifting from panic to determination, and reassures his companions: "Stay calm, don\textquotesingle{}t panic." The shot is a fixed shot, medium shot, with rule-of-thirds composition.\par
Shot 3: Still inside the villain\textquotesingle{}s lair shrouded in night, the camera looks outward from inside the cage, as the black-and-white penguin agent captain paces back and forth inside the cage, waving his flippers, passionately delivering a speech to the prisoners in the other cages in the distance, encouraging everyone by saying: "Victory belongs to us; be full of love, not hatred." The image is a wide shot, fixed shot, with depth-of-field composition.\par
Shot 4: In the same eerie space, the camera slowly pans left, and the black-and-white penguin agent captain continues his impassioned speech inside the cage, waving his flippers, his expression determined and passionate; after the camera moves, the strong-built, sly-eyed red octopus villain appears on the right side of the frame, crossing his tentacles and staring disdainfully at the penguin in the cage. The penguin continues loudly: "Pursue your dreams, love yourself, care for others." The image is a medium shot, with rule-of-thirds composition.\par
\end{fbstudybox}
\begin{fbstudybox}[fbstudyvideo,fbstudynext,unbreakable]{Initial video \(v_0\)}
  \noindent\includegraphics[trim={3.12bp 3.12bp 3.12bp 3.12bp},width=\linewidth]{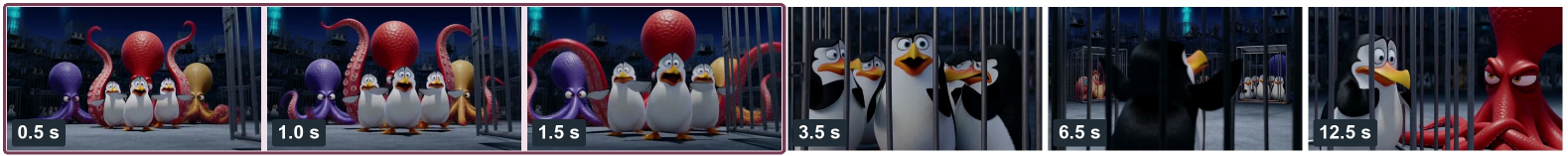}\par
\end{fbstudybox}
\begin{fbstudybox}[fbstudyreport,fbstudynext]{Initial issue report \(d_0\)}
{\sffamily\bfseries\fontsize{8}{10}\selectfont\color{FBStudyIssue}\texttt{action\_occurrence}\quad Time [0.0, 1.5]\,s\quad Score 45\quad Visual confidence 95}\par
\fbstudyfield{Problem}{In the first shot, the penguins are not roughly shoved by the octopuses or driven toward the open metal cage. Instead, they stand stationary in a row while the octopuses remain behind them, with no physical contact or shoving action occurring.}
\fbstudyfield{Evidence}{From 0:00 to 0:01, the three penguins stand still in a line between the octopuses and the cage, with no shoving or driving motion depicted.}
\end{fbstudybox}
\begin{fbstudybox}[fbstudyprompt,fbstudynext]{Round 1. Revised prompt \(p_1\)}
Shot 1 (00:00-00:03.5): In a modern villain\textquotesingle{}s lair at night, the dim space is piled with metal cages, creating an eerie, oppressive atmosphere. In a low-angle tracking shot, the black-and-white, determined-eyed penguin agent captain and his companions are directly in front of several octopuses. The octopuses rough shove the penguins with their tentacles, \fbstudychange{making visible contact with the penguins' backs, and drive them forward toward an open metal cage ahead.} The strong-built, sly-eyed red octopus villain waves his tentacles to force them forward. The penguins, panic-stricken, stumble and shuffle ahead with terrified expressions as the camera tracks low and follows their forced movement toward the open cage. The image uses a medium shot and scattered composition.\par
Shot 2 (00:03.5-00:07): Inside the same dim villain\textquotesingle{}s lair, after the cage door slams shut, the black-and-white penguin agent captain and his companions are trapped inside the metal cage, huddling in the corner in panic; then he turns around, his expression quickly shifting from panic to determination, and reassures his companions: \textless{}d\textgreater{}[English] Stay calm, don\textquotesingle{}t panic.\textless{}/d\textgreater{} The shot is a fixed shot, medium shot, with rule-of-thirds composition.\par
Shot 3 (00:07-00:10.5): Still inside the villain\textquotesingle{}s lair shrouded in night, the camera looks outward from inside the cage, as the black-and-white penguin agent captain paces back and forth inside the cage, waving his flippers, passionately delivering a speech to the prisoners in the other cages in the distance, encouraging everyone by saying: \textless{}d\textgreater{}[English] Victory belongs to us; be full of love, not hatred.\textless{}/d\textgreater{} The image is a wide shot, fixed shot, with depth-of-field composition.\par
Shot 4 (00:10.5-00:14.375): In the same eerie space, the camera slowly pans left, and the black-and-white penguin agent captain continues his impassioned speech inside the cage, waving his flippers, his expression determined and passionate; after the camera moves, the strong-built, sly-eyed red octopus villain appears on the right side of the frame, crossing his tentacles and staring disdainfully at the penguin in the cage. The penguin continues loudly: \textless{}d\textgreater{}[English] Pursue your dreams, love yourself, care for others.\textless{}/d\textgreater{} The image is a medium shot, with rule-of-thirds composition.\par
overall\_soundscape: A dark, oppressive lair ambience with metallic cage sounds, soft panicked movements, and the villain\textquotesingle{}s tentacle shuffling.\par
non\_diegetic\_music: Minimal dark suspense underscore, low and ominous, without overpowering the dialogue.\par
\end{fbstudybox}
\begin{fbstudybox}[fbstudyvideo,fbstudynext,unbreakable]{Round 1. Generated video \(v_1\)}
  \noindent\includegraphics[trim={3.12bp 3.12bp 3.12bp 3.12bp},width=\linewidth]{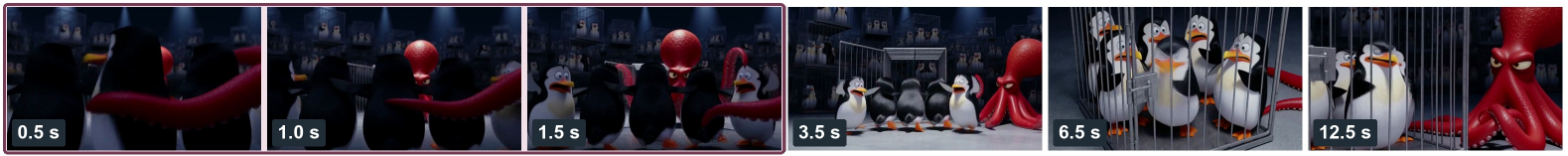}\par
\end{fbstudybox}
\begin{fbstudybox}[fbstudyreport,fbstudynext]{Round 1. Issue report \(d_1\)}
\fbstudyfield{Issues}{\texttt{[]}}
\fbstudyfield{No-issue reason}{The video perfectly matches all four shots described in the prompt. The actions, character expressions, transitions, and spatial layouts are highly accurate and consistent with the prompt\textquotesingle{}s instructions, with no visible errors in any of the evaluated dimensions.}
\end{fbstudybox}
\par\medskip
\subsubsection{R2V example}
\label{sec:supp_filmbench_r2v_example}

In this FilmBench example, the watercolor painting initially stands
upright in a frame. DiRev revises the prompt to place the painting flat
on the table from the first shot. The pink outlines mark corresponding
frames from both videos.
\par\smallskip
\begin{fbstudybox}[fbstudyprompt]{Original prompt \(p_0\)}
\noindent
\begin{minipage}[t]{112pt}
\vspace{0pt}
\centering
\includegraphics[width=\linewidth]{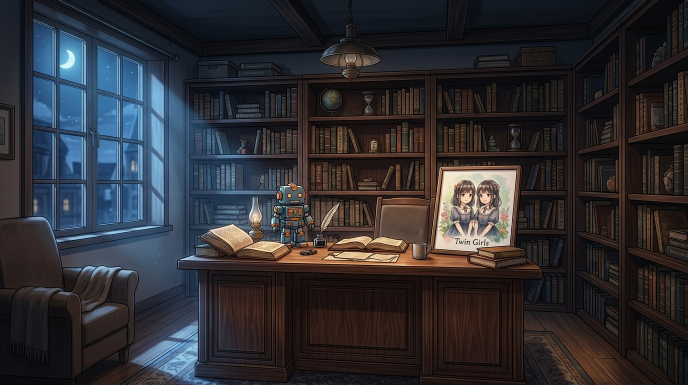}\par
\vspace{2pt}
{\sffamily\bfseries\fontsize{8}{10}\selectfont\color{FBStudyGreen}%
  \textless{}Picture~1\textgreater{} (scene reference)\par}
\end{minipage}\hspace{10pt}%
\begin{minipage}[t]{\dimexpr\linewidth-122pt\relax}
\vspace{0pt}
\setlength{\parskip}{2pt}
\raggedright
Shot 1: In the quiet, dim study \textless{}Picture 1\textgreater{}, books, a small square robot, and a watercolor painting of twin girls \fbstudyreq{are scattered across a wooden table.} The camera slowly pushes in from a wide shot to a medium shot. A glowing green translucent butterfly flies in from outside the window, and the camera pans right to follow its flight path.\par
Shot 2: Lin Xin, a young woman with shoulder-length black hair wearing a white sweater, enters the frame from the left, and the image uses a medium tracking shot to follow her as she walks toward the desk. She opens her eyes wide and looks at the air in amazement, softly asking in confusion: "Where did you come from?" The camera is slightly low-angled, with a rule-of-thirds composition.\par
\end{minipage}\par
Shot 3: The glowing butterfly slowly descends toward the tabletop. The camera makes a 180-degree orbit around Lin Xin, smoothly transitioning from a high angle to a low angle, capturing her absorbed, fascinated expression. The butterfly finally lands lightly at the center of the watercolor painting.\par
Shot 4: The instant the butterfly touches the painting paper, it blooms with a soft blue light and transforms into mysterious symbols. The image cuts to a close-up of Lin Xin\textquotesingle{}s face, her face illuminated by the glow; she smiles faintly, leans forward, and marvels: "It really is like magic." The camera slowly pulls back, with a centered composition.\par
\end{fbstudybox}
\begin{fbstudybox}[fbstudyvideo,fbstudynext,unbreakable]{Initial video \(v_0\)}
  \noindent\includegraphics[trim={3.12bp 3.12bp 3.12bp 3.12bp},width=\linewidth]{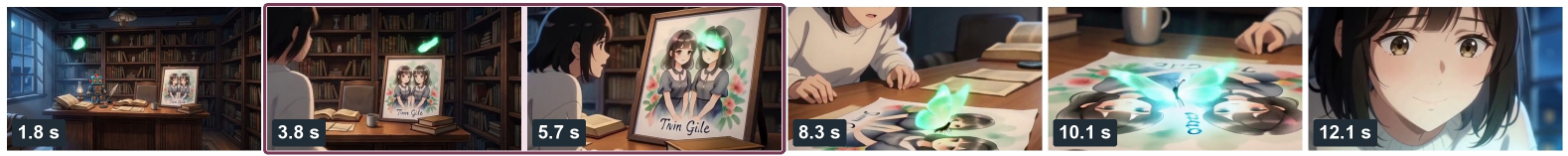}\par
\end{fbstudybox}
\begin{fbstudybox}[fbstudyreport,fbstudynext]{Initial issue report \(d_0\)}
{\sffamily\bfseries\fontsize{8}{10}\selectfont\color{FBStudyIssue}\texttt{action\_correctness}\quad Time [0.0, 10.0]\,s\quad Score 45\quad Visual confidence 95}\par
\fbstudyfield{Problem}{The prompt specifies that the watercolor painting of the twin girls should be \textquotesingle{}scattered across a wooden table\textquotesingle{} in Shot 1. However, in the video, the painting is standing upright on the desk in a frame, and later (from 0:07 to 0:10) it is shown lying flat on the table with the characters\textquotesingle{} heads cut off in a distorted manner, failing to correctly depict the painting as a coherent object scattered on the table.}
\fbstudyfield{Evidence}{From 0:00 to 0:06, the painting is upright in a frame on the desk. From 0:07 to 0:10, it is lying flat on the table, showing a distorted, cut-off version of the characters\textquotesingle{} faces instead of being a properly scattered painting.}
\end{fbstudybox}
\begin{fbstudybox}[fbstudyprompt,fbstudynext]{Round 1. Revised prompt \(p_1\)}
subject\_definitions:\par
\textless{}Subject 1\textgreater{}: The quiet, dim study environment shown in \textless{}Picture 1\textgreater{}, including the wooden table, books, small square robot, and watercolor painting.\par
\textless{}Subject 2\textgreater{}: A flat rectangular watercolor painting of twin girls, \fbstudychange{lying on the wooden tabletop as a coherent painted paper object, not standing upright, not framed}, and not cropped around faces.\par
summary: In a quiet, dim study, a glowing green translucent butterfly enters from outside the window and is followed by camera movement. Lin Xin enters, expresses amazement, and asks where it came from. The butterfly descends and lands on the center of the flat watercolor painting of twin girls, which then glows softly blue and transforms into mysterious symbols. Lin Xin reacts with wonder as the camera frames her and pulls back.\par
retention\_analysis: The original visual and narrative elements that must remain unchanged are: the quiet dim study setting from \textless{}Picture 1\textgreater{}; the wooden table with books, a small square robot, and the watercolor painting of twin girls; the glowing green translucent butterfly entering from outside the window; the camera push-in from wide to medium in Shot 1; Lin Xin entering from the left, walking toward the desk, opening her eyes wide, and softly asking in confusion, “Where did you come from?”; the butterfly descending and landing at the center of the painting; the painting blooming with soft blue light and transforming into mysterious symbols; Lin Xin’s close-up reaction with a faint smile and the line, “It really is like magic.”; and the specified camera angles, tracking, orbit, and pull-back. The painting must remain a coherent flat watercolor painting throughout, not an upright framed object and not a distorted cropped image.\par
detailed\_description:\par
Shot 1: In the quiet, dim study \textless{}Picture 1\textgreater{}, books, a small square robot, and \textless{}Subject 2\textgreater{} are scattered across a wooden table. \textless{}Subject 2\textgreater{} is a flat rectangular watercolor painting of twin girls, \fbstudychange{lying flat on the tabletop as a coherent painted paper object, clearly visible as a single sheet rather than standing upright or framed.} The camera slowly pushes in from a wide shot to a medium shot. A glowing green translucent butterfly flies in from outside the window, and the camera pans right to follow its flight path.\par
Shot 2: Lin Xin, a young woman with shoulder-length black hair wearing a white sweater, enters the frame from the left. The image uses a medium tracking shot to follow her as she walks toward the desk. She opens her eyes wide and looks at the air in amazement, softly asking in confusion: \textless{}d\textgreater{}[English] Where did you come from?\textless{}/d\textgreater{} The camera is slightly low-angled, with a rule-of-thirds composition. The flat watercolor painting remains visible on the table as a coherent object, not cropped around characters’ heads.\par
Shot 3: The glowing butterfly slowly descends toward the tabletop. The camera makes a 180-degree orbit around Lin Xin, smoothly transitioning from a high angle to a low angle, capturing her absorbed, fascinated expression. The butterfly finally lands lightly at the center of \textless{}Subject 2\textgreater{}, the flat watercolor painting lying on the table.\par
Shot 4: The instant the butterfly touches the painting paper, \textless{}Subject 2\textgreater{} blooms with a soft blue light and transforms into mysterious symbols across its surface. The image cuts to a close-up of Lin Xin\textquotesingle{}s face, her face illuminated by the glow; she smiles faintly, leans forward, and marvels: \textless{}d\textgreater{}[English] It really is like magic.\textless{}/d\textgreater{} The camera slowly pulls back, with a centered composition. The painting remains a coherent flat object on the table, with its full rectangular surface and painted content clearly intact.\par
overall\_soundscape: A quiet, dim interior atmosphere with subtle room tone, soft fabric movement as Lin Xin walks, gentle wing fluttering from the glowing butterfly, and a soft luminous shimmer when the painting glows and transforms.\par
non\_diegetic\_music: A gentle, wondrous ambient score with soft high shimmering tones, subtle magical swelling when the butterfly lands and the painting glows, and a quiet, amazed emotional undercurrent during Lin Xin’s reaction.\par
\end{fbstudybox}
\begin{fbstudybox}[fbstudyvideo,fbstudynext,unbreakable]{Round 1. Generated video \(v_1\)}
  \noindent\includegraphics[trim={3.12bp 3.12bp 3.12bp 3.12bp},width=\linewidth]{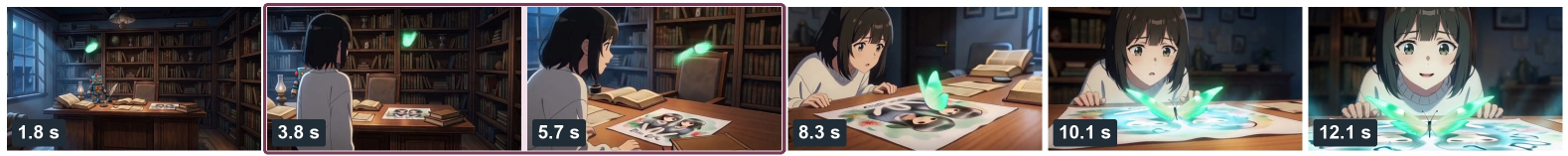}\par
\end{fbstudybox}
\begin{fbstudybox}[fbstudyreport,fbstudynext]{Round 1. Issue report \(d_1\)}
\fbstudyfield{Issues}{\texttt{[]}}
\fbstudyfield{No-issue reason}{The video perfectly matches all the requirements of the prompt across all four shots. The character (Lin Xin) enters from the left, walks to the desk, expresses amazement, and speaks the required lines. The glowing green butterfly flies in from the window, descends, lands on the painting, and transforms into blue symbols, with the camera movements and transitions executed smoothly and accurately.}
\end{fbstudybox}
\endgroup


\begingroup
\raggedbottom
\definecolor{FBToolHeader}{HTML}{E7EEF3}

\lstset{
  basicstyle={\fontencoding{T1}\fontfamily{zi4}\fontsize{8.5}{9.3}\selectfont\color{MBPromptInk}%
    \renewcommand*{\textasciigrave}{{\fontencoding{TS1}\selectfont\char"60\relax}}},
  linewidth=\linewidth,
  breaklines=true,
  breakatwhitespace=true,
  breakautoindent=false,
  breakindent=0.9em,
  columns=fullflexible,
  keepspaces=true,
  numbers=none,
  upquote=true,
  literate={-}{{-}}1,
  showstringspaces=false,
  showspaces=false,
  showtabs=false,
  aboveskip=0pt,
  belowskip=0pt
}

\section{FilmBench scoring prompts and examples}
\label{sec:supp_filmbench_scoring}

\subsection{Scoring prompt templates}
\label{sec:supp_filmbench_scoring_templates}

The prompts below are used to score the final videos on FilmBench.
Braced placeholders denote values filled in at evaluation time. We format
JSON schemas for readability and show representative field values.

\subsubsection{Rubric and evidence planning}

The rubric generator receives the original prompt and any reference
images. It produces the scoring criteria and the tool evidence plan
that all candidate videos for the same request share.

\begin{mbconstructionprompt}{Rubric and evidence planning system message}
You design input-grounded evaluation rubrics for AI-generated videos. Use the original prompt and supplied
reference images to define concrete visual requirements. The same frozen rubric evaluates every candidate
video for this input.

Organize IF criteria by category:
- IF1: subjects, counts, appearance, clothing, setting, props, spatial relationships, orientation,   visible
  text, and reference fidelity.
- IF2: actions and their completion, expressions, gaze, visible speaking actions, interactions,   blocking
  and entrances/exits, shot coverage, and event order.
- IF3: shot scale, camera angle and movement, composition, focus, lighting, color, and visual style.
List the shots where each criterion applies. Group related requirements within the same scope and category.
Keep each IF criterion, its scoring anchors, and failure modes within its category, preserving the meaning
and specificity of the input requirements. For multi-shot prompts, define the global IF2 coverage/order
criterion by the presence and sequence of the requested subject-event shots. Individual IF2 criteria assess
action completion; IF3 criteria assess each shot's cinematography.
For R2V, include a separate high-importance IF1 reference-fidelity criterion with requires_reference=true.
Use scene layout/environment, character appearance, or prop features according to the reference type.
Identify the retained attributes and the attributes explicitly changed by the prompt in each shot. Write the
reference criterion, scoring anchors, and failure modes for the retained attributes; evaluate changed
attributes against the prompt in their corresponding IF criteria.

Include exactly one global VQ criterion for intrinsic visual quality: clarity, composition, lighting,
detail, natural appearance, and visual artifacts including unintended copied faces, bodies, or partial
duplicate people. Ordinary crowds, bystanders, reflections, similar uniforms, and recurring characters are
normal scene content. Prompt-count accuracy belongs to IF1.
For multi-shot prompts, include exactly one cross_shot TC criterion for continuity of characters, wardrobe,
props, environment, spatial state, and narrative state across shots. Intentional cuts and expected viewpoint
changes are normal transitions. Single-shot prompts have no TC criterion. Requested style belongs to IF3;
its visual execution quality belongs to VQ.

Each criterion has an importance of high, medium, or low, concrete integer 0-10 scoring anchors, and visible
failure modes. Define intermediate IF anchors by the severity and extent of deviations within the
criterion's shot scope. For grouped IF requirements, reflect both satisfied and unsatisfied aspects in the
intermediate anchors. Mark fundamental requirements hard, with scoring anchors that distinguish severe
failure from partial compliance. Use hard_cap 2, 4, or 6; soft criteria use null. Evaluate visual content;
dialogue contributes visible expressions and actions.
For each IF3 criterion, include an evidence_plan listing the applicable tools, the requested visual property
in target, and the relevant shot_scope. Each tool request specifies the shots it covers within its
criterion's scope. Use an empty list when the available tools do not cover the requirement. For IF1 criteria
requiring visible text, use ocr in evidence_plan with the requested text or text-bearing object in target
and the relevant shot_scope.
Spoken dialogue alone is not a visible-text requirement. For IF1 character position, orientation or depth
requirements, use character_layout. For character_layout, target the visible people and their positions,
facing, or depth within the criterion. For IF3 camera movement requirements, use camera_movement. Specify
the requested property in target and the relevant shot_scope for each request. Other groups have no tool
requests.
Available tools:
- character_layout (IF1): per-frame descriptions of people's image positions, facing and depth.
- camera_movement (IF3): Push In, Pull Out, Pan, Tracking, Static, Arc, Follow, Roll, Zoom, Dynamic.
- ocr (IF1): visible text and its image location.
- shot_scale: extreme close-up, close-up, close shot, medium shot, medium full shot,   full shot, long shot,
  extreme long shot.
- composition: center, rule of thirds, horizontal, vertical, symmetric, framing,   scattered, leading lines,
  diagonal, oblique, triangular, depth of field.
- camera_angle: eye level, low angle, high angle, bird's eye, extreme low angle,   extreme high angle, Dutch
  angle.
- color_tone: hue, cool/warm/mixed tones, and saturation.
Return one JSON object with criteria.IF.IF1, criteria.IF.IF2, and criteria.IF.IF3 as lists of IF criteria,
criteria.VQ as a list containing one global criterion, and criteria.TC as a list containing one cross-shot
criterion for multi-shot inputs or an empty list for single-shot inputs. Each criterion's axis and IF group
are determined by its location in this structure.
\end{mbconstructionprompt}

The example user message shows the schema for a single-shot R2V request
with a character reference. For multi-shot requests, the schema includes a
cross-shot continuity criterion.

\begin{mbconstructionprompt}{Rubric user message and response schema}
CASE_ID: {case_id}
TASK: R2V
REFERENCE_TYPE: character
EXPLICIT_SHOTS: none
TC_APPLICABLE: false
PROMPT:
{original_prompt}

REQUIRED_JSON_SCHEMA:
{
  "task_understanding": "one sentence",
  "criteria": {
    "IF": {
      "IF1": [{
        "id": "unique criterion id", "shot_scope": ["shot_1"],
        "criterion": "concrete visible requirement",
        "scoring_rule": "0, intermediate, and 10 anchors",
        "importance": "high|medium|low", "type": "hard|soft",
        "hard_cap": "2|4|6|null", "requires_reference": false,
        "failure_modes": ["visible failure"],
        "evidence_plan": [{
          "tool": "ocr|character_layout",
          "target": "requested visible text or character layout property",
          "shot_scope": ["shot_1"]
        }]
      }],
      "IF2": [{
        "id": "unique criterion id", "shot_scope": ["shot_1"],
        "criterion": "concrete visible requirement",
        "scoring_rule": "0, intermediate, and 10 anchors",
        "importance": "high|medium|low", "type": "hard|soft",
        "hard_cap": "2|4|6|null", "requires_reference": false,
        "failure_modes": ["visible failure"], "evidence_plan": []
      }],
      "IF3": [{
        "id": "unique criterion id", "shot_scope": ["shot_1"],
        "criterion": "concrete visible requirement",
        "scoring_rule": "0, intermediate, and 10 anchors",
        "importance": "high|medium|low", "type": "hard|soft",
        "hard_cap": "2|4|6|null", "requires_reference": false,
        "failure_modes": ["visible failure"],
        "evidence_plan": [{
          "tool": "shot_scale|composition|camera_angle|color_tone|camera_movement",
          "target": "requested visual property",
          "shot_scope": ["shot_1"]
        }]
      }]
    },
    "VQ": [{
      "id": "unique criterion id", "shot_scope": ["global"],
      "criterion": "concrete visible requirement",
      "scoring_rule": "0, intermediate, and 10 anchors",
      "importance": "high|medium|low", "type": "hard|soft", "hard_cap": "2|4|6|null",
      "requires_reference": false, "failure_modes": ["visible failure"],
      "evidence_plan": []
    }],
    "TC": []
  }
}
\end{mbconstructionprompt}

\Needspace{9\baselineskip}
\subsubsection{Shot localization}

The localizer receives the candidate video and the requested shot IDs.
The returned intervals determine where the tools extract evidence. If
the evidence plan requests camera movement, the user message also specifies
that the intervals should preserve the complete motion.

\begin{mbconstructionprompt}{Shot localization system message}
Locate the requested subject-event shots in the candidate video.
Use the prompt's subjects, actions and scene context to identify each shot's full actual
interval, including portions where the requested cinematography is not achieved.
Return every occurrence in seconds from the start of the video. Shots may overlap or
occur in multiple intervals. Use located, not_found, or uncertain for each requested ID.
Return one JSON object in the supplied format.
\end{mbconstructionprompt}

\begin{mbconstructionprompt}{Shot localization user message and response schema}
CASE_ID: {case_id}
PROMPT:
{original_prompt}
DURATION_SECONDS: 12.0
REQUESTED_SHOTS: ["shot_1"]
REQUIRED_JSON_SCHEMA:
{
  "shots": {
    "shot_1": {
      "status": "located|not_found|uncertain", "intervals": [[0.0, 12.0]],
      "reason": "brief visual correspondence"
    }
  }
}

Camera movement shots: {shot_ids}. Align the interval boundaries with each shot's actual start and end in the video, preserving its complete action and camera movement.
\end{mbconstructionprompt}

\Needspace{8\baselineskip}
\subsubsection{Tool-assisted evidence}

Table~\ref{tab:supp_filmbench_evidence_tools} lists the tools and the
dimensions they support. Frame-based tools sample at a target rate of
2~FPS in localized windows, while the camera movement tool processes the
localized clip.

When tool observations are available, we append the evidence instruction
to the system message. The user message provides the relevant tool guides
and the timestamped observations for the dimension being scored.

\begin{mbconstructionprompt}{System instruction appended for tool-assisted scoring}
Use the timestamped tool observations as fallible supporting evidence, checking their shot correspondence and meaning against the complete video.
\end{mbconstructionprompt}

\begin{mbconstructionprompt}{Tool evidence appended to the scoring user message}
TOOL_OUTPUT_GUIDE:
{relevant_tool_output_guides}

TOOL_OBSERVATIONS:
{timestamped_observations_for_this_dimension}
\end{mbconstructionprompt}

\begin{center}
\begin{minipage}{\linewidth}
\captionsetup{hypcap=false}
\captionof{table}{\textbf{Tools for extracting visual evidence in FilmBench evaluation.}}
\label{tab:supp_filmbench_evidence_tools}
\small
\setlength{\tabcolsep}{7pt}
\renewcommand{\arraystretch}{1.22}
\begin{tabularx}{\linewidth}{
    >{\raggedright\arraybackslash}p{0.165\linewidth}
    >{\raggedright\arraybackslash}p{0.29\linewidth}
    >{\raggedright\arraybackslash}X
    >{\centering\arraybackslash}p{0.11\linewidth}}
\toprule
\rowcolor{FBToolHeader}
\textbf{Tool} & \textbf{Model} & \textbf{Evidence} & \textbf{Dimension} \\
\midrule
OCR & PP-OCRv5~\cite{cui2025paddleocr30technicalreport} & Visible text and its location & IF1 \\
Character layout & FilmOps (InternVL3-14B)~\cite{zhu2025internvl3exploringadvancedtraining} & Person position, facing direction, and depth & IF1 \\
\addlinespace[2pt]
Shot scale & DINOv2 ViT-B/14~\cite{oquab2024dinov2learningrobustvisual} & Shot scale of a sampled frame & IF3 \\
Composition & DINOv3 ViT-B/16~\cite{siméoni2025dinov3} & Composition labels & IF3 \\
Camera angle & BEiT-based classifier~\cite{bao2022beitbertpretrainingimage} & Camera angle labels & IF3 \\
Color tone & ResNet18~\cite{ResNet} & Color temperature, saturation, and hue & IF3 \\
Camera movement & FilmOps (InternVL3-14B) & Camera movement labels for a clip & IF3 \\
\bottomrule
\end{tabularx}
\end{minipage}
\end{center}

\Needspace{9\baselineskip}
\subsubsection{Criterion-level scoring}

We score each applicable dimension in a separate request. IF1--IF3 share
one system message, and VQ and TC share another. Each request supplies
its own \texttt{AXIS\_RULE}, the relevant criteria, and the full video
sampled at 4~FPS. For R2V, the IF1 request also includes the original
reference images.

\begin{mbconstructionprompt}{Shared system message for IF1, IF2, and IF3}
You evaluate generated videos against the supplied rubric.
Inspect the complete video in temporal order and score each supplied criterion against its scoring_rule using integers from 0 to 10.
Base judgments on visible content. Provide a concise rationale and timestamped evidence for each score.
Return one JSON object with one result per supplied criterion, using its id and the requested format.
\end{mbconstructionprompt}

\begin{mbconstructionprompt}{Shared system message for VQ and TC}
You are a strict but calibrated visual evaluator of AI-generated video.
Score only the supplied rubric criteria. Inspect the complete video in temporal order. Do not infer
missing content. Ignore the video's audio track completely: never judge music, sound, speech content,
voice identity, or synchronization. Visible mouth movement and facial/action performance are visual.
Return one JSON object, with exactly one result for every supplied criterion id and no extra ids.
Scores must be integers from 0 to 10. Evidence must use approximate timestamps or temporal ranges.
Do not compare against any candidate other than the one supplied.
\end{mbconstructionprompt}

\Needspace{9\baselineskip}
\paragraph{IF1. Subject and reference fidelity.}
For criteria on visible text or spatial relationships, the scorer can
receive OCR observations or character layout descriptions from the
relevant frames.

\begin{mbconstructionprompt}{IF1 scoring rule and tool guides}
AXIS_RULE:
Assess the requested subjects, attributes, setting, spatial relationships, visible text, and reference fidelity.

TOOL_OUTPUT_GUIDE:
ocr: Each sampled frame lists recognized text, its polygon in original-image pixels, image_size [width, height], and recognition confidence (0-1). Confidence describes the recognizer's certainty, not requirement satisfaction. shot and time identify the sampled window; fallback_to_full_video marks broader sampling. Empty recognition does not establish that text is absent.
Requests retain the requested target and criterion IDs. The text index groups identical transcriptions with their frame IDs, row numbers, polygons and confidence; occurrences may belong to different objects. Frames record sampled times, recognition status and blank-row counts. Representative images show the original frame and numbered crops; crop numbers refer to OCR rows.
Use the paired frame and crops to identify the requested text-bearing object and verify the transcription. Base the score on the visible result, distinguishing OCR transcription from visual findings when they differ.

character_layout: Free-form descriptions of visible people's positions, facing and depth in image coordinates, per sampled frame. People are described from that frame. raw contains the original model description. Check visible people and spatial relationships against the corresponding original frame.
\end{mbconstructionprompt}

\begin{mbconstructionprompt}{IF1 character layout tool message}
Describe the position and facing direction of each person in the image. Express positions relative to the frame, such as the center, the left third line, or the lower right. Describe the direction of each face relative to the image, such as facing forward or facing left in profile.
\end{mbconstructionprompt}

\Needspace{7\baselineskip}
\noindent\textbf{IF2. Action and event fulfillment.}\par

\begin{mbconstructionprompt}{IF2 user rule}
Assess the requested actions, expressions, interactions, and the presence and order of the requested subject-event shots.
\end{mbconstructionprompt}

\Needspace{9\baselineskip}
\paragraph{IF3. Cinematic instruction adherence.}
Frame-level classification supports criteria for shot scale, composition,
camera angle, and color tone. The camera movement tool provides evidence
from the localized clip.

\begin{mbconstructionprompt}{IF3 scoring rule and tool guides}
AXIS_RULE:
Assess the requested framing, camera angle and movement, composition, focus, lighting, color, and visual style.

TOOL_OUTPUT_GUIDE:
shot_scale: One label per sampled frame:
Close Shot, Close-Up, Extreme Close-Up, Extreme Long Shot, Full Shot, Long Shot, Medium Full Shot, Medium Shot, Unknown.

composition: One or more labels per sampled frame:
Center, Rule of Thirds, Horizontal, Vertical, Symmetric, Framing, Scattered, Leading Lines, Diagonal, Oblique, Triangular, Depth of Field, Unknown.

camera_angle: One or more labels per sampled frame:
Eye Level, High Angle, Low Angle, Extreme High Angle, Extreme Low Angle, Bird's Eye, Dutch Angle, Unknown.

Unknown indicates an undetermined classification.

color_tone: Labels describe selected color properties per sampled frame:

- Color temperature: Warm, Cool, Mixed.

- Saturation: High Saturation, Low Saturation.

- Hue: Red, Orange, Yellow, Green, Cyan, Blue, Purple, Magenta, Pink, Brown, White, Monochrome.

Omitted properties remain unspecified.

camera_movement: One or more labels per video interval: Push In, Pull Out, Pan, Tracking, Static, Arc, Follow, Roll, Zoom, Dynamic, Unknown. Unknown means undetermined. labels are matched from the original Chinese response in raw. These labels are non-exhaustive predictions of camera motion; movements may coexist or occur in sequence. Determine which requested movements occur, and their direction, order and extent, from the video.
\end{mbconstructionprompt}

\begin{mbconstructionprompt}{IF3 camera movement tool message}
Select one or more camera movement types. The options are pan, tracking, zoom, follow, static, arc, push in, dynamic movement, undetermined, pull out, and roll.
\end{mbconstructionprompt}

\Needspace{8\baselineskip}
\noindent\textbf{Visual quality and cross-shot continuity.}\par

\begin{mbconstructionprompt}{VQ user rules}
Judge only intrinsic visual rendering quality. Do not lower VQ merely because prompt content is missing. Treat unintended character duplication or cloning like any other visible artifact, but do not count requested crowds, background bystanders, reflections, similar uniforms, normal cross-shot reappearance, or a cleanly rendered prompt-count error as a VQ defect.
\end{mbconstructionprompt}

\begin{mbconstructionprompt}{TC user rules}
Judge only cross-shot continuity of character identity, wardrobe, props, environment, spatial state, and narrative state. Do not score within-shot morphing, flicker, anatomy, rendering quality, missing requested content, intentional clean cuts, or expected viewpoint changes.
\end{mbconstructionprompt}

\begin{mbconstructionprompt}{Scoring user message and response schema}
CASE_ID: {case_id}
AXIS: {axis}
AXIS_RULE: {axis_rule}
TASK: {task}
REFERENCE_TYPE: {reference_type}
PROMPT:
{original_prompt}

CRITERIA:
[{
  "id": "{criterion_id}", "shot_scope": ["{shot_id}"], "criterion": "{visible_requirement}",
  "scoring_rule": "{scoring_anchors}", "requires_reference": false,
  "failure_modes": ["{visible_failure}"]
}]

Return this JSON shape:
{
  "axis": "{axis}",
  "criterion_scores": [{
    "id": "{criterion_id}", "score": 0, "confidence": 0.0,
    "rationale": "concise visible justification",
    "evidence": ["00:00-00:02: visible observation"],
    "observed_failures": ["visible failure, or empty list"]
  }]
}
\end{mbconstructionprompt}

\endgroup


\begingroup
\raggedbottom
\setlength{\parindent}{0pt}
\setlength{\parskip}{4pt}

\definecolor{FBWorkedInk}{HTML}{202D36}
\definecolor{FBWorkedBlue}{HTML}{2A4B60}
\definecolor{FBWorkedBlueLine}{HTML}{C3D2DB}
\definecolor{FBWorkedBlueTitle}{HTML}{E7EEF3}
\definecolor{FBWorkedBlueFill}{HTML}{FAFCFD}
\definecolor{FBWorkedArrow}{HTML}{58788A}
\definecolor{FBWorkedGreenFill}{HTML}{EDF5F1}
\definecolor{FBWorkedPaper}{HTML}{FCFAF4}
\definecolor{FBWorkedBeige}{HTML}{F0EBDF}
\definecolor{FBWorkedBeigeLine}{HTML}{CFC6B4}

\tcbset{
  fbworkedbase/.style={enhanced,width=\linewidth,
    boxrule=.55pt,arc=2pt,boxsep=0pt,left=9pt,right=9pt,top=6pt,bottom=6pt,
    toptitle=3.5pt,bottomtitle=3.5pt,titlerule=.45pt,before skip=2.5pt,after skip=4pt,
    fonttitle=\sffamily\bfseries\fontsize{9.5}{11.4}\selectfont,
    before upper={\setlength{\parindent}{0pt}\setlength{\parskip}{3pt}%
      \color{FBWorkedInk}\fontsize{9.4}{11}\selectfont\raggedright}},
  fbworkedrubric/.style={colback=FBWorkedPaper,colbacktitle=FBWorkedBeige,
    colframe=FBWorkedBeigeLine,coltitle=FBWorkedInk},
  fbworkedcriterion/.style={top=3pt,bottom=3pt,toptitle=2.5pt,bottomtitle=2.5pt,before skip=2pt,after skip=3pt},
  fbworkedevidence/.style={colback=FBWorkedBlueFill,colbacktitle=FBWorkedBlueTitle,
    colframe=FBWorkedBlueLine,coltitle=FBWorkedBlue},
}
\tcbset{fbworkednext/.style={enlarge top initially by=17pt,
  overlay unbroken and first={
    \begin{scope}[shift={(frame.north)},x=1pt,y=1pt]
      \fill[FBWorkedArrow] (-6,14) -- (6,14) -- (6,8) -- (12,8) --
        (0,2) -- (-12,8) -- (-6,8) -- cycle;
    \end{scope}
  }}}
\newtcolorbox{fbworkedbox}[2][]{fbworkedbase,#1,title={#2}}
\newcommand{\fbworkedheading}[1]{%
  \par\addvspace{10pt}\noindent\textbf{#1}\par\nobreak\smallskip}
\newcommand{\fbworkedlabel}[1]{{\sffamily\bfseries\small #1}}
\newcommand{\fbworkedpair}[2]{%
  \noindent\begin{minipage}[t]{.485\linewidth}\raggedright #1\end{minipage}\hfill
  \begin{minipage}[t]{.485\linewidth}\raggedright #2\end{minipage}\par}

\subsection{Worked scoring example}
\label{sec:supp_filmbench_scoring_example}
This example uses the T2V request from the refinement examples. FilmBench
scores the initial and DiRev final videos against the same rubric derived
from the original request. After evidence collection, Qwen3.7-Plus
scores five dimensions. We show the recorded reasons for all 20 criteria.
\par\smallskip

\begin{fbworkedbox}[fbworkedrubric]{Original request}
Shot 1: In a modern villain's lair at night, the dim space is piled with metal cages, creating an
eerie, oppressive atmosphere. In a low-angle tracking shot, the black-and-white, determined-eyed
penguin agent captain and his companions are roughly shoved by several octopuses with their
tentacles, being driven toward an open metal cage; the strong-built, sly-eyed red octopus villain
waves his tentacles to force them forward, and the penguins, panic-stricken, shuffle ahead with
terrified expressions. The image uses a medium shot and scattered composition.\par
Shot 2: Inside the same dim villain's lair, after the cage door slams shut, the black-and-white
penguin agent captain and his companions are trapped inside the metal cage, huddling in the
corner in panic; then he turns around, his expression quickly shifting from panic to
determination, and reassures his companions: ``Stay calm, don't panic.'' The shot is a fixed
shot, medium shot, with rule-of-thirds composition.\par
Shot 3: Still inside the villain's lair shrouded in night, the camera looks outward from inside
the cage, as the black-and-white penguin agent captain paces back and forth inside the cage,
waving his flippers, passionately delivering a speech to the prisoners in the other cages in the
distance, encouraging everyone by saying: ``Victory belongs to us; be full of love, not hatred.''
The image is a wide shot, fixed shot, with depth-of-field composition.\par
Shot 4: In the same eerie space, the camera slowly pans left, and the black-and-white penguin
agent captain continues his impassioned speech inside the cage, waving his flippers, his
expression determined and passionate; after the camera moves, the strong-built, sly-eyed red
octopus villain appears on the right side of the frame, crossing his tentacles and staring
disdainfully at the penguin in the cage. The penguin continues loudly: ``Pursue your dreams, love
yourself, care for others.'' The image is a medium shot, with rule-of-thirds composition.
\end{fbworkedbox}

\begin{fbworkedbox}[fbworkedevidence,fbworkednext]{Shared rubric}
The evaluator derives one rubric from the original request and applies it to both videos. It specifies the visual requirements, their shot scopes, importance weights and scoring anchors. Each criterion is scored from 0 to 10.
{\small\setlength{\tabcolsep}{5pt}\renewcommand{\arraystretch}{1.12}\begin{tabularx}{\linewidth}{@{}l>{\raggedright\arraybackslash}Xr@{}}
\toprule
\textbf{Dimension} & \textbf{Scope} & \textbf{Criteria} \\ \midrule
IF1 & Subject and reference fidelity & 6 \\
IF2 & Action and event fulfillment & 7 \\
IF3 & Cinematic instruction adherence & 5 \\
VQ & Visual quality & 1 \\
TC & Cross-shot continuity & 1 \\
\bottomrule\end{tabularx}\par}
\end{fbworkedbox}

\begin{fbworkedbox}[fbworkedevidence,fbworkednext]{Initial video}
\noindent\includegraphics[trim={3.12bp 3.12bp 3.12bp 3.12bp},width=\linewidth]{figures/filmbench_t2v_157_v0_frames.pdf}\par
\end{fbworkedbox}

\begin{fbworkedbox}[fbworkedevidence]{DiRev final video}
\noindent\includegraphics[trim={3.12bp 3.12bp 3.12bp 3.12bp},width=\linewidth]{figures/filmbench_t2v_157_v1_frames.pdf}\par
\end{fbworkedbox}

\fbworkedheading{Shot localization and tool evidence}

Qwen3.8-Max locates the four requested shots in each video. The evaluator
samples frames at 2 frames per second within the localized intervals and routes the
listed requests to tools. The IF1 section includes the character-layout
request and results. For this example, the rubric assigns no tools
to IF2, VQ or TC.

\begin{fbworkedbox}[fbworkedevidence]{Localized shot intervals (seconds)}
{\small\setlength{\tabcolsep}{5pt}\renewcommand{\arraystretch}{1.12}\begin{tabularx}{\linewidth}{@{}l>{\raggedright\arraybackslash}Xrr@{}}
\toprule
\textbf{Shot} & \textbf{Requested event} & \textbf{Initial video} & \textbf{DiRev final video} \\ \midrule
1 & Penguins driven toward the cage & 0--2.5 & 0--5 \\
2 & Cage door closes and the captain reassures the group & 2.5--4.5 & 5--8 \\
3 & Captain addresses prisoners in distant cages & 4.5--8 & 8--11.5 \\
4 & The speech continues and the red octopus appears & 8--14.375 & 11.5--14.375 \\
\bottomrule\end{tabularx}\par}
\end{fbworkedbox}

\begin{fbworkedbox}[fbworkedevidence,fbworkednext]{Evidence plan and returned labels}
{\small\setlength{\tabcolsep}{5pt}\renewcommand{\arraystretch}{1.12}\begin{tabularx}{\linewidth}{@{}lp{61pt}p{92pt}>{\raggedright\arraybackslash}X>{\raggedright\arraybackslash}X@{}}
\toprule
\textbf{Criterion} & \textbf{Tool} & \textbf{Requested property} & \textbf{Initial video} & \textbf{DiRev final video} \\ \midrule
IF3-1 & Camera motion & low-angle tracking movement & Pull Out & Push In \\
IF3-1 & Shot scale & medium shot & Full Shot (5) & Full Shot (7), Close Shot (1), Close-Up (1), Medium Shot (1) \\
IF3-1 & Camera angle & low angle & Low Angle (5) & Low Angle (6), Eye Level (1) \\
IF3-1 & Composition & scattered composition & Symmetric (3) & Scattered (2), Symmetric (2), Center (1) \\
IF3-2 & Camera motion & fixed/static camera & Pull Out & Push In \\
IF3-2 & Shot scale & medium shot & Medium Shot (3), Close-Up (1) & Full Shot (6) \\
IF3-2 & Composition & rule of thirds & Center (2), Vertical (2) & Center (5), Framing (3) \\
IF3-3 & Camera motion & fixed/static camera & Static & Static \\
IF3-3 & Shot scale & wide shot / long shot & Long Shot (7) & Long Shot (5), Close Shot (2) \\
IF3-3 & Composition & depth of field & Center (5) & Center (3), Rule of Thirds (1), Vertical (1) \\
IF3-4 & Camera motion & slow pan left & Pan & Tracking \\
IF3-4 & Shot scale & medium shot & Full Shot (9), Close-Up (3), Medium Shot (1) & Full Shot (6) \\
IF3-4 & Composition & rule of thirds & Vertical (11), Center (4) & Rule of Thirds (4) \\
IF3-5 & Color tone & dim, dark, cool/shadowy tones for eerie atmosphere & Mixed (15), Cool (14) & Mixed (18), Cool (11) \\
\bottomrule\end{tabularx}\par}
{\small Counts show the number of frames carrying each reported label. Frames can carry multiple labels. Color tone shows the primary tone label.}
\end{fbworkedbox}

\fbworkedheading{Subject and reference fidelity (IF1)}

\begin{fbworkedbox}[fbworkedevidence]{Frames supplied with character-layout evidence for Shot 4}
\noindent\includegraphics[width=\linewidth]{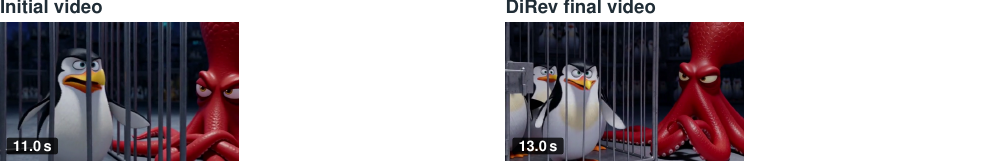}\par
\end{fbworkedbox}

\begin{fbworkedbox}[fbworkedevidence]{Character layout for IF1-6}
The rubric requests evidence of the red octopus on the right with crossed tentacles. The tool reports these positions (summarized in English).\par\smallskip \fbworkedpair{\fbworkedlabel{Initial video}\par 8.0\,s. Penguin near the left third.\par 11.0\,s. Penguin on the left, a figure between the right third and the edge.\par 14.0\,s. Penguin on the left, octopus on the right.}{\fbworkedlabel{DiRev final video}\par 11.5\,s. Penguins on the left and octopus on the right.\par 13.0\,s. Red octopus between the right third and the edge.\par 14.0\,s. Penguins at the left third and red octopus on the right.}
\end{fbworkedbox}

\smallskip

\begin{fbworkedbox}[fbworkedrubric,fbworkedcriterion]{IF1-1\hfill Shots 1, 2, 3, 4\enspace\textbullet\enspace Weight 3\enspace\textbullet\enspace Hard criterion (cap 4)}
The setting across all shots is a modern villain's lair at night, dimly lit, piled with metal
cages, creating an eerie and oppressive atmosphere.\par
\fbworkedpair{%
  \fbworkedlabel{Initial video}\hfill\textbf{10/10}\par
  The setting is consistently a dimly lit, modern villain's lair at night, filled with stacked
  metal cages containing prisoners, creating the required eerie and oppressive atmosphere
  throughout all shots.
}{%
  \fbworkedlabel{DiRev final video}\hfill\textbf{10/10}\par
  The setting is consistently a dimly lit, modern villain's lair filled with stacked metal cages
  containing penguins, creating an oppressive atmosphere throughout all shots.
}
\end{fbworkedbox}

\begin{fbworkedbox}[fbworkedrubric,fbworkedcriterion]{IF1-2\hfill Shots 1, 2, 3, 4\enspace\textbullet\enspace Weight 3\enspace\textbullet\enspace Hard criterion (cap 4)}
The main character is a black-and-white penguin agent captain with determined eyes, accompanied
by his penguin companions.\par
\fbworkedpair{%
  \fbworkedlabel{Initial video}\hfill\textbf{10/10}\par
  The main character is clearly a black-and-white penguin agent captain (Skipper) with determined
  expressions, accompanied by his three penguin companions in all relevant shots.
}{%
  \fbworkedlabel{DiRev final video}\hfill\textbf{10/10}\par
  The main character is clearly a black-and-white penguin with determined expressions (especially
  in shots 2-4), accompanied by other penguin companions in all relevant shots.
}
\end{fbworkedbox}

\begin{fbworkedbox}[fbworkedrubric,fbworkedcriterion]{IF1-3\hfill Shots 1, 4\enspace\textbullet\enspace Weight 3\enspace\textbullet\enspace Hard criterion (cap 4)}
Several octopuses are present, including a strong-built, sly-eyed red octopus villain who acts as
the antagonist.\par
\fbworkedpair{%
  \fbworkedlabel{Initial video}\hfill\textbf{10/10}\par
  Several octopuses are present (purple, red, yellow), including a large, strong-built red
  octopus villain with sly/narrowed eyes who acts as the antagonist.
}{%
  \fbworkedlabel{DiRev final video}\hfill\textbf{10/10}\par
  A large, strong-built red octopus with sly/angry eyes is present as the antagonist in shots 1
  and 4, interacting with the penguins.
}
\end{fbworkedbox}

\begin{fbworkedbox}[fbworkedrubric,fbworkedcriterion]{IF1-4\hfill Shot 1\enspace\textbullet\enspace Weight 3\enspace\textbullet\enspace Hard criterion (cap 4)}
In Shot 1, the penguins and their companions are being driven toward an open metal cage by the
octopuses using their tentacles.\par
\fbworkedpair{%
  \fbworkedlabel{Initial video}\hfill\textbf{10/10}\par
  In Shot 1, an open metal cage door is visible on the right, and the octopuses use their
  tentacles to shove the penguins toward it.
}{%
  \fbworkedlabel{DiRev final video}\hfill\textbf{10/10}\par
  In Shot 1, the penguins are visibly shoved by the red octopus's tentacles toward an open metal
  cage door.
}
\end{fbworkedbox}

\begin{fbworkedbox}[fbworkedrubric,fbworkedcriterion]{IF1-5\hfill Shot 3\enspace\textbullet\enspace Weight 2}
In Shot 3, other prisoners are visible inside distant cages within the lair.\par
\fbworkedpair{%
  \fbworkedlabel{Initial video}\hfill\textbf{10/10}\par
  In Shot 3, looking out from the penguin's cage, other prisoners (including a fish-like creature
  and other penguins) are clearly visible inside distant metal cages.
}{%
  \fbworkedlabel{DiRev final video}\hfill\textbf{10/10}\par
  In Shot 3 (view from inside the cage), numerous other penguins are clearly visible trapped
  inside distant cages in the background.
}
\end{fbworkedbox}

\begin{fbworkedbox}[fbworkedrubric,fbworkedcriterion]{IF1-6\hfill Shot 4\enspace\textbullet\enspace Weight 3\enspace\textbullet\enspace Hard criterion (cap 4)}
In Shot 4, the red octopus villain appears on the right side of the frame with his tentacles
crossed.\par
\fbworkedpair{%
  \fbworkedlabel{Initial video}\hfill\textbf{10/10}\par
  In Shot 4, the red octopus villain is positioned on the right side of the frame, and his
  tentacles are visibly crossed/folded in front of him as he stares at the penguin.
}{%
  \fbworkedlabel{DiRev final video}\hfill\textbf{5/10}\par
  The red octopus villain appears on the right side of the frame in Shot 4, but his tentacles are
  resting on the floor or coiled loosely rather than being distinctly 'crossed' in an
  anthropomorphic arms-folded pose.
}
\end{fbworkedbox}

\fbworkedheading{Action and event fulfillment (IF2)}

The FilmBench evaluator assigns 10/10 to the pushing action in both
videos. DiRev's separate refinement report flags the initial video's
lack of visible contact. The recorded FilmBench gain for IF2 comes from
the event-order and speech criteria.

\smallskip

\begin{fbworkedbox}[fbworkedrubric,fbworkedcriterion]{IF2-1\hfill Shots 1, 2, 3, 4\enspace\textbullet\enspace Weight 3\enspace\textbullet\enspace Hard criterion (cap 4)}
Global event order and shot coverage: Shot 1 shows penguins shoved toward an open cage; Shot 2
shows them trapped after the door slams; Shot 3 shows the penguin pacing and speaking to distant
prisoners; Shot 4 shows the continued speech and the red octopus appearing.\par
\fbworkedpair{%
  \fbworkedlabel{Initial video}\hfill\textbf{5/10}\par
  The video contains four distinct shots that roughly correspond to the requested sequence
  (shoving -> trapped -> speech -> speech with villain). However, Shot 3 fails to show the
  penguin speaking to 'distant prisoners'; instead, it shows a close-up of the captain pacing
  alone. The specific event of addressing distant prisoners is missing, though the general flow
  is preserved.
}{%
  \fbworkedlabel{DiRev final video}\hfill\textbf{10/10}\par
  The video follows the requested sequence perfectly: Shot 1 shows penguins being shoved into a
  cage by an octopus; Shot 2 shows them trapped inside with the door closing and the captain
  shifting expression; Shot 3 shows the captain pacing and speaking to distant prisoners; Shot 4
  shows the continued speech with the red octopus appearing on the right.
}
\end{fbworkedbox}

\begin{fbworkedbox}[fbworkedrubric,fbworkedcriterion]{IF2-2\hfill Shot 1\enspace\textbullet\enspace Weight 3\enspace\textbullet\enspace Hard criterion (cap 4)}
In Shot 1, several octopuses roughly shove the penguins with their tentacles, driving them
forward, while the red octopus villain waves his tentacles to force them ahead.\par
\fbworkedpair{%
  \fbworkedlabel{Initial video}\hfill\textbf{10/10}\par
  Multiple octopuses (purple, red, yellow) are clearly seen using their tentacles to shove the
  penguins forward. The large red octopus in the center actively waves its upper tentacles to
  drive the group toward the open cage.
}{%
  \fbworkedlabel{DiRev final video}\hfill\textbf{10/10}\par
  Multiple red tentacles are seen physically pushing and shoving the penguins forward into the
  cage. The large red octopus villain is visible behind them, actively using its tentacles to
  force the group ahead.
}
\end{fbworkedbox}

\begin{fbworkedbox}[fbworkedrubric,fbworkedcriterion]{IF2-3\hfill Shot 1\enspace\textbullet\enspace Weight 3\enspace\textbullet\enspace Hard criterion (cap 4)}
In Shot 1, the penguins shuffle ahead with terrified, panic-stricken expressions.\par
\fbworkedpair{%
  \fbworkedlabel{Initial video}\hfill\textbf{10/10}\par
  As the penguins are shoved into the cage, their facial expressions clearly shift to wide-eyed
  terror and open-mouthed panic, matching the 'terrified, panic-stricken' requirement perfectly.
}{%
  \fbworkedlabel{DiRev final video}\hfill\textbf{10/10}\par
  The penguins display clear panic and terror. Their eyes are wide, mouths open in distress, and
  they shuffle forward reluctantly while being pushed, matching the 'panic-stricken' description.
}
\end{fbworkedbox}

\begin{fbworkedbox}[fbworkedrubric,fbworkedcriterion]{IF2-4\hfill Shot 2\enspace\textbullet\enspace Weight 3\enspace\textbullet\enspace Hard criterion (cap 4)}
In Shot 2, the cage door slams shut, and the penguins huddle in the corner in panic. The captain
then turns around, and his expression quickly shifts from panic to determination.\par
\fbworkedpair{%
  \fbworkedlabel{Initial video}\hfill\textbf{10/10}\par
  The cage door slams shut at 00:02. The penguins huddle together in panic initially. The captain
  then turns around, and his expression visibly transitions from worried/panicked to
  determined/angry by 00:03-00:04.
}{%
  \fbworkedlabel{DiRev final video}\hfill\textbf{10/10}\par
  The cage door visibly slams shut at 00:05. The penguins huddle together in the corner. The
  captain then turns around (00:06), and his facial expression clearly shifts from wide-eyed
  panic to a narrowed, determined look (00:07).
}
\end{fbworkedbox}

\begin{fbworkedbox}[fbworkedrubric,fbworkedcriterion]{IF2-5\hfill Shot 2\enspace\textbullet\enspace Weight 2}
In Shot 2, the penguin captain visibly speaks to reassure his companions, corresponding to the
dialogue 'Stay calm, don't panic.'\par
\fbworkedpair{%
  \fbworkedlabel{Initial video}\hfill\textbf{10/10}\par
  After turning around, the captain faces his companions directly. His beak moves in a speaking
  motion, and he gestures with his flipper, clearly conveying reassurance or instruction to the
  group behind him.
}{%
  \fbworkedlabel{DiRev final video}\hfill\textbf{10/10}\par
  After turning around, the captain faces his companions directly. His beak moves in a speaking
  motion, and he gestures with his flipper, clearly conveying reassurance or a command to the
  group behind him.
}
\end{fbworkedbox}

\begin{fbworkedbox}[fbworkedrubric,fbworkedcriterion]{IF2-6\hfill Shot 3\enspace\textbullet\enspace Weight 3\enspace\textbullet\enspace Hard criterion (cap 4)}
In Shot 3, the penguin captain paces back and forth inside the cage, waving his flippers, and
passionately delivers a speech outward toward the distant prisoners.\par
\fbworkedpair{%
  \fbworkedlabel{Initial video}\hfill\textbf{5/10}\par
  The captain paces back and forth and waves his flippers passionately while speaking. However,
  the shot is a close-up/medium shot focused solely on him; there are no 'distant prisoners'
  visible in the frame to receive the speech, failing the specific compositional request of
  addressing them.
}{%
  \fbworkedlabel{DiRev final video}\hfill\textbf{10/10}\par
  The camera angle shifts to look out from the cage. The captain is seen pacing back and forth in
  the foreground, waving his flippers emphatically while his beak moves, directing his speech
  toward the cages visible in the background.
}
\end{fbworkedbox}

\begin{fbworkedbox}[fbworkedrubric,fbworkedcriterion]{IF2-7\hfill Shot 4\enspace\textbullet\enspace Weight 3\enspace\textbullet\enspace Hard criterion (cap 4)}
In Shot 4, the penguin captain continues his impassioned speech inside the cage, waving his
flippers with a determined and passionate expression, while the red octopus stares disdainfully
at him.\par
\fbworkedpair{%
  \fbworkedlabel{Initial video}\hfill\textbf{10/10}\par
  The captain continues his impassioned speech with determined expressions and flipper waves. The
  red octopus appears on the right side of the frame, crossing its tentacles and staring at the
  penguin with a clear disdainful, narrowed-eye expression.
}{%
  \fbworkedlabel{DiRev final video}\hfill\textbf{10/10}\par
  The captain continues his impassioned speech with determined expressions and flipper waves. The
  red octopus villain enters the frame on the right side, staring at the penguin with a
  distinctively disdainful, narrowed-eye expression.
}
\end{fbworkedbox}

\begin{fbworkedbox}[fbworkedevidence]{Sampled frames from the opening action}
\noindent\includegraphics[width=\linewidth]{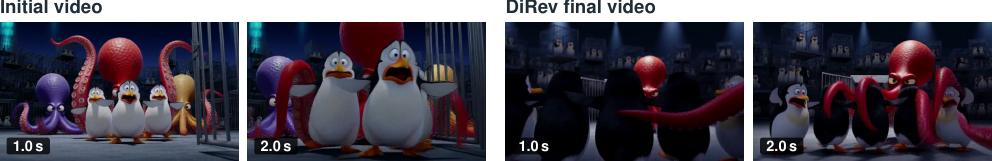}\par
\end{fbworkedbox}

\fbworkedheading{Cinematic instruction adherence (IF3)}

\begin{fbworkedbox}[fbworkedevidence]{Sampled frames from Shot 3}
\noindent\includegraphics[width=\linewidth]{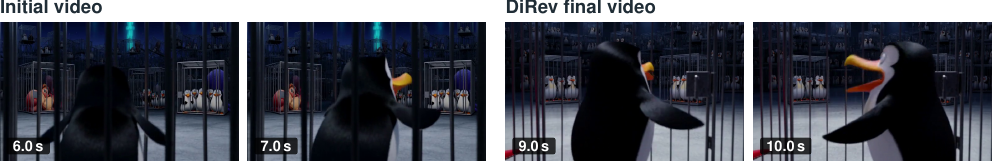}\par
\end{fbworkedbox}
\noindent\textit{Visual check.}
In the initial video, prisoners are visible in distant cages at 6.0 and 7.0~s in Shot~3, as described in IF1-5. The closer view described in the IF2-1 and IF2-6 rationales appears at the start of Shot~4.
\smallskip

\begin{fbworkedbox}[fbworkedrubric,fbworkedcriterion]{IF3-1\hfill Shot 1\enspace\textbullet\enspace Weight 3\enspace\textbullet\enspace Hard criterion (cap 4)}
Shot 1 uses a low-angle tracking camera movement with a medium shot scale and scattered
composition.\par
\fbworkedpair{%
  \fbworkedlabel{Initial video}\hfill\textbf{5/10}\par
  The shot uses a low angle and tracking movement as requested, but the composition is
  symmetric/centered rather than scattered, and the scale leans towards full shot rather than
  medium.
}{%
  \fbworkedlabel{DiRev final video}\hfill\textbf{5/10}\par
  The shot uses a low angle and tracking movement as requested, but the camera pushes in
  (zooms/tracks forward) rather than tracking laterally with the subjects. The composition is
  largely centered/symmetric rather than scattered.
}
\end{fbworkedbox}

\begin{fbworkedbox}[fbworkedrubric,fbworkedcriterion]{IF3-2\hfill Shot 2\enspace\textbullet\enspace Weight 3\enspace\textbullet\enspace Hard criterion (cap 4)}
Shot 2 uses a fixed (static) camera with a medium shot scale and rule-of-thirds composition.\par
\fbworkedpair{%
  \fbworkedlabel{Initial video}\hfill\textbf{5/10}\par
  The camera is fixed and the scale is medium, but the subjects are positioned dead-center behind
  the bars rather than adhering to the rule of thirds.
}{%
  \fbworkedlabel{DiRev final video}\hfill\textbf{5/10}\par
  The camera is fixed and the shot scale is appropriate (medium/full), but the subjects are
  positioned dead-center in the frame rather than adhering to the rule of thirds.
}
\end{fbworkedbox}

\begin{fbworkedbox}[fbworkedrubric,fbworkedcriterion]{IF3-3\hfill Shot 3\enspace\textbullet\enspace Weight 3\enspace\textbullet\enspace Hard criterion (cap 4)}
Shot 3 uses a fixed camera looking outward from inside the cage, with a wide shot scale and
depth-of-field composition.\par
\fbworkedpair{%
  \fbworkedlabel{Initial video}\hfill\textbf{5/10}\par
  The camera is fixed inside the cage looking out with a wide/long shot scale, but the
  composition lacks distinct depth-of-field separation; foreground bars and background cages
  appear relatively sharp together.
}{%
  \fbworkedlabel{DiRev final video}\hfill\textbf{10/10}\par
  The camera is static and positioned inside the cage looking outward through the bars. It
  captures a wide view of the distant cages with clear depth-of-field separation between the
  foreground bars and the background environment.
}
\end{fbworkedbox}

\begin{fbworkedbox}[fbworkedrubric,fbworkedcriterion]{IF3-4\hfill Shot 4\enspace\textbullet\enspace Weight 3\enspace\textbullet\enspace Hard criterion (cap 4)}
Shot 4 uses a camera that slowly pans left, resulting in a medium shot scale with rule-of-thirds
composition.\par
\fbworkedpair{%
  \fbworkedlabel{Initial video}\hfill\textbf{5/10}\par
  The camera pans left slowly as requested, but the shot scale fluctuates between full shot and
  close-up rather than maintaining a consistent medium shot, and composition remains largely
  centered/vertical.
}{%
  \fbworkedlabel{DiRev final video}\hfill\textbf{5/10}\par
  The camera executes a slow pan to the left and maintains a medium shot scale with
  rule-of-thirds framing. However, the red octopus villain does not appear on the right side of
  the frame after the pan; he is already present or enters from the left/center, failing the
  specific spatial blocking requirement.
}
\end{fbworkedbox}

\begin{fbworkedbox}[fbworkedrubric,fbworkedcriterion]{IF3-5\hfill Shots 1, 2, 3, 4\enspace\textbullet\enspace Weight 2}
Lighting and color tone across all shots reflect a dim, nighttime, eerie atmosphere consistent
with a villain's lair.\par
\fbworkedpair{%
  \fbworkedlabel{Initial video}\hfill\textbf{5/10}\par
  Lighting is consistently dim and cool/blue-toned, fitting a night scene, but the high
  saturation of the colorful octopuses (purple, red, yellow) detracts from the requested 'eerie,
  oppressive' atmosphere, making it feel more vibrant than shadowy.
}{%
  \fbworkedlabel{DiRev final video}\hfill\textbf{5/10}\par
  The lighting is dim and cool-toned, fitting a nighttime lair. However, the atmosphere lacks a
  consistent 'eerie' quality; the high saturation of the red octopus and bright spotlights create
  a vibrant, animated look rather than an oppressive, shadowy one. The color tone shifts between
  cool blue shadows and high-saturation magenta/red highlights, reducing consistency.
}
\end{fbworkedbox}

\fbworkedheading{Visual quality, continuity and score aggregation}

\smallskip

\begin{fbworkedbox}[fbworkedrubric,fbworkedcriterion]{VQ-1\hfill Full video\enspace\textbullet\enspace Weight 3\enspace\textbullet\enspace Hard criterion (cap 6)}
Overall visual quality including clarity, natural appearance of characters and environment,
detail in textures (feathers, tentacles, metal cages), lighting consistency, and absence of
visual artifacts such as morphing, unintended duplicate body parts, or floating elements.\par
\fbworkedpair{%
  \fbworkedlabel{Initial video}\hfill\textbf{9/10}\par
  The video exhibits high-quality 3D animation with sharp textures on the penguins' feathers and
  the octopuses' skin. Lighting is consistent and atmospheric. Character geometry remains stable
  throughout, with no visible morphing, clipping, or unintended artifacts. The rendering is clean
  and professional.
}{%
  \fbworkedlabel{DiRev final video}\hfill\textbf{9/10}\par
  The video exhibits high visual fidelity with sharp textures on the penguin feathers and the
  octopus's skin. Lighting is consistent and atmospheric, effectively rendering the metal cages
  and background depth. Character animation is smooth and natural without morphing or geometry
  errors. A very minor instance of temporal aliasing (flickering) is visible on the cage bars in
  the foreground during the pan at 00:08-00:10, preventing a perfect score.
}
\end{fbworkedbox}

\smallskip

\begin{fbworkedbox}[fbworkedrubric,fbworkedcriterion]{TC-1\hfill Across shots\enspace\textbullet\enspace Weight 3\enspace\textbullet\enspace Hard criterion (cap 4)}
Continuity of characters (penguin captain's appearance, red octopus's build/color),
wardrobe/props (metal cages), environment (dim villain's lair layout), and spatial/narrative
state (penguins transition from outside to inside the cage, red octopus remains outside) across
all four shots.\par
\fbworkedpair{%
  \fbworkedlabel{Initial video}\hfill\textbf{5/10}\par
  The video maintains strong continuity for the environment (dim lair with stacked cages) and the
  red octopus villain's appearance across shots. The narrative progression of penguins moving
  from outside to inside the cage is logically consistent. However, there is a noticeable
  inconsistency in the penguin captain's character design between Shot 1 and subsequent shots: in
  the first shot (00:00-00:02), the penguins have distinct white facial markings around the eyes
  resembling goggles or masks, whereas in Shots 2, 3, and 4 (00:02 onwards), the captain has
  standard black-and-white penguin coloring without these markings. This constitutes a minor
  character identity inconsistency.
}{%
  \fbworkedlabel{DiRev final video}\hfill\textbf{10/10}\par
  The video maintains perfect cross-shot continuity for all requested elements. The penguin
  captain and companions retain consistent black-and-white appearance and size throughout. The
  red octopus villain remains visually identical in color and build across shots where it
  appears. The environment (dim lair with stacked metal cages) is spatially consistent. The
  narrative progression is logical: penguins are outside the cage in Shot 1, enter and are
  trapped in Shot 2, and remain inside the cage for the speech in Shots 3 and 4, while the
  octopus remains outside.
}
\end{fbworkedbox}

\begin{fbworkedbox}[fbworkedevidence,fbworkednext]{Final score calculation}
Within each dimension, the evaluator averages criterion scores using
their importance weights. When a hard criterion scores below 5 and the weighted dimension score exceeds its penalty parameter, the evaluator computes a deduction. It applies the largest eligible deduction per
dimension. Both videos have zero deductions. The evaluator scales each
dimension to 0--100 and averages the five scores.
{\small\setlength{\tabcolsep}{5pt}\renewcommand{\arraystretch}{1.12}\begin{tabularx}{\linewidth}{@{}>{\raggedright\arraybackslash}Xrrrr@{}}
\toprule
\textbf{Dimension} & \textbf{Initial weighted mean} & \textbf{Score} & \textbf{DiRev weighted mean} & \textbf{Score} \\ \midrule
IF1 & 170/17 & 100.00 & 155/17 & 91.18 \\
IF2 & 170/20 & 85.00 & 200/20 & 100.00 \\
IF3 & 70/14 & 50.00 & 85/14 & 60.71 \\
VQ & 27/3 & 90.00 & 27/3 & 90.00 \\
TC & 15/3 & 50.00 & 30/3 & 100.00 \\
\rowcolor{FBWorkedGreenFill}\textbf{Overall} & & \textbf{75.00} & & \textbf{88.38} \\
\bottomrule\end{tabularx}\par}\smallskip For the final video, (91.18 + 100 + 60.71 + 90 + 100) / 5 gives 88.378 before rounding.
\end{fbworkedbox}

\endgroup

\section{Examples on T2V-CompBench}
\label{sec:supp_t2vcompbench_examples}

\begingroup
\raggedbottom
\definecolor{TCExampleInk}{HTML}{202D36}
\definecolor{TCExampleBlue}{HTML}{2A4B60}
\definecolor{TCExampleBlueLine}{HTML}{C3D2DB}
\definecolor{TCExampleBlueTitle}{HTML}{E7EEF3}
\definecolor{TCExampleBlueFill}{HTML}{FAFCFD}
\definecolor{TCExampleArrow}{HTML}{58788A}
\definecolor{TCExampleGreen}{HTML}{176B59}
\definecolor{TCExampleGreenLine}{HTML}{B5CFC3}
\definecolor{TCExampleGreenTitle}{HTML}{E4EFE9}
\definecolor{TCExampleGreenFill}{HTML}{FAFCFA}
\definecolor{TCExampleChange}{HTML}{D5EBDF}
\definecolor{TCExampleRequirement}{HTML}{FAEBCB}
\definecolor{TCExampleIssue}{HTML}{783B55}
\definecolor{TCExampleIssueLine}{HTML}{DAB8C7}
\definecolor{TCExampleIssueTitle}{HTML}{F2E1E9}
\definecolor{TCExampleIssueFill}{HTML}{FDF8FA}

\tcbset{
  tcexamplebase/.style={enhanced,breakable,width=\linewidth,
    boxrule=.55pt,arc=2pt,boxsep=0pt,left=10pt,right=10pt,
    top=3pt,bottom=3pt,toptitle=2pt,bottomtitle=2pt,titlerule=.45pt,
    before skip=0pt,after skip=0pt,
    fonttitle=\normalfont\sffamily\bfseries\small,
    fontupper=\normalfont\rmfamily\fontsize{9}{10.2}\selectfont,
    before upper={\setlength{\parindent}{0pt}\setlength{\parskip}{2pt}%
      \color{TCExampleInk}\raggedright}},
  tcexamplevideo/.style={colback=TCExampleBlueFill,colbacktitle=TCExampleBlueTitle,
    colframe=TCExampleBlueLine,coltitle=TCExampleBlue},
  tcexampleprompt/.style={colback=TCExampleGreenFill,colbacktitle=TCExampleGreenTitle,
    colframe=TCExampleGreenLine,coltitle=TCExampleGreen},
  tcexamplereport/.style={colback=TCExampleIssueFill,colbacktitle=TCExampleIssueTitle,
    colframe=TCExampleIssueLine,coltitle=TCExampleIssue},
  tcexamplenext/.style={enlarge top initially by=10.5pt,
    overlay unbroken and first={
      \begin{scope}[shift={(frame.north)},x=1pt,y=1pt]
        \fill[TCExampleArrow] (-5,9) -- (5,9) -- (5,5) -- (10,5) --
          (0,1.5) -- (-10,5) -- (-5,5) -- cycle;
      \end{scope}
    }}
}
\newtcolorbox{tcexamplebox}[2][]{tcexamplebase,#1,
  title={#2},title after break={#2\enspace (continued)}}
\newcommand{\tcexamplechange}[1]{{\sethlcolor{TCExampleChange}\hl{#1}}}
\newcommand{\tcexamplereq}[1]{{\sethlcolor{TCExampleRequirement}\hl{#1}}}
\newcommand{\tcexamplefield}[2]{%
  {\sffamily\bfseries #1}\enspace #2\par}

\Needspace{8\baselineskip}
\subsection{MiniMax-H3-Turbo}
\label{sec:supp_t2vcompbench_h3}

This numeracy example requests three dogs running through a field. The initial video shows two. DiRev assigns a distinct appearance and position to each dog in the revised prompt. The regenerated video shows all three running together.\par\smallskip
\begin{tcexamplebox}[tcexampleprompt]{Original prompt \(p_0\)}
\tcexamplereq{Three dogs} running through a field.\par
\end{tcexamplebox}
\begin{tcexamplebox}[tcexamplevideo,tcexamplenext]{Initial video \(v_0\)}
  \noindent\includegraphics[width=\linewidth]{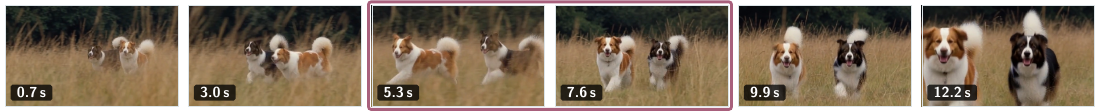}\par
\end{tcexamplebox}
\begin{tcexamplebox}[tcexamplereport,tcexamplenext]{Initial issue report \(d_0\)}
{\sffamily\bfseries\color{TCExampleIssue}\texttt{scene\_event\_coverage}\quad Time [0.0, 13.0]\,s\quad Score 50\quad Visual confidence 100}\par
\tcexamplefield{Problem}{The prompt specifies \textquotesingle{}Three dogs running through a field\textquotesingle{}, but only two dogs are present and running throughout the entire video.}
\tcexamplefield{Evidence}{From 0:00 to 0:13, only two dogs (one brown-and-white and one black-and-white) are visible running through the grass, failing to show the third dog required by the prompt.}
\end{tcexamplebox}
\begin{tcexamplebox}[tcexampleprompt,tcexamplenext]{Round 1. Prompt revision}
{\sffamily\bfseries Reasoning \(z_0\)}\par
Step 1: The original prompt requires three dogs running through a field, but the generated video only shows two dogs. The confirmed issue is a missing dog, so the rewrite must make the number three unambiguous and visually enforce it.\par
Step 2: Since there is no reference media, I need to describe all three dogs explicitly in the first shot, with distinct visual features and clear spatial arrangement so the model does not merge or omit one.\par
Step 3: I will structure the video as a single continuous shot from 00:00 to 00:14.375, showing all three dogs running together through an open grassy field. The camera will track them from the side to keep all three visible and maintain the count throughout.\par
Step 4: To prevent the two-dog failure, I will specify that exactly three dogs are present from start to finish, with no additional dogs entering or leaving, and describe their relative positions (left, center, right) and consistent motion.\par
Step 5: The end state will confirm all three dogs continue running forward together, visibly separated as three distinct animals, reinforcing the required count without adding unnecessary actions or dialogue.\par
\medskip{\sffamily\bfseries Revised prompt \(p_1\)}\par
Shot 1 (00:00-00:14.375): \tcexamplechange{Exactly three dogs} run together through an open grassy field. \tcexamplechange{A medium-sized brown dog leads on the left, a black dog runs in the center, and a white dog stays close on the right.} All three dogs are clearly visible, separated by small gaps, and move forward at a steady pace. The camera tracks laterally from the side, keeping the full trio in frame from beginning to end. No other dogs enter or leave the scene. By the end of the shot, the three dogs continue running forward together across the field. overall\_soundscape: soft outdoor ambience with light wind and dog paws on grass. non\_diegetic\_music: none.\par
\end{tcexamplebox}
\begin{tcexamplebox}[tcexamplevideo,tcexamplenext]{Round 1. Generated video \(v_1\)}
  \noindent\includegraphics[width=\linewidth]{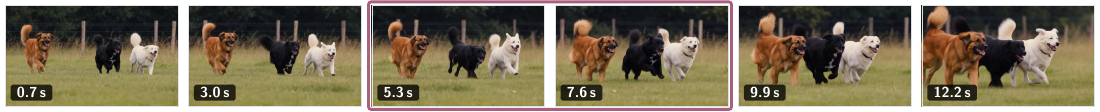}\par
\end{tcexamplebox}
\begin{tcexamplebox}[tcexamplereport,tcexamplenext]{Round 1. Issue report \(d_1\)}
\tcexamplefield{Issues}{\texttt{[]}}
\tcexamplefield{No-issue reason}{The video perfectly matches the prompt \textquotesingle{}Three dogs running through a field.\textquotesingle{} It shows exactly three dogs (one brown, one black, and one white) running side-by-side through a grassy field with a fence in the background. The action, scene, and character details are fully consistent and correct.}
\end{tcexamplebox}

\Needspace{8\baselineskip}
\subsection{CogVideoX-5B}
\label{sec:supp_t2vcompbench_cogvideox}

This action-binding example pairs a man cooking dinner with a dog lounging in the sun. The initial video shows the man cooking. DiRev places the dog in a sunbeam beside him in the revised prompt, and the regenerated video shows both in the same shot.\par\smallskip
\begin{tcexamplebox}[tcexampleprompt]{Original prompt \(p_0\)}
A man cooks dinner and \tcexamplereq{a dog lounges in the sun}\par
\end{tcexamplebox}
\begin{tcexamplebox}[tcexamplevideo,tcexamplenext]{Initial video \(v_0\)}
  \noindent\includegraphics[width=\linewidth]{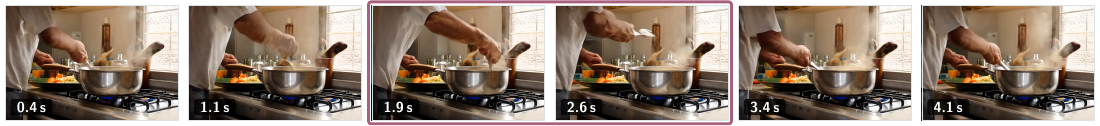}\par
\end{tcexamplebox}
\begin{tcexamplebox}[tcexamplereport,tcexamplenext]{Initial issue report \(d_0\)}
{\sffamily\bfseries\color{TCExampleIssue}\texttt{scene\_event\_coverage}\quad Time [0.0, 5.0]\,s\quad Score 40\quad Visual confidence 100}\par
\tcexamplefield{Problem}{The prompt requires two simultaneous events: a man cooking dinner and a dog lounging in the sun. However, the video only shows the man cooking in the kitchen. The dog lounging in the sun is completely missing from the video.}
\tcexamplefield{Evidence}{Throughout the entire video (00:00 - 00:05), only the man stirring a pot on the stove is visible. There is no dog or outdoor scene showing a dog lounging in the sun.}
\end{tcexamplebox}
\begin{tcexamplebox}[tcexampleprompt,tcexamplenext]{Round 1. Prompt revision}
{\sffamily\bfseries Reasoning \(z_0\)}\par
Step 1: Identify the confirmed issue: the current video only depicts the man cooking, omitting the dog lounging in the sun. The original prompt requires two simultaneous events, so the dog must be made visible and spatially related to the cooking scene.\par
Step 2: Since there is no reference image and the video is short, I will keep the man and dog in the same continuous shot rather than using cuts or separate scenes. The dog should be placed in a clearly visible sunlit area adjacent to the kitchen, so the model does not treat it as background or ignore it.\par
Step 3: Add concrete visual anchors: a man at a kitchen counter cooking dinner, and a dog lying in a sunbeam on the floor nearby. Specify the dog\textquotesingle{}s posture and location to ensure it is not merely implied.\par
Step 4: Preserve the original actions and avoid adding new events. The final prompt should explicitly describe both actions occurring simultaneously within the same frame throughout the video.\par
\medskip{\sffamily\bfseries Revised prompt \(p_1\)}\par
A man cooks dinner in a kitchen while \tcexamplechange{a dog lounges in a sunbeam on the floor beside him}. The man stands at the counter stirring or preparing food, and the dog lies relaxed in the sunlight nearby, \tcexamplechange{both clearly visible in the same continuous shot}.\par
\end{tcexamplebox}
\begin{tcexamplebox}[tcexamplevideo,tcexamplenext]{Round 1. Generated video \(v_1\)}
  \noindent\includegraphics[width=\linewidth]{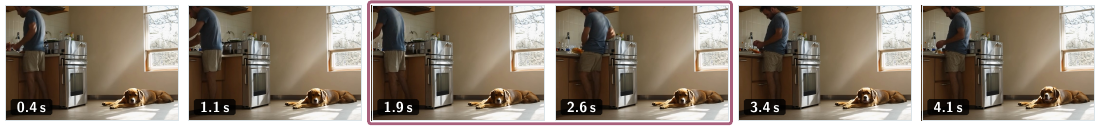}\par
\end{tcexamplebox}
\begin{tcexamplebox}[tcexamplereport,tcexamplenext]{Round 1. Issue report \(d_1\)}
\tcexamplefield{Issues}{\texttt{[]}}
\tcexamplefield{No-issue reason}{The video perfectly matches the prompt\textquotesingle{}s requirements: a man is seen preparing/cooking food in the kitchen, and a dog is comfortably lounging on the floor in the sunlight streaming through the window. All actions, positions, and events are correctly depicted without any irrelevant frames or character duplication.}
\end{tcexamplebox}

\endgroup

\end{document}